\documentclass[11pt]{article}
\usepackage{microtype,graphicx,booktabs,tabularx,array,longtable}
\usepackage{hyperref}
\usepackage[letterpaper,left=1in,right=1in,top=0.96in,bottom=0.95in,headheight=23pt,headsep=14pt,footskip=33pt]{geometry}
\usepackage{times}
\usepackage[scaled=0.95]{helvet}
\usepackage{xcolor,url,caption,fancyhdr}
\usepackage[numbers,sort&compress]{natbib}
\definecolor{ink}{HTML}{192E3B}
\definecolor{sea}{HTML}{17695F}
\definecolor{slate}{HTML}{486371}
\definecolor{mist}{HTML}{C7D3D8}
\hypersetup{bookmarksdepth=2,pdftitle={PCBA-Bench: Can Language-Model Agents Design Circuit Boards That Work?},
  pdfauthor={Hejia Geng, Jim Chen, Congxing Cai, Roger Luo},
  pdfborder=0 0 0,colorlinks=true,linkcolor=sea,citecolor=sea,filecolor=sea,urlcolor=sea}
\renewcommand{\sectionmark}[1]{\markboth{#1}{\thesection\enspace #1}}

\DeclareCaptionFont{journal}{\fontsize{10}{11.45}\selectfont}
\DeclareCaptionLabelSeparator{rulebar}{\enspace\textcolor{sea}{\textbar}\enspace}
\renewcommand{\floatpagefraction}{.82}
\makeatletter
\renewcommand{\section}{\@startsection{section}{1}{0pt}{-12pt plus -2pt minus -1pt}{4pt}%
  {\normalfont\fontsize{16}{18}\selectfont\bfseries\color{ink}}}
\renewcommand{\subsection}{\@startsection{subsection}{2}{0pt}{-9pt plus -1pt minus -1pt}{2.5pt}%
  {\normalfont\sffamily\fontsize{12}{14}\selectfont\bfseries\color{ink}}}
\renewcommand{\paragraph}{\@startsection{paragraph}{4}{0pt}{5pt plus 1pt minus 1pt}{-.55em}%
  {\normalfont\normalsize\bfseries\color{ink}}}
\renewcommand{\@seccntformat}[1]{\textcolor{sea}{\csname the#1\endcsname}\enspace}
\makeatother
\renewenvironment{abstract}{\par\vspace{3pt}%
  {\sffamily\bfseries\color{sea}Abstract\par}\vspace{-1pt}%
  \fontsize{10.5}{12.5}\selectfont\ignorespaces}{\par}
\usepackage{amsmath,amssymb,xspace}
\usepackage[capitalize,noabbrev]{cleveref}
\definecolor{muted}{HTML}{4A6170}
\newcommand{\bench}{\mbox{PCBA-Bench}\xspace}
\newcommand{\hd}[1]{\textcolor{muted}{#1}}
\makeatletter
\@namedef{n@ag.area.k}{0.89}
\@namedef{n@ag.area.n}{215}
\@namedef{n@ag.area.o}{91}
\@namedef{n@ag.cause.k}{0.70}
\@namedef{n@ag.cause.n}{46}
\@namedef{n@ag.cause.o}{80}
\@namedef{n@ag.check.k}{0.91}
\@namedef{n@ag.check.n}{276}
\@namedef{n@ag.check.o}{93}
\@namedef{n@ag.cover.k}{0.77}
\@namedef{n@ag.cover.n}{276}
\@namedef{n@ag.cover.o}{88}
\@namedef{n@ag.kind.k}{0.90}
\@namedef{n@ag.kind.n}{154}
\@namedef{n@ag.kind.o}{92}
\@namedef{n@ag.knowledge.k}{0.90}
\@namedef{n@ag.knowledge.n}{46}
\@namedef{n@ag.knowledge.o}{93}
\@namedef{n@ag.lacked.k}{0.87}
\@namedef{n@ag.lacked.n}{46}
\@namedef{n@ag.lacked.o}{96}
\@namedef{n@ag.left_out.k}{0.84}
\@namedef{n@ag.left_out.n}{65}
\@namedef{n@ag.left_out.o}{86}
\@namedef{n@ag.pass_how.k}{0.84}
\@namedef{n@ag.pass_how.n}{65}
\@namedef{n@ag.pass_how.o}{88}
\@namedef{n@ag.reason.k}{0.59}
\@namedef{n@ag.reason.n}{76}
\@namedef{n@ag.reason.o}{68}
\@namedef{n@ag.result.k}{0.65}
\@namedef{n@ag.result.n}{276}
\@namedef{n@ag.result.o}{80}
\@namedef{n@ag.same.k}{0.60}
\@namedef{n@ag.same.n}{65}
\@namedef{n@ag.same.o}{89}
\@namedef{n@ag.same_assumption.k}{0.40}
\@namedef{n@ag.same_assumption.n}{65}
\@namedef{n@ag.same_assumption.o}{83}
\@namedef{n@ag.supplied.k}{0.40}
\@namedef{n@ag.supplied.n}{65}
\@namedef{n@ag.supplied.o}{63}
\@namedef{n@ar.analog_signal.astra}{0.0}
\@namedef{n@ar.analog_signal.astra.k}{0}
\@namedef{n@ar.analog_signal.ds}{24.6}
\@namedef{n@ar.analog_signal.ds.k}{14}
\@namedef{n@ar.analog_signal.gemini}{7.4}
\@namedef{n@ar.analog_signal.gemini.k}{5}
\@namedef{n@ar.analog_signal.n}{72}
\@namedef{n@ar.analog_signal.opus}{2.9}
\@namedef{n@ar.analog_signal.opus.k}{2}
\@namedef{n@ar.dc_values.astra}{5.5}
\@namedef{n@ar.dc_values.astra.k}{6}
\@namedef{n@ar.dc_values.ds}{21.0}
\@namedef{n@ar.dc_values.ds.k}{17}
\@namedef{n@ar.dc_values.gemini}{12.6}
\@namedef{n@ar.dc_values.gemini.k}{14}
\@namedef{n@ar.dc_values.n}{113}
\@namedef{n@ar.dc_values.opus}{3.6}
\@namedef{n@ar.dc_values.opus.k}{4}
\@namedef{n@ar.evidence.astra}{13.0}
\@namedef{n@ar.evidence.astra.k}{3}
\@namedef{n@ar.evidence.ds}{27.3}
\@namedef{n@ar.evidence.ds.k}{6}
\@namedef{n@ar.evidence.gemini}{8.7}
\@namedef{n@ar.evidence.gemini.k}{2}
\@namedef{n@ar.evidence.n}{23}
\@namedef{n@ar.evidence.opus}{4.3}
\@namedef{n@ar.evidence.opus.k}{1}
\@namedef{n@ar.files_layout.astra}{0.7}
\@namedef{n@ar.files_layout.astra.k}{2}
\@namedef{n@ar.files_layout.ds}{11.2}
\@namedef{n@ar.files_layout.ds.k}{29}
\@namedef{n@ar.files_layout.gemini}{1.3}
\@namedef{n@ar.files_layout.gemini.k}{4}
\@namedef{n@ar.files_layout.n}{298}
\@namedef{n@ar.files_layout.opus}{1.0}
\@namedef{n@ar.files_layout.opus.k}{3}
\@namedef{n@ar.firmware_logic.astra}{5.1}
\@namedef{n@ar.firmware_logic.astra.k}{6}
\@namedef{n@ar.firmware_logic.ds}{29.0}
\@namedef{n@ar.firmware_logic.ds.k}{27}
\@namedef{n@ar.firmware_logic.gemini}{6.7}
\@namedef{n@ar.firmware_logic.gemini.k}{8}
\@namedef{n@ar.firmware_logic.n}{123}
\@namedef{n@ar.firmware_logic.opus}{5.0}
\@namedef{n@ar.firmware_logic.opus.k}{6}
\@namedef{n@ar.firmware_timing.astra}{3.8}
\@namedef{n@ar.firmware_timing.astra.k}{1}
\@namedef{n@ar.firmware_timing.ds}{27.8}
\@namedef{n@ar.firmware_timing.ds.k}{5}
\@namedef{n@ar.firmware_timing.gemini}{11.5}
\@namedef{n@ar.firmware_timing.gemini.k}{3}
\@namedef{n@ar.firmware_timing.n}{26}
\@namedef{n@ar.firmware_timing.opus}{0.0}
\@namedef{n@ar.firmware_timing.opus.k}{0}
\@namedef{n@ar.power_dynamics.astra}{3.5}
\@namedef{n@ar.power_dynamics.astra.k}{3}
\@namedef{n@ar.power_dynamics.ds}{14.3}
\@namedef{n@ar.power_dynamics.ds.k}{10}
\@namedef{n@ar.power_dynamics.gemini}{5.7}
\@namedef{n@ar.power_dynamics.gemini.k}{5}
\@namedef{n@ar.power_dynamics.n}{92}
\@namedef{n@ar.power_dynamics.opus}{5.6}
\@namedef{n@ar.power_dynamics.opus.k}{5}
\@namedef{n@ar.protection.astra}{5.5}
\@namedef{n@ar.protection.astra.k}{10}
\@namedef{n@ar.protection.ds}{19.8}
\@namedef{n@ar.protection.ds.k}{25}
\@namedef{n@ar.protection.gemini}{14.6}
\@namedef{n@ar.protection.gemini.k}{26}
\@namedef{n@ar.protection.n}{189}
\@namedef{n@ar.protection.opus}{6.1}
\@namedef{n@ar.protection.opus.k}{11}
\@namedef{n@ar.protocol.astra}{3.4}
\@namedef{n@ar.protocol.astra.k}{1}
\@namedef{n@ar.protocol.ds}{33.3}
\@namedef{n@ar.protocol.ds.k}{6}
\@namedef{n@ar.protocol.gemini}{11.5}
\@namedef{n@ar.protocol.gemini.k}{3}
\@namedef{n@ar.protocol.n}{31}
\@namedef{n@ar.protocol.opus}{3.7}
\@namedef{n@ar.protocol.opus.k}{1}
\@namedef{n@ar.wiring.astra}{0.0}
\@namedef{n@ar.wiring.astra.k}{0}
\@namedef{n@ar.wiring.ds}{2.5}
\@namedef{n@ar.wiring.ds.k}{1}
\@namedef{n@ar.wiring.gemini}{2.1}
\@namedef{n@ar.wiring.gemini.k}{1}
\@namedef{n@ar.wiring.n}{47}
\@namedef{n@ar.wiring.opus}{0.0}
\@namedef{n@ar.wiring.opus.k}{0}
\@namedef{n@at.left}{93}
\@namedef{n@at.med}{22}
\@namedef{n@at.n}{157}
\@namedef{n@c.corner.astra}{4.3}
\@namedef{n@c.corner.astra.k}{4}
\@namedef{n@c.corner.ds}{16.0}
\@namedef{n@c.corner.ds.k}{12}
\@namedef{n@c.corner.gemini}{10.4}
\@namedef{n@c.corner.gemini.k}{10}
\@namedef{n@c.corner.n}{97}
\@namedef{n@c.corner.opus}{4.3}
\@namedef{n@c.corner.opus.k}{4}
\@namedef{n@c.dyn.astra}{5.1}
\@namedef{n@c.dyn.astra.k}{26}
\@namedef{n@c.dyn.ds}{24.7}
\@namedef{n@c.dyn.ds.k}{93}
\@namedef{n@c.dyn.gemini}{10.7}
\@namedef{n@c.dyn.gemini.k}{54}
\@namedef{n@c.dyn.n}{531}
\@namedef{n@c.dyn.opus}{4.9}
\@namedef{n@c.dyn.opus.k}{25}
\@namedef{n@c.dynshare.astra}{81}
\@namedef{n@c.dynshare.ds}{66}
\@namedef{n@c.dynshare.gemini}{76}
\@namedef{n@c.dynshare.opus}{76}
\@namedef{n@c.fault.astra}{7.6}
\@namedef{n@c.fault.astra.k}{13}
\@namedef{n@c.fault.ds}{26.7}
\@namedef{n@c.fault.ds.k}{32}
\@namedef{n@c.fault.gemini}{15.4}
\@namedef{n@c.fault.gemini.k}{26}
\@namedef{n@c.fault.n}{178}
\@namedef{n@c.fault.opus}{7.0}
\@namedef{n@c.fault.opus.k}{12}
\@namedef{n@c.norm.astra}{0.5}
\@namedef{n@c.norm.astra.k}{2}
\@namedef{n@c.norm.ds}{10.5}
\@namedef{n@c.norm.ds.k}{35}
\@namedef{n@c.norm.gemini}{1.8}
\@namedef{n@c.norm.gemini.k}{7}
\@namedef{n@c.norm.n}{386}
\@namedef{n@c.norm.opus}{1.1}
\@namedef{n@c.norm.opus.k}{4}
\@namedef{n@c.trans.astra}{3.8}
\@namedef{n@c.trans.astra.k}{13}
\@namedef{n@c.trans.ds}{23.8}
\@namedef{n@c.trans.ds.k}{61}
\@namedef{n@c.trans.gemini}{8.4}
\@namedef{n@c.trans.gemini.k}{28}
\@namedef{n@c.trans.n}{353}
\@namedef{n@c.trans.opus}{3.9}
\@namedef{n@c.trans.opus.k}{13}
\@namedef{n@c3.dc_values.astra}{4.7}
\@namedef{n@c3.dc_values.gemini}{11.3}
\@namedef{n@c3.dc_values.opus}{3.8}
\@namedef{n@c3.firmware_logic.astra}{5.4}
\@namedef{n@c3.firmware_logic.gemini}{7.1}
\@namedef{n@c3.firmware_logic.opus}{4.5}
\@namedef{n@c3.n}{930}
\@namedef{n@c3.protection.astra}{4.2}
\@namedef{n@c3.protection.gemini}{13.9}
\@namedef{n@c3.protection.opus}{5.5}
\@namedef{n@c4.dc_values.astra}{6.4}
\@namedef{n@c4.dc_values.ds}{20.5}
\@namedef{n@c4.dc_values.gemini}{7.7}
\@namedef{n@c4.dc_values.opus}{3.8}
\@namedef{n@c4.firmware_logic.astra}{5.7}
\@namedef{n@c4.firmware_logic.ds}{29.5}
\@namedef{n@c4.firmware_logic.gemini}{6.8}
\@namedef{n@c4.firmware_logic.opus}{5.7}
\@namedef{n@c4.n}{753}
\@namedef{n@c4.protection.astra}{5.9}
\@namedef{n@c4.protection.ds}{19.5}
\@namedef{n@c4.protection.gemini}{11.0}
\@namedef{n@c4.protection.opus}{5.1}
\@namedef{n@ch.all.fixed}{15}
\@namedef{n@ch.all.lost}{108}
\@namedef{n@ch.all.lostp}{32}
\@namedef{n@ch.all.other}{44}
\@namedef{n@ch.all.passed}{111}
\@namedef{n@ch.all.req}{170}
\@namedef{n@ch.all.shared}{84}
\@namedef{n@ch.all.sub}{335}
\@namedef{n@ch.bot.fixed}{7}
\@namedef{n@ch.bot.lost}{67}
\@namedef{n@ch.bot.lostp}{45}
\@namedef{n@ch.bot.other}{39}
\@namedef{n@ch.bot.passed}{75}
\@namedef{n@ch.bot.req}{121}
\@namedef{n@ch.bot.shared}{59}
\@namedef{n@ch.bot.sub}{150}
\@namedef{n@ch.top.fixed}{8}
\@namedef{n@ch.top.lost}{41}
\@namedef{n@ch.top.lostp}{22}
\@namedef{n@ch.top.other}{5}
\@namedef{n@ch.top.passed}{36}
\@namedef{n@ch.top.req}{49}
\@namedef{n@ch.top.shared}{25}
\@namedef{n@ch.top.sub}{185}
\@namedef{n@cl.astra.all}{1}
\@namedef{n@cl.astra.allbad}{1}
\@namedef{n@cl.astra.allbadp}{100}
\@namedef{n@cl.astra.fail.claimed}{25}
\@namedef{n@cl.astra.fail.n}{32}
\@namedef{n@cl.astra.fail.open}{53}
\@namedef{n@cl.astra.fail.openk}{17}
\@namedef{n@cl.astra.n}{100}
\@namedef{n@cl.astra.op0}{3.8}
\@namedef{n@cl.astra.op1}{3.7}
\@namedef{n@cl.astra.pass.claimed}{43}
\@namedef{n@cl.astra.pass.n}{412}
\@namedef{n@cl.astra.pass.open}{32}
\@namedef{n@cl.astra.pass.openk}{132}
\@namedef{n@cl.ds.all}{52}
\@namedef{n@cl.ds.allbad}{31}
\@namedef{n@cl.ds.allbadp}{60}
\@namedef{n@cl.ds.fail.claimed}{61}
\@namedef{n@cl.ds.fail.n}{75}
\@namedef{n@cl.ds.fail.open}{1}
\@namedef{n@cl.ds.fail.openk}{1}
\@namedef{n@cl.ds.n}{57}
\@namedef{n@cl.ds.op0}{0.2}
\@namedef{n@cl.ds.op1}{0.0}
\@namedef{n@cl.ds.pass.claimed}{56}
\@namedef{n@cl.ds.pass.n}{159}
\@namedef{n@cl.ds.pass.open}{3}
\@namedef{n@cl.ds.pass.openk}{4}
\@namedef{n@cl.gemini.all}{89}
\@namedef{n@cl.gemini.allbad}{36}
\@namedef{n@cl.gemini.allbadp}{40}
\@namedef{n@cl.gemini.fail.claimed}{93}
\@namedef{n@cl.gemini.fail.n}{70}
\@namedef{n@cl.gemini.fail.open}{3}
\@namedef{n@cl.gemini.fail.openk}{2}
\@namedef{n@cl.gemini.n}{99}
\@namedef{n@cl.gemini.op0}{0.3}
\@namedef{n@cl.gemini.op1}{0.1}
\@namedef{n@cl.gemini.pass.claimed}{89}
\@namedef{n@cl.gemini.pass.n}{363}
\@namedef{n@cl.gemini.pass.open}{2}
\@namedef{n@cl.gemini.pass.openk}{8}
\@namedef{n@cl.opus.all}{0}
\@namedef{n@cl.opus.allbad}{0}
\@namedef{n@cl.opus.fail.claimed}{29}
\@namedef{n@cl.opus.fail.n}{28}
\@namedef{n@cl.opus.fail.open}{64}
\@namedef{n@cl.opus.fail.openk}{18}
\@namedef{n@cl.opus.n}{91}
\@namedef{n@cl.opus.op0}{8.8}
\@namedef{n@cl.opus.op1}{8.3}
\@namedef{n@cl.opus.pass.claimed}{36}
\@namedef{n@cl.opus.pass.n}{379}
\@namedef{n@cl.opus.pass.open}{53}
\@namedef{n@cl.opus.pass.openk}{202}
\@namedef{n@dd.astra}{5}
\@namedef{n@dd.astra.hi}{7}
\@namedef{n@dd.astra.lo}{2}
\@namedef{n@dd.ds}{14}
\@namedef{n@dd.ds.hi}{22}
\@namedef{n@dd.ds.lo}{7}
\@namedef{n@dd.gemini}{9}
\@namedef{n@dd.gemini.hi}{14}
\@namedef{n@dd.gemini.lo}{5}
\@namedef{n@dd.opus}{4}
\@namedef{n@dd.opus.hi}{6}
\@namedef{n@dd.opus.lo}{2}
\@namedef{n@de.astra}{21}
\@namedef{n@de.ds}{65}
\@namedef{n@de.gemini}{48}
\@namedef{n@de.opus}{23}
\@namedef{n@dp.all.astra}{74}
\@namedef{n@dp.all.ds}{33}
\@namedef{n@dp.all.gemini}{54}
\@namedef{n@dp.all.opus}{69}
\@namedef{n@dp.corner.astra}{92}
\@namedef{n@dp.corner.ds}{63}
\@namedef{n@dp.corner.gemini}{82}
\@namedef{n@dp.corner.opus}{89}
\@namedef{n@dp.rest.astra}{95}
\@namedef{n@dp.rest.ds}{70}
\@namedef{n@dp.rest.gemini}{90}
\@namedef{n@dp.rest.opus}{93}
\@namedef{n@dp.tool.astra}{95}
\@namedef{n@dp.tool.ds}{84}
\@namedef{n@dp.tool.gemini}{95}
\@namedef{n@dp.tool.opus}{96}
\@namedef{n@dp.trans.astra}{82}
\@namedef{n@dp.trans.ds}{37}
\@namedef{n@dp.trans.gemini}{66}
\@namedef{n@dp.trans.opus}{77}
\@namedef{n@ds.change.med}{100}
\@namedef{n@ds.change.n}{66}
\@namedef{n@ds.change.same}{44}
\@namedef{n@ds.design.med}{25}
\@namedef{n@ds.design.n}{54}
\@namedef{n@ds.design.same}{3}
\@namedef{n@ds.fp.astra}{52}
\@namedef{n@ds.fp.ds}{52}
\@namedef{n@ds.fp.gemini}{59}
\@namedef{n@ds.fp.opus}{60}
\@namedef{n@ds.sub.astra}{100}
\@namedef{n@ds.sub.ds}{88}
\@namedef{n@ds.sub.gemini}{100}
\@namedef{n@ds.sub.opus}{97}
\@namedef{n@ds.upgrade.med}{86}
\@namedef{n@ds.upgrade.n}{86}
\@namedef{n@ds.upgrade.same}{38}
\@namedef{n@ev.astra}{7}
\@namedef{n@ev.away}{39}
\@namedef{n@ev.away.astra}{3}
\@namedef{n@ev.away.ds}{21}
\@namedef{n@ev.away.gemini}{8}
\@namedef{n@ev.away.opus}{7}
\@namedef{n@ev.cause}{3}
\@namedef{n@ev.cause.astra}{0}
\@namedef{n@ev.cause.ds}{2}
\@namedef{n@ev.cause.gemini}{1}
\@namedef{n@ev.cause.opus}{0}
\@namedef{n@ev.claimed}{84}
\@namedef{n@ev.ds}{26}
\@namedef{n@ev.file}{53}
\@namedef{n@ev.file.astra}{6}
\@namedef{n@ev.file.ds}{22}
\@namedef{n@ev.file.gemini}{18}
\@namedef{n@ev.file.opus}{7}
\@namedef{n@ev.gemini}{19}
\@namedef{n@ev.n}{66}
\@namedef{n@ev.negl}{2}
\@namedef{n@ev.negl.astra}{0}
\@namedef{n@ev.negl.ds}{2}
\@namedef{n@ev.negl.gemini}{0}
\@namedef{n@ev.negl.opus}{0}
\@namedef{n@ev.no}{23}
\@namedef{n@ev.no.astra}{4}
\@namedef{n@ev.no.ds}{5}
\@namedef{n@ev.no.gemini}{9}
\@namedef{n@ev.no.opus}{5}
\@namedef{n@ev.opus}{14}
\@namedef{n@ev.own}{13}
\@namedef{n@ev.own.astra}{1}
\@namedef{n@ev.own.ds}{4}
\@namedef{n@ev.own.gemini}{1}
\@namedef{n@ev.own.opus}{7}
\@namedef{n@ev.p}{42}
\@namedef{n@ev.reading}{20}
\@namedef{n@ev.reading.astra}{0}
\@namedef{n@ev.reading.ds}{13}
\@namedef{n@ev.reading.gemini}{5}
\@namedef{n@ev.reading.opus}{2}
\@namedef{n@ev.scope}{11}
\@namedef{n@ev.scope.astra}{1}
\@namedef{n@ev.scope.ds}{4}
\@namedef{n@ev.scope.gemini}{1}
\@namedef{n@ev.scope.opus}{5}
\@namedef{n@ev.tried}{4}
\@namedef{n@ev.tried.astra}{0}
\@namedef{n@ev.tried.ds}{0}
\@namedef{n@ev.tried.gemini}{2}
\@namedef{n@ev.tried.opus}{2}
\@namedef{n@f.astra}{32}
\@namedef{n@f.ds}{140}
\@namedef{n@f.gemini}{71}
\@namedef{n@f.opus}{33}
\@namedef{n@fa.astra}{27}
\@namedef{n@fa.astra.lost}{23}
\@namedef{n@fa.astra.lostall}{26}
\@namedef{n@fa.astra.one}{19}
\@namedef{n@fa.ds}{103}
\@namedef{n@fa.ds.lost}{64}
\@namedef{n@fa.ds.lostall}{75}
\@namedef{n@fa.ds.one}{36}
\@namedef{n@fa.gemini}{55}
\@namedef{n@fa.gemini.lost}{43}
\@namedef{n@fa.gemini.lostall}{44}
\@namedef{n@fa.gemini.one}{33}
\@namedef{n@fa.max}{9}
\@namedef{n@fa.multi}{54}
\@namedef{n@fa.n}{215}
\@namedef{n@fa.opus}{30}
\@namedef{n@fa.opus.lost}{28}
\@namedef{n@fa.opus.lostall}{30}
\@namedef{n@fa.opus.one}{26}
\@namedef{n@fa.req}{319}
\@namedef{n@fa.top.any}{56}
\@namedef{n@fa.top.lost}{51}
\@namedef{n@fa.top.one}{45}
\@namedef{n@fc.astra.design}{17}
\@namedef{n@fc.astra.test}{8}
\@namedef{n@fc.c.both}{4}
\@namedef{n@fc.c.design}{58}
\@namedef{n@fc.c.loosened}{5}
\@namedef{n@fc.c.nothing}{46}
\@namedef{n@fc.c.test}{58}
\@namedef{n@fc.design}{81}
\@namedef{n@fc.ds.design}{22}
\@namedef{n@fc.ds.test}{14}
\@namedef{n@fc.gemini.design}{12}
\@namedef{n@fc.gemini.test}{22}
\@namedef{n@fc.n}{171}
\@namedef{n@fc.opus.design}{30}
\@namedef{n@fc.opus.test}{32}
\@namedef{n@fc.test}{76}
\@namedef{n@fc.unclear}{14}
\@namedef{n@g.board}{6}
\@namedef{n@g.board.hi}{10}
\@namedef{n@g.board.lo}{3}
\@namedef{n@g.board.n}{538}
\@namedef{n@g.both}{12}
\@namedef{n@g.both.hi}{17}
\@namedef{n@g.both.lo}{7}
\@namedef{n@g.both.n}{370}
\@namedef{n@g.brief}{11}
\@namedef{n@g.brief.hi}{16}
\@namedef{n@g.brief.lo}{7}
\@namedef{n@g.brief.n}{160}
\@namedef{n@g.corner}{9}
\@namedef{n@g.corner.hi}{15}
\@namedef{n@g.corner.lo}{4}
\@namedef{n@g.corner.n}{97}
\@namedef{n@g.fault}{13}
\@namedef{n@g.fault.hi}{19}
\@namedef{n@g.fault.lo}{7}
\@namedef{n@g.fault.n}{178}
\@namedef{n@g.file}{9}
\@namedef{n@g.file.hi}{12}
\@namedef{n@g.file.lo}{6}
\@namedef{n@g.file.n}{809}
\@namedef{n@g.implied}{1}
\@namedef{n@g.implied.hi}{4}
\@namedef{n@g.implied.lo}{0}
\@namedef{n@g.implied.n}{45}
\@namedef{n@g.norm}{5}
\@namedef{n@g.norm.hi}{8}
\@namedef{n@g.norm.lo}{3}
\@namedef{n@g.norm.n}{386}
\@namedef{n@g.notool}{9}
\@namedef{n@g.notool.hi}{12}
\@namedef{n@g.notool.lo}{6}
\@namedef{n@g.notool.n}{889}
\@namedef{n@g.tool}{6}
\@namedef{n@g.tool.hi}{10}
\@namedef{n@g.tool.lo}{2}
\@namedef{n@g.tool.n}{125}
\@namedef{n@g.trans}{11}
\@namedef{n@g.trans.hi}{15}
\@namedef{n@g.trans.lo}{8}
\@namedef{n@g.trans.n}{353}
\@namedef{n@gp.astra.n}{31}
\@namedef{n@gp.astra.nos}{16}
\@namedef{n@gp.astra.nosp}{52}
\@namedef{n@gp.astra.samep}{81}
\@namedef{n@gp.ds.n}{103}
\@namedef{n@gp.ds.nos}{41}
\@namedef{n@gp.ds.nosp}{40}
\@namedef{n@gp.ds.samep}{81}
\@namedef{n@gp.gemini.n}{69}
\@namedef{n@gp.gemini.nos}{30}
\@namedef{n@gp.gemini.nosp}{43}
\@namedef{n@gp.gemini.samep}{86}
\@namedef{n@gp.n}{233}
\@namedef{n@gp.nosp}{40}
\@namedef{n@gp.opus.n}{30}
\@namedef{n@gp.opus.nos}{6}
\@namedef{n@gp.opus.nosp}{20}
\@namedef{n@gp.opus.samep}{57}
\@namedef{n@gp.same}{184}
\@namedef{n@gp.same.hi}{85}
\@namedef{n@gp.same.lo}{72}
\@namedef{n@gp.samep}{79}
\@namedef{n@gp.yesp}{54}
\@namedef{n@gq.n}{148}
\@namedef{n@gq.same}{118}
\@namedef{n@gq.samep}{80}
\@namedef{n@kd.command}{16}
\@namedef{n@kd.command.astra}{3}
\@namedef{n@kd.command.ds}{8}
\@namedef{n@kd.command.gemini}{4}
\@namedef{n@kd.command.opus}{1}
\@namedef{n@kd.command.p}{10}
\@namedef{n@kd.ideal}{12}
\@namedef{n@kd.ideal.astra}{1}
\@namedef{n@kd.ideal.ds}{5}
\@namedef{n@kd.ideal.gemini}{4}
\@namedef{n@kd.ideal.opus}{2}
\@namedef{n@kd.ideal.p}{8}
\@namedef{n@kd.limit}{29}
\@namedef{n@kd.limit.astra}{4}
\@namedef{n@kd.limit.ds}{12}
\@namedef{n@kd.limit.gemini}{6}
\@namedef{n@kd.limit.opus}{7}
\@namedef{n@kd.limit.p}{18}
\@namedef{n@kd.recovery}{24}
\@namedef{n@kd.recovery.astra}{2}
\@namedef{n@kd.recovery.ds}{13}
\@namedef{n@kd.recovery.gemini}{6}
\@namedef{n@kd.recovery.opus}{3}
\@namedef{n@kd.recovery.p}{15}
\@namedef{n@kd.side}{25}
\@namedef{n@kd.side.astra}{3}
\@namedef{n@kd.side.ds}{10}
\@namedef{n@kd.side.gemini}{11}
\@namedef{n@kd.side.opus}{1}
\@namedef{n@kd.side.p}{16}
\@namedef{n@kd.steady}{24}
\@namedef{n@kd.steady.astra}{5}
\@namedef{n@kd.steady.ds}{3}
\@namedef{n@kd.steady.gemini}{9}
\@namedef{n@kd.steady.opus}{7}
\@namedef{n@kd.steady.p}{15}
\@namedef{n@kd.textbook}{52}
\@namedef{n@kd.textbook.astra}{9}
\@namedef{n@kd.textbook.ds}{16}
\@namedef{n@kd.textbook.gemini}{17}
\@namedef{n@kd.textbook.opus}{10}
\@namedef{n@kd.textbook.p}{33}
\@namedef{n@ld.all.a.analog_signal}{3}
\@namedef{n@ld.all.a.analog_signal.n}{72}
\@namedef{n@ld.all.a.dc_values}{7}
\@namedef{n@ld.all.a.dc_values.n}{113}
\@namedef{n@ld.all.a.files_layout}{1}
\@namedef{n@ld.all.a.files_layout.n}{298}
\@namedef{n@ld.all.a.firmware_logic}{6}
\@namedef{n@ld.all.a.firmware_logic.n}{123}
\@namedef{n@ld.all.a.power_dynamics}{5}
\@namedef{n@ld.all.a.power_dynamics.n}{92}
\@namedef{n@ld.all.a.protection}{9}
\@namedef{n@ld.all.a.protection.n}{189}
\@namedef{n@ld.all.astra}{26}
\@namedef{n@ld.all.astra.A}{13}
\@namedef{n@ld.all.astra.U}{6}
\@namedef{n@ld.all.astra.p}{17}
\@namedef{n@ld.all.astra.s}{74}
\@namedef{n@ld.all.ds}{75}
\@namedef{n@ld.all.ds.A}{21}
\@namedef{n@ld.all.ds.U}{28}
\@namedef{n@ld.all.ds.p}{57}
\@namedef{n@ld.all.ds.s}{25}
\@namedef{n@ld.all.every}{17}
\@namedef{n@ld.all.gemini}{44}
\@namedef{n@ld.all.gemini.A}{22}
\@namedef{n@ld.all.gemini.U}{4}
\@namedef{n@ld.all.gemini.p}{27}
\@namedef{n@ld.all.gemini.s}{56}
\@namedef{n@ld.all.k.command_as_state}{16}
\@namedef{n@ld.all.k.handoff}{7}
\@namedef{n@ld.all.k.ideal_connection}{12}
\@namedef{n@ld.all.k.limit_misapplied}{29}
\@namedef{n@ld.all.k.recovery_rule}{24}
\@namedef{n@ld.all.k.side_pin}{25}
\@namedef{n@ld.all.k.steady_state}{24}
\@namedef{n@ld.all.lack}{43}
\@namedef{n@ld.all.lackp}{27}
\@namedef{n@ld.all.n}{100}
\@namedef{n@ld.all.none}{14}
\@namedef{n@ld.all.opus}{30}
\@namedef{n@ld.all.opus.A}{19}
\@namedef{n@ld.all.opus.U}{8}
\@namedef{n@ld.all.opus.p}{20}
\@namedef{n@ld.all.opus.s}{70}
\@namedef{n@ld.all.wd}{157}
\@namedef{n@ld.audio.a.analog_signal}{4}
\@namedef{n@ld.audio.a.analog_signal.n}{20}
\@namedef{n@ld.audio.a.dc_values}{0}
\@namedef{n@ld.audio.a.dc_values.n}{11}
\@namedef{n@ld.audio.a.files_layout}{2}
\@namedef{n@ld.audio.a.files_layout.n}{54}
\@namedef{n@ld.audio.a.firmware_logic}{12}
\@namedef{n@ld.audio.a.firmware_logic.n}{20}
\@namedef{n@ld.audio.a.power_dynamics}{7}
\@namedef{n@ld.audio.a.power_dynamics.n}{21}
\@namedef{n@ld.audio.a.protection}{0}
\@namedef{n@ld.audio.a.protection.n}{11}
\@namedef{n@ld.audio.astra}{7}
\@namedef{n@ld.audio.astra.A}{2}
\@namedef{n@ld.audio.astra.U}{2}
\@namedef{n@ld.audio.astra.p}{19}
\@namedef{n@ld.audio.astra.s}{12}
\@namedef{n@ld.audio.ds}{14}
\@namedef{n@ld.audio.ds.A}{2}
\@namedef{n@ld.audio.ds.U}{5}
\@namedef{n@ld.audio.ds.p}{54}
\@namedef{n@ld.audio.ds.s}{5}
\@namedef{n@ld.audio.every}{4}
\@namedef{n@ld.audio.gemini}{9}
\@namedef{n@ld.audio.gemini.A}{3}
\@namedef{n@ld.audio.gemini.U}{2}
\@namedef{n@ld.audio.gemini.p}{27}
\@namedef{n@ld.audio.gemini.s}{10}
\@namedef{n@ld.audio.k.command_as_state}{3}
\@namedef{n@ld.audio.k.handoff}{6}
\@namedef{n@ld.audio.k.ideal_connection}{1}
\@namedef{n@ld.audio.k.limit_misapplied}{1}
\@namedef{n@ld.audio.k.recovery_rule}{1}
\@namedef{n@ld.audio.k.side_pin}{7}
\@namedef{n@ld.audio.k.steady_state}{2}
\@namedef{n@ld.audio.lack}{11}
\@namedef{n@ld.audio.lackp}{46}
\@namedef{n@ld.audio.n}{19}
\@namedef{n@ld.audio.none}{3}
\@namedef{n@ld.audio.opus}{6}
\@namedef{n@ld.audio.opus.A}{3}
\@namedef{n@ld.audio.opus.U}{2}
\@namedef{n@ld.audio.opus.p}{16}
\@namedef{n@ld.audio.opus.s}{13}
\@namedef{n@ld.audio.wd}{24}
\@namedef{n@ld.battery.a.analog_signal}{0}
\@namedef{n@ld.battery.a.analog_signal.n}{2}
\@namedef{n@ld.battery.a.dc_values}{15}
\@namedef{n@ld.battery.a.dc_values.n}{28}
\@namedef{n@ld.battery.a.files_layout}{2}
\@namedef{n@ld.battery.a.files_layout.n}{46}
\@namedef{n@ld.battery.a.firmware_logic}{8}
\@namedef{n@ld.battery.a.firmware_logic.n}{14}
\@namedef{n@ld.battery.a.power_dynamics}{0}
\@namedef{n@ld.battery.a.power_dynamics.n}{15}
\@namedef{n@ld.battery.a.protection}{3}
\@namedef{n@ld.battery.a.protection.n}{40}
\@namedef{n@ld.battery.astra}{6}
\@namedef{n@ld.battery.astra.A}{3}
\@namedef{n@ld.battery.astra.U}{1}
\@namedef{n@ld.battery.astra.p}{27}
\@namedef{n@ld.battery.astra.s}{9}
\@namedef{n@ld.battery.ds}{12}
\@namedef{n@ld.battery.ds.A}{2}
\@namedef{n@ld.battery.ds.U}{5}
\@namedef{n@ld.battery.ds.p}{65}
\@namedef{n@ld.battery.ds.s}{3}
\@namedef{n@ld.battery.every}{2}
\@namedef{n@ld.battery.gemini}{9}
\@namedef{n@ld.battery.gemini.A}{6}
\@namedef{n@ld.battery.gemini.U}{1}
\@namedef{n@ld.battery.gemini.p}{33}
\@namedef{n@ld.battery.gemini.s}{6}
\@namedef{n@ld.battery.k.command_as_state}{3}
\@namedef{n@ld.battery.k.handoff}{0}
\@namedef{n@ld.battery.k.ideal_connection}{5}
\@namedef{n@ld.battery.k.limit_misapplied}{5}
\@namedef{n@ld.battery.k.recovery_rule}{1}
\@namedef{n@ld.battery.k.side_pin}{6}
\@namedef{n@ld.battery.k.steady_state}{5}
\@namedef{n@ld.battery.lack}{11}
\@namedef{n@ld.battery.lackp}{37}
\@namedef{n@ld.battery.n}{15}
\@namedef{n@ld.battery.none}{3}
\@namedef{n@ld.battery.opus}{3}
\@namedef{n@ld.battery.opus.A}{3}
\@namedef{n@ld.battery.opus.U}{0}
\@namedef{n@ld.battery.opus.p}{13}
\@namedef{n@ld.battery.opus.s}{12}
\@namedef{n@ld.battery.wd}{30}
\@namedef{n@ld.change.a.analog_signal}{2}
\@namedef{n@ld.change.a.analog_signal.n}{15}
\@namedef{n@ld.change.a.dc_values}{2}
\@namedef{n@ld.change.a.dc_values.n}{32}
\@namedef{n@ld.change.a.files_layout}{1}
\@namedef{n@ld.change.a.files_layout.n}{86}
\@namedef{n@ld.change.a.firmware_logic}{0}
\@namedef{n@ld.change.a.firmware_logic.n}{23}
\@namedef{n@ld.change.a.power_dynamics}{8}
\@namedef{n@ld.change.a.power_dynamics.n}{25}
\@namedef{n@ld.change.a.protection}{2}
\@namedef{n@ld.change.a.protection.n}{35}
\@namedef{n@ld.change.astra}{4}
\@namedef{n@ld.change.astra.A}{1}
\@namedef{n@ld.change.astra.U}{2}
\@namedef{n@ld.change.astra.p}{10}
\@namedef{n@ld.change.astra.s}{20}
\@namedef{n@ld.change.ds}{16}
\@namedef{n@ld.change.ds.A}{6}
\@namedef{n@ld.change.ds.U}{6}
\@namedef{n@ld.change.ds.p}{49}
\@namedef{n@ld.change.ds.s}{8}
\@namedef{n@ld.change.every}{6}
\@namedef{n@ld.change.gemini}{6}
\@namedef{n@ld.change.gemini.A}{5}
\@namedef{n@ld.change.gemini.U}{1}
\@namedef{n@ld.change.gemini.p}{14}
\@namedef{n@ld.change.gemini.s}{18}
\@namedef{n@ld.change.k.command_as_state}{2}
\@namedef{n@ld.change.k.handoff}{0}
\@namedef{n@ld.change.k.ideal_connection}{3}
\@namedef{n@ld.change.k.limit_misapplied}{5}
\@namedef{n@ld.change.k.recovery_rule}{2}
\@namedef{n@ld.change.k.side_pin}{2}
\@namedef{n@ld.change.k.steady_state}{4}
\@namedef{n@ld.change.lack}{3}
\@namedef{n@ld.change.lackp}{15}
\@namedef{n@ld.change.n}{24}
\@namedef{n@ld.change.none}{2}
\@namedef{n@ld.change.opus}{4}
\@namedef{n@ld.change.opus.A}{3}
\@namedef{n@ld.change.opus.U}{1}
\@namedef{n@ld.change.opus.p}{9}
\@namedef{n@ld.change.opus.s}{20}
\@namedef{n@ld.change.wd}{20}
\@namedef{n@ld.design.a.analog_signal}{6}
\@namedef{n@ld.design.a.analog_signal.n}{29}
\@namedef{n@ld.design.a.dc_values}{14}
\@namedef{n@ld.design.a.dc_values.n}{46}
\@namedef{n@ld.design.a.files_layout}{2}
\@namedef{n@ld.design.a.files_layout.n}{105}
\@namedef{n@ld.design.a.firmware_logic}{14}
\@namedef{n@ld.design.a.firmware_logic.n}{40}
\@namedef{n@ld.design.a.power_dynamics}{7}
\@namedef{n@ld.design.a.power_dynamics.n}{34}
\@namedef{n@ld.design.a.protection}{14}
\@namedef{n@ld.design.a.protection.n}{72}
\@namedef{n@ld.design.astra}{13}
\@namedef{n@ld.design.astra.A}{6}
\@namedef{n@ld.design.astra.U}{3}
\@namedef{n@ld.design.astra.p}{20}
\@namedef{n@ld.design.astra.s}{30}
\@namedef{n@ld.design.ds}{39}
\@namedef{n@ld.design.ds.A}{6}
\@namedef{n@ld.design.ds.U}{19}
\@namedef{n@ld.design.ds.p}{74}
\@namedef{n@ld.design.ds.s}{4}
\@namedef{n@ld.design.every}{3}
\@namedef{n@ld.design.gemini}{24}
\@namedef{n@ld.design.gemini.A}{9}
\@namedef{n@ld.design.gemini.U}{1}
\@namedef{n@ld.design.gemini.p}{37}
\@namedef{n@ld.design.gemini.s}{19}
\@namedef{n@ld.design.k.command_as_state}{11}
\@namedef{n@ld.design.k.handoff}{3}
\@namedef{n@ld.design.k.ideal_connection}{8}
\@namedef{n@ld.design.k.limit_misapplied}{7}
\@namedef{n@ld.design.k.recovery_rule}{11}
\@namedef{n@ld.design.k.side_pin}{22}
\@namedef{n@ld.design.k.steady_state}{10}
\@namedef{n@ld.design.lack}{32}
\@namedef{n@ld.design.lackp}{37}
\@namedef{n@ld.design.n}{43}
\@namedef{n@ld.design.none}{7}
\@namedef{n@ld.design.opus}{16}
\@namedef{n@ld.design.opus.A}{10}
\@namedef{n@ld.design.opus.U}{5}
\@namedef{n@ld.design.opus.p}{27}
\@namedef{n@ld.design.opus.s}{27}
\@namedef{n@ld.design.wd}{86}
\@namedef{n@ld.heat.a.analog_signal}{0}
\@namedef{n@ld.heat.a.analog_signal.n}{13}
\@namedef{n@ld.heat.a.dc_values}{0}
\@namedef{n@ld.heat.a.dc_values.n}{22}
\@namedef{n@ld.heat.a.files_layout}{0}
\@namedef{n@ld.heat.a.files_layout.n}{57}
\@namedef{n@ld.heat.a.firmware_logic}{0}
\@namedef{n@ld.heat.a.firmware_logic.n}{28}
\@namedef{n@ld.heat.a.power_dynamics}{4}
\@namedef{n@ld.heat.a.power_dynamics.n}{10}
\@namedef{n@ld.heat.a.protection}{3}
\@namedef{n@ld.heat.a.protection.n}{27}
\@namedef{n@ld.heat.astra}{1}
\@namedef{n@ld.heat.astra.A}{0}
\@namedef{n@ld.heat.astra.U}{1}
\@namedef{n@ld.heat.astra.p}{8}
\@namedef{n@ld.heat.astra.s}{11}
\@namedef{n@ld.heat.ds}{5}
\@namedef{n@ld.heat.ds.A}{4}
\@namedef{n@ld.heat.ds.U}{1}
\@namedef{n@ld.heat.ds.p}{26}
\@namedef{n@ld.heat.ds.s}{7}
\@namedef{n@ld.heat.every}{5}
\@namedef{n@ld.heat.gemini}{2}
\@namedef{n@ld.heat.gemini.A}{1}
\@namedef{n@ld.heat.gemini.U}{0}
\@namedef{n@ld.heat.gemini.p}{9}
\@namedef{n@ld.heat.gemini.s}{10}
\@namedef{n@ld.heat.k.command_as_state}{1}
\@namedef{n@ld.heat.k.handoff}{0}
\@namedef{n@ld.heat.k.ideal_connection}{0}
\@namedef{n@ld.heat.k.limit_misapplied}{1}
\@namedef{n@ld.heat.k.recovery_rule}{2}
\@namedef{n@ld.heat.k.side_pin}{0}
\@namedef{n@ld.heat.k.steady_state}{1}
\@namedef{n@ld.heat.lack}{1}
\@namedef{n@ld.heat.lackp}{17}
\@namedef{n@ld.heat.n}{12}
\@namedef{n@ld.heat.none}{0}
\@namedef{n@ld.heat.opus}{1}
\@namedef{n@ld.heat.opus.A}{0}
\@namedef{n@ld.heat.opus.U}{1}
\@namedef{n@ld.heat.opus.p}{3}
\@namedef{n@ld.heat.opus.s}{11}
\@namedef{n@ld.heat.wd}{6}
\@namedef{n@ld.light.a.analog_signal}{15}
\@namedef{n@ld.light.a.analog_signal.n}{9}
\@namedef{n@ld.light.a.dc_values}{24}
\@namedef{n@ld.light.a.dc_values.n}{7}
\@namedef{n@ld.light.a.files_layout}{0}
\@namedef{n@ld.light.a.files_layout.n}{27}
\@namedef{n@ld.light.a.firmware_logic}{10}
\@namedef{n@ld.light.a.firmware_logic.n}{7}
\@namedef{n@ld.light.a.power_dynamics}{18}
\@namedef{n@ld.light.a.power_dynamics.n}{8}
\@namedef{n@ld.light.a.protection}{33}
\@namedef{n@ld.light.a.protection.n}{13}
\@namedef{n@ld.light.astra}{3}
\@namedef{n@ld.light.astra.A}{1}
\@namedef{n@ld.light.astra.U}{0}
\@namedef{n@ld.light.astra.p}{21}
\@namedef{n@ld.light.astra.s}{8}
\@namedef{n@ld.light.ds}{11}
\@namedef{n@ld.light.ds.A}{3}
\@namedef{n@ld.light.ds.U}{2}
\@namedef{n@ld.light.ds.p}{74}
\@namedef{n@ld.light.ds.s}{0}
\@namedef{n@ld.light.every}{0}
\@namedef{n@ld.light.gemini}{8}
\@namedef{n@ld.light.gemini.A}{3}
\@namedef{n@ld.light.gemini.U}{0}
\@namedef{n@ld.light.gemini.p}{52}
\@namedef{n@ld.light.gemini.s}{3}
\@namedef{n@ld.light.k.command_as_state}{0}
\@namedef{n@ld.light.k.handoff}{1}
\@namedef{n@ld.light.k.ideal_connection}{3}
\@namedef{n@ld.light.k.limit_misapplied}{4}
\@namedef{n@ld.light.k.recovery_rule}{5}
\@namedef{n@ld.light.k.side_pin}{7}
\@namedef{n@ld.light.k.steady_state}{7}
\@namedef{n@ld.light.lack}{10}
\@namedef{n@ld.light.lackp}{33}
\@namedef{n@ld.light.n}{11}
\@namedef{n@ld.light.none}{3}
\@namedef{n@ld.light.opus}{7}
\@namedef{n@ld.light.opus.A}{5}
\@namedef{n@ld.light.opus.U}{0}
\@namedef{n@ld.light.opus.p}{45}
\@namedef{n@ld.light.opus.s}{4}
\@namedef{n@ld.light.wd}{30}
\@namedef{n@ld.motor.a.analog_signal}{2}
\@namedef{n@ld.motor.a.analog_signal.n}{15}
\@namedef{n@ld.motor.a.dc_values}{6}
\@namedef{n@ld.motor.a.dc_values.n}{11}
\@namedef{n@ld.motor.a.files_layout}{1}
\@namedef{n@ld.motor.a.files_layout.n}{55}
\@namedef{n@ld.motor.a.firmware_logic}{3}
\@namedef{n@ld.motor.a.firmware_logic.n}{31}
\@namedef{n@ld.motor.a.power_dynamics}{0}
\@namedef{n@ld.motor.a.power_dynamics.n}{18}
\@namedef{n@ld.motor.a.protection}{8}
\@namedef{n@ld.motor.a.protection.n}{62}
\@namedef{n@ld.motor.astra}{3}
\@namedef{n@ld.motor.astra.A}{1}
\@namedef{n@ld.motor.astra.U}{2}
\@namedef{n@ld.motor.astra.p}{9}
\@namedef{n@ld.motor.astra.s}{19}
\@namedef{n@ld.motor.ds}{15}
\@namedef{n@ld.motor.ds.A}{3}
\@namedef{n@ld.motor.ds.U}{7}
\@namedef{n@ld.motor.ds.p}{52}
\@namedef{n@ld.motor.ds.s}{7}
\@namedef{n@ld.motor.every}{4}
\@namedef{n@ld.motor.gemini}{10}
\@namedef{n@ld.motor.gemini.A}{6}
\@namedef{n@ld.motor.gemini.U}{1}
\@namedef{n@ld.motor.gemini.p}{29}
\@namedef{n@ld.motor.gemini.s}{12}
\@namedef{n@ld.motor.k.command_as_state}{2}
\@namedef{n@ld.motor.k.handoff}{0}
\@namedef{n@ld.motor.k.ideal_connection}{1}
\@namedef{n@ld.motor.k.limit_misapplied}{7}
\@namedef{n@ld.motor.k.recovery_rule}{7}
\@namedef{n@ld.motor.k.side_pin}{5}
\@namedef{n@ld.motor.k.steady_state}{4}
\@namedef{n@ld.motor.lack}{8}
\@namedef{n@ld.motor.lackp}{25}
\@namedef{n@ld.motor.n}{22}
\@namedef{n@ld.motor.none}{2}
\@namedef{n@ld.motor.opus}{6}
\@namedef{n@ld.motor.opus.A}{4}
\@namedef{n@ld.motor.opus.U}{2}
\@namedef{n@ld.motor.opus.p}{19}
\@namedef{n@ld.motor.opus.s}{16}
\@namedef{n@ld.motor.wd}{32}
\@namedef{n@ld.net.a.analog_signal}{0}
\@namedef{n@ld.net.a.analog_signal.n}{9}
\@namedef{n@ld.net.a.dc_values}{8}
\@namedef{n@ld.net.a.dc_values.n}{18}
\@namedef{n@ld.net.a.files_layout}{1}
\@namedef{n@ld.net.a.files_layout.n}{31}
\@namedef{n@ld.net.a.firmware_logic}{4}
\@namedef{n@ld.net.a.firmware_logic.n}{16}
\@namedef{n@ld.net.a.power_dynamics}{3}
\@namedef{n@ld.net.a.power_dynamics.n}{12}
\@namedef{n@ld.net.a.protection}{12}
\@namedef{n@ld.net.a.protection.n}{14}
\@namedef{n@ld.net.astra}{2}
\@namedef{n@ld.net.astra.A}{2}
\@namedef{n@ld.net.astra.U}{0}
\@namedef{n@ld.net.astra.p}{11}
\@namedef{n@ld.net.astra.s}{8}
\@namedef{n@ld.net.ds}{9}
\@namedef{n@ld.net.ds.A}{5}
\@namedef{n@ld.net.ds.U}{4}
\@namedef{n@ld.net.ds.p}{71}
\@namedef{n@ld.net.ds.s}{1}
\@namedef{n@ld.net.every}{1}
\@namedef{n@ld.net.gemini}{1}
\@namedef{n@ld.net.gemini.A}{0}
\@namedef{n@ld.net.gemini.U}{0}
\@namedef{n@ld.net.gemini.p}{8}
\@namedef{n@ld.net.gemini.s}{9}
\@namedef{n@ld.net.k.command_as_state}{1}
\@namedef{n@ld.net.k.handoff}{0}
\@namedef{n@ld.net.k.ideal_connection}{2}
\@namedef{n@ld.net.k.limit_misapplied}{4}
\@namedef{n@ld.net.k.recovery_rule}{3}
\@namedef{n@ld.net.k.side_pin}{0}
\@namedef{n@ld.net.k.steady_state}{0}
\@namedef{n@ld.net.lack}{0}
\@namedef{n@ld.net.lackp}{0}
\@namedef{n@ld.net.n}{10}
\@namedef{n@ld.net.none}{0}
\@namedef{n@ld.net.opus}{2}
\@namedef{n@ld.net.opus.A}{1}
\@namedef{n@ld.net.opus.U}{1}
\@namedef{n@ld.net.opus.p}{14}
\@namedef{n@ld.net.opus.s}{8}
\@namedef{n@ld.net.wd}{11}
\@namedef{n@ld.upgrade.a.analog_signal}{1}
\@namedef{n@ld.upgrade.a.analog_signal.n}{28}
\@namedef{n@ld.upgrade.a.dc_values}{3}
\@namedef{n@ld.upgrade.a.dc_values.n}{35}
\@namedef{n@ld.upgrade.a.files_layout}{1}
\@namedef{n@ld.upgrade.a.files_layout.n}{107}
\@namedef{n@ld.upgrade.a.firmware_logic}{3}
\@namedef{n@ld.upgrade.a.firmware_logic.n}{60}
\@namedef{n@ld.upgrade.a.power_dynamics}{1}
\@namedef{n@ld.upgrade.a.power_dynamics.n}{33}
\@namedef{n@ld.upgrade.a.protection}{8}
\@namedef{n@ld.upgrade.a.protection.n}{82}
\@namedef{n@ld.upgrade.astra}{9}
\@namedef{n@ld.upgrade.astra.A}{6}
\@namedef{n@ld.upgrade.astra.U}{1}
\@namedef{n@ld.upgrade.astra.p}{17}
\@namedef{n@ld.upgrade.astra.s}{24}
\@namedef{n@ld.upgrade.ds}{20}
\@namedef{n@ld.upgrade.ds.A}{9}
\@namedef{n@ld.upgrade.ds.U}{3}
\@namedef{n@ld.upgrade.ds.p}{41}
\@namedef{n@ld.upgrade.ds.s}{13}
\@namedef{n@ld.upgrade.every}{8}
\@namedef{n@ld.upgrade.gemini}{14}
\@namedef{n@ld.upgrade.gemini.A}{8}
\@namedef{n@ld.upgrade.gemini.U}{2}
\@namedef{n@ld.upgrade.gemini.p}{25}
\@namedef{n@ld.upgrade.gemini.s}{19}
\@namedef{n@ld.upgrade.k.command_as_state}{3}
\@namedef{n@ld.upgrade.k.handoff}{4}
\@namedef{n@ld.upgrade.k.ideal_connection}{1}
\@namedef{n@ld.upgrade.k.limit_misapplied}{17}
\@namedef{n@ld.upgrade.k.recovery_rule}{11}
\@namedef{n@ld.upgrade.k.side_pin}{1}
\@namedef{n@ld.upgrade.k.steady_state}{10}
\@namedef{n@ld.upgrade.lack}{8}
\@namedef{n@ld.upgrade.lackp}{16}
\@namedef{n@ld.upgrade.n}{33}
\@namedef{n@ld.upgrade.none}{5}
\@namedef{n@ld.upgrade.opus}{10}
\@namedef{n@ld.upgrade.opus.A}{6}
\@namedef{n@ld.upgrade.opus.U}{2}
\@namedef{n@ld.upgrade.opus.p}{17}
\@namedef{n@ld.upgrade.opus.s}{23}
\@namedef{n@ld.upgrade.wd}{51}
\@namedef{n@ld.usbc.a.analog_signal}{0}
\@namedef{n@ld.usbc.a.analog_signal.n}{4}
\@namedef{n@ld.usbc.a.dc_values}{2}
\@namedef{n@ld.usbc.a.dc_values.n}{16}
\@namedef{n@ld.usbc.a.files_layout}{1}
\@namedef{n@ld.usbc.a.files_layout.n}{28}
\@namedef{n@ld.usbc.a.firmware_logic}{14}
\@namedef{n@ld.usbc.a.firmware_logic.n}{7}
\@namedef{n@ld.usbc.a.power_dynamics}{14}
\@namedef{n@ld.usbc.a.power_dynamics.n}{8}
\@namedef{n@ld.usbc.a.protection}{16}
\@namedef{n@ld.usbc.a.protection.n}{22}
\@namedef{n@ld.usbc.astra}{4}
\@namedef{n@ld.usbc.astra.A}{4}
\@namedef{n@ld.usbc.astra.U}{0}
\@namedef{n@ld.usbc.astra.p}{24}
\@namedef{n@ld.usbc.astra.s}{7}
\@namedef{n@ld.usbc.ds}{9}
\@namedef{n@ld.usbc.ds.A}{2}
\@namedef{n@ld.usbc.ds.U}{4}
\@namedef{n@ld.usbc.ds.p}{66}
\@namedef{n@ld.usbc.ds.s}{2}
\@namedef{n@ld.usbc.every}{1}
\@namedef{n@ld.usbc.gemini}{5}
\@namedef{n@ld.usbc.gemini.A}{3}
\@namedef{n@ld.usbc.gemini.U}{0}
\@namedef{n@ld.usbc.gemini.p}{30}
\@namedef{n@ld.usbc.gemini.s}{6}
\@namedef{n@ld.usbc.k.command_as_state}{6}
\@namedef{n@ld.usbc.k.handoff}{0}
\@namedef{n@ld.usbc.k.ideal_connection}{0}
\@namedef{n@ld.usbc.k.limit_misapplied}{7}
\@namedef{n@ld.usbc.k.recovery_rule}{5}
\@namedef{n@ld.usbc.k.side_pin}{0}
\@namedef{n@ld.usbc.k.steady_state}{5}
\@namedef{n@ld.usbc.lack}{2}
\@namedef{n@ld.usbc.lackp}{8}
\@namedef{n@ld.usbc.n}{11}
\@namedef{n@ld.usbc.none}{3}
\@namedef{n@ld.usbc.opus}{5}
\@namedef{n@ld.usbc.opus.A}{3}
\@namedef{n@ld.usbc.opus.U}{2}
\@namedef{n@ld.usbc.opus.p}{33}
\@namedef{n@ld.usbc.opus.s}{6}
\@namedef{n@ld.usbc.wd}{24}
\@namedef{n@lo.astra.controller_circuit_link}{3}
\@namedef{n@lo.astra.copper_or_parasitic}{3}
\@namedef{n@lo.astra.event_order}{16}
\@namedef{n@lo.astra.extreme}{10}
\@namedef{n@lo.astra.other_load_or_path}{6}
\@namedef{n@lo.astra.part_behaviour}{45}
\@namedef{n@lo.astra.part_rating}{6}
\@namedef{n@lo.astra.requirement_reading}{10}
\@namedef{n@lo.ds.controller_circuit_link}{21}
\@namedef{n@lo.ds.copper_or_parasitic}{9}
\@namedef{n@lo.ds.event_order}{11}
\@namedef{n@lo.ds.extreme}{2}
\@namedef{n@lo.ds.other_load_or_path}{4}
\@namedef{n@lo.ds.part_behaviour}{26}
\@namedef{n@lo.ds.part_rating}{5}
\@namedef{n@lo.ds.requirement_reading}{14}
\@namedef{n@lo.gemini.controller_circuit_link}{12}
\@namedef{n@lo.gemini.copper_or_parasitic}{4}
\@namedef{n@lo.gemini.event_order}{20}
\@namedef{n@lo.gemini.extreme}{0}
\@namedef{n@lo.gemini.other_load_or_path}{1}
\@namedef{n@lo.gemini.part_behaviour}{46}
\@namedef{n@lo.gemini.part_rating}{9}
\@namedef{n@lo.gemini.requirement_reading}{7}
\@namedef{n@lo.opus.controller_circuit_link}{0}
\@namedef{n@lo.opus.copper_or_parasitic}{0}
\@namedef{n@lo.opus.event_order}{13}
\@namedef{n@lo.opus.extreme}{3}
\@namedef{n@lo.opus.other_load_or_path}{3}
\@namedef{n@lo.opus.part_behaviour}{10}
\@namedef{n@lo.opus.part_rating}{30}
\@namedef{n@lo.opus.requirement_reading}{37}
\@namedef{n@lp.astra.1}{6}
\@namedef{n@lp.astra.2}{4}
\@namedef{n@lp.astra.3}{3}
\@namedef{n@lp.astra.4}{3}
\@namedef{n@lp.astra.n}{16}
\@namedef{n@lp.ds.1}{15}
\@namedef{n@lp.ds.2}{10}
\@namedef{n@lp.ds.3}{6}
\@namedef{n@lp.ds.4}{5}
\@namedef{n@lp.ds.n}{36}
\@namedef{n@lp.gemini.1}{11}
\@namedef{n@lp.gemini.2}{10}
\@namedef{n@lp.gemini.3}{9}
\@namedef{n@lp.gemini.4}{5}
\@namedef{n@lp.gemini.n}{35}
\@namedef{n@lp.opus.1}{9}
\@namedef{n@lp.opus.2}{5}
\@namedef{n@lp.opus.3}{4}
\@namedef{n@lp.opus.4}{2}
\@namedef{n@lp.opus.n}{20}
\@namedef{n@ls.astra.A}{13}
\@namedef{n@ls.astra.K}{5}
\@namedef{n@ls.astra.KA}{0}
\@namedef{n@ls.astra.U}{6}
\@namedef{n@ls.astra.UX}{0}
\@namedef{n@ls.astra.Uto}{0}
\@namedef{n@ls.astra.alone}{6}
\@namedef{n@ls.astra.fixA}{87}
\@namedef{n@ls.astra.fixK}{79}
\@namedef{n@ls.astra.fixU}{80}
\@namedef{n@ls.astra.intime}{74}
\@namedef{n@ls.astra.left}{4}
\@namedef{n@ls.astra.leftmax}{36}
\@namedef{n@ls.astra.leftto}{0}
\@namedef{n@ls.astra.n}{26}
\@namedef{n@ls.astra.none}{2}
\@namedef{n@ls.astra.one}{17}
\@namedef{n@ls.astra.only}{1}
\@namedef{n@ls.astra.other}{12}
\@namedef{n@ls.astra.to}{0}
\@namedef{n@ls.astra.tolost}{0}
\@namedef{n@ls.astra.used}{23}
\@namedef{n@ls.astra.usedlost}{25}
\@namedef{n@ls.ds.A}{21}
\@namedef{n@ls.ds.K}{7}
\@namedef{n@ls.ds.KA}{7}
\@namedef{n@ls.ds.U}{28}
\@namedef{n@ls.ds.UX}{10}
\@namedef{n@ls.ds.Uto}{26}
\@namedef{n@ls.ds.alone}{2}
\@namedef{n@ls.ds.fixA}{46}
\@namedef{n@ls.ds.fixK}{32}
\@namedef{n@ls.ds.fixU}{53}
\@namedef{n@ls.ds.intime}{22}
\@namedef{n@ls.ds.left}{16}
\@namedef{n@ls.ds.leftmax}{146}
\@namedef{n@ls.ds.leftto}{4}
\@namedef{n@ls.ds.n}{75}
\@namedef{n@ls.ds.none}{2}
\@namedef{n@ls.ds.one}{32}
\@namedef{n@ls.ds.only}{26}
\@namedef{n@ls.ds.other}{61}
\@namedef{n@ls.ds.to}{43}
\@namedef{n@ls.ds.tolost}{40}
\@namedef{n@ls.ds.used}{100}
\@namedef{n@ls.ds.usedlost}{100}
\@namedef{n@ls.gemini.A}{22}
\@namedef{n@ls.gemini.K}{11}
\@namedef{n@ls.gemini.KA}{3}
\@namedef{n@ls.gemini.U}{4}
\@namedef{n@ls.gemini.UX}{3}
\@namedef{n@ls.gemini.Uto}{1}
\@namedef{n@ls.gemini.alone}{1}
\@namedef{n@ls.gemini.fixA}{78}
\@namedef{n@ls.gemini.fixK}{67}
\@namedef{n@ls.gemini.fixU}{60}
\@namedef{n@ls.gemini.intime}{56}
\@namedef{n@ls.gemini.left}{4}
\@namedef{n@ls.gemini.leftmax}{41}
\@namedef{n@ls.gemini.leftto}{0}
\@namedef{n@ls.gemini.n}{44}
\@namedef{n@ls.gemini.none}{1}
\@namedef{n@ls.gemini.one}{32}
\@namedef{n@ls.gemini.only}{3}
\@namedef{n@ls.gemini.other}{30}
\@namedef{n@ls.gemini.to}{1}
\@namedef{n@ls.gemini.tolost}{1}
\@namedef{n@ls.gemini.used}{26}
\@namedef{n@ls.gemini.usedlost}{31}
\@namedef{n@ls.opus.A}{19}
\@namedef{n@ls.opus.K}{2}
\@namedef{n@ls.opus.KA}{0}
\@namedef{n@ls.opus.U}{8}
\@namedef{n@ls.opus.UX}{0}
\@namedef{n@ls.opus.Uto}{5}
\@namedef{n@ls.opus.alone}{4}
\@namedef{n@ls.opus.fixA}{89}
\@namedef{n@ls.opus.fixK}{72}
\@namedef{n@ls.opus.fixU}{78}
\@namedef{n@ls.opus.intime}{67}
\@namedef{n@ls.opus.left}{6}
\@namedef{n@ls.opus.leftmax}{120}
\@namedef{n@ls.opus.leftto}{1}
\@namedef{n@ls.opus.n}{30}
\@namedef{n@ls.opus.none}{1}
\@namedef{n@ls.opus.one}{25}
\@namedef{n@ls.opus.only}{2}
\@namedef{n@ls.opus.other}{16}
\@namedef{n@ls.opus.to}{9}
\@namedef{n@ls.opus.tolost}{6}
\@namedef{n@ls.opus.used}{56}
\@namedef{n@ls.opus.usedlost}{78}
\@namedef{n@lt.astra.alldyn}{18}
\@namedef{n@lt.astra.anydyn}{21}
\@namedef{n@lt.astra.n}{23}
\@namedef{n@lt.ds.alldyn}{30}
\@namedef{n@lt.ds.anydyn}{43}
\@namedef{n@lt.ds.n}{64}
\@namedef{n@lt.gemini.alldyn}{28}
\@namedef{n@lt.gemini.anydyn}{34}
\@namedef{n@lt.gemini.n}{43}
\@namedef{n@lt.opus.alldyn}{20}
\@namedef{n@lt.opus.anydyn}{22}
\@namedef{n@lt.opus.n}{28}
\@namedef{n@nd.astra}{6}
\@namedef{n@nd.ds}{38}
\@namedef{n@nd.gemini}{7}
\@namedef{n@nd.opus}{7}
\@namedef{n@or.astra.implementation}{1}
\@namedef{n@or.astra.implementation.p}{4}
\@namedef{n@or.astra.missing_case}{7}
\@namedef{n@or.astra.missing_case.p}{26}
\@namedef{n@or.astra.part_fact_from_memory}{5}
\@namedef{n@or.astra.part_fact_from_memory.p}{19}
\@namedef{n@or.astra.requirement_misread}{4}
\@namedef{n@or.astra.requirement_misread.p}{15}
\@namedef{n@or.astra.simplified_model}{5}
\@namedef{n@or.astra.simplified_model.p}{19}
\@namedef{n@or.astra.supplied_fact_missed}{0}
\@namedef{n@or.astra.supplied_fact_missed.p}{0}
\@namedef{n@or.astra.unfinished}{5}
\@namedef{n@or.astra.unfinished.p}{19}
\@namedef{n@or.ds.implementation}{10}
\@namedef{n@or.ds.implementation.p}{10}
\@namedef{n@or.ds.missing_case}{6}
\@namedef{n@or.ds.missing_case.p}{6}
\@namedef{n@or.ds.part_fact_from_memory}{17}
\@namedef{n@or.ds.part_fact_from_memory.p}{17}
\@namedef{n@or.ds.requirement_misread}{25}
\@namedef{n@or.ds.requirement_misread.p}{24}
\@namedef{n@or.ds.simplified_model}{13}
\@namedef{n@or.ds.simplified_model.p}{13}
\@namedef{n@or.ds.supplied_fact_missed}{4}
\@namedef{n@or.ds.supplied_fact_missed.p}{4}
\@namedef{n@or.ds.unfinished}{28}
\@namedef{n@or.ds.unfinished.p}{27}
\@namedef{n@or.gemini.implementation}{3}
\@namedef{n@or.gemini.implementation.p}{5}
\@namedef{n@or.gemini.missing_case}{9}
\@namedef{n@or.gemini.missing_case.p}{16}
\@namedef{n@or.gemini.part_fact_from_memory}{13}
\@namedef{n@or.gemini.part_fact_from_memory.p}{24}
\@namedef{n@or.gemini.requirement_misread}{11}
\@namedef{n@or.gemini.requirement_misread.p}{20}
\@namedef{n@or.gemini.simplified_model}{13}
\@namedef{n@or.gemini.simplified_model.p}{24}
\@namedef{n@or.gemini.supplied_fact_missed}{2}
\@namedef{n@or.gemini.supplied_fact_missed.p}{4}
\@namedef{n@or.gemini.unfinished}{4}
\@namedef{n@or.gemini.unfinished.p}{7}
\@namedef{n@or.opus.implementation}{1}
\@namedef{n@or.opus.implementation.p}{3}
\@namedef{n@or.opus.missing_case}{3}
\@namedef{n@or.opus.missing_case.p}{10}
\@namedef{n@or.opus.part_fact_from_memory}{3}
\@namedef{n@or.opus.part_fact_from_memory.p}{10}
\@namedef{n@or.opus.requirement_misread}{7}
\@namedef{n@or.opus.requirement_misread.p}{23}
\@namedef{n@or.opus.simplified_model}{6}
\@namedef{n@or.opus.simplified_model.p}{20}
\@namedef{n@or.opus.supplied_fact_missed}{4}
\@namedef{n@or.opus.supplied_fact_missed.p}{13}
\@namedef{n@or.opus.unfinished}{6}
\@namedef{n@or.opus.unfinished.p}{20}
\@namedef{n@pf.astra.n}{48}
\@namedef{n@pf.astra.right}{26}
\@namedef{n@pf.astra.wrong}{18}
\@namedef{n@pf.bounded.astra}{8}
\@namedef{n@pf.bounded.ds}{1}
\@namedef{n@pf.bounded.gemini}{6}
\@namedef{n@pf.bounded.opus}{10}
\@namedef{n@pf.bounded.right}{22}
\@namedef{n@pf.bounded.unclear}{3}
\@namedef{n@pf.bounded.wrong}{0}
\@namedef{n@pf.ds.n}{54}
\@namedef{n@pf.ds.right}{6}
\@namedef{n@pf.ds.wrong}{44}
\@namedef{n@pf.from.astra}{16}
\@namedef{n@pf.from.ds}{32}
\@namedef{n@pf.from.gemini}{5}
\@namedef{n@pf.from.opus}{9}
\@namedef{n@pf.from.right}{14}
\@namedef{n@pf.from.unclear}{3}
\@namedef{n@pf.from.wrong}{45}
\@namedef{n@pf.gemini.n}{52}
\@namedef{n@pf.gemini.right}{16}
\@namedef{n@pf.gemini.wrong}{32}
\@namedef{n@pf.n}{62}
\@namedef{n@pf.opus.n}{48}
\@namedef{n@pf.opus.right}{35}
\@namedef{n@pf.opus.wrong}{13}
\@namedef{n@pf.rep}{8}
\@namedef{n@pf.runs}{202}
\@namedef{n@pf.stated.astra}{20}
\@namedef{n@pf.stated.ds}{20}
\@namedef{n@pf.stated.gemini}{40}
\@namedef{n@pf.stated.n}{104}
\@namedef{n@pf.stated.opus}{24}
\@namedef{n@pf.stated.right}{40}
\@namedef{n@pf.stated.unclear}{6}
\@namedef{n@pf.stated.wrong}{58}
\@namedef{n@ph.better.hi}{18}
\@namedef{n@ph.better.lo}{6}
\@namedef{n@ph.better_check}{20}
\@namedef{n@ph.better_check.p}{11}
\@namedef{n@ph.correct_reading}{38}
\@namedef{n@ph.correct_reading.p}{21}
\@namedef{n@ph.margin}{7}
\@namedef{n@ph.margin.p}{4}
\@namedef{n@ph.n}{182}
\@namedef{n@ph.other_design}{100}
\@namedef{n@ph.other_design.p}{55}
\@namedef{n@ph.unclear}{17}
\@namedef{n@ph.unclear.p}{9}
\@namedef{n@pk.agent_hours}{0.25}
\@namedef{n@pk.brief_words}{0.13}
\@namedef{n@pk.grader_lines}{0.36}
\@namedef{n@pk.reqs}{-0.02}
\@namedef{n@pk.stages}{0.07}
\@namedef{n@pk.supplied_files}{-0.12}
\@namedef{n@pr.all.l}{13}
\@namedef{n@pr.all.w}{159}
\@namedef{n@pr.three.l}{7}
\@namedef{n@pr.three.w}{34}
\@namedef{n@pr.two.l}{5}
\@namedef{n@pr.two.w}{6}
\@namedef{n@rp.astra.fixed}{21}
\@namedef{n@rp.astra.fixedp}{95}
\@namedef{n@rp.astra.leftp}{5}
\@namedef{n@rp.astra.n}{22}
\@namedef{n@rp.astra.ok}{19}
\@namedef{n@rp.astra.okp}{90}
\@namedef{n@rp.ds.fixed}{12}
\@namedef{n@rp.ds.fixedp}{40}
\@namedef{n@rp.ds.leftp}{60}
\@namedef{n@rp.ds.n}{30}
\@namedef{n@rp.ds.ok}{1}
\@namedef{n@rp.ds.okp}{8}
\@namedef{n@rp.gemini.fixed}{23}
\@namedef{n@rp.gemini.fixedp}{77}
\@namedef{n@rp.gemini.leftp}{23}
\@namedef{n@rp.gemini.n}{30}
\@namedef{n@rp.gemini.ok}{18}
\@namedef{n@rp.gemini.okp}{78}
\@namedef{n@rp.opus.fixed}{34}
\@namedef{n@rp.opus.fixedp}{69}
\@namedef{n@rp.opus.leftp}{31}
\@namedef{n@rp.opus.n}{49}
\@namedef{n@rp.opus.ok}{26}
\@namedef{n@rp.opus.okp}{76}
\@namedef{n@rq.con}{193}
\@namedef{n@rq.cont}{75}
\@namedef{n@rq.n}{1{,}014}
\@namedef{n@rq.t}{97}
\@namedef{n@rs.all.fixed}{26}
\@namedef{n@rs.all.left}{26}
\@namedef{n@rs.all.none}{30}
\@namedef{n@rs.all.pass}{161}
\@namedef{n@rs.all.unclear}{21}
\@namedef{n@rs.top.fixed}{10}
\@namedef{n@rs.top.left}{3}
\@namedef{n@rs.top.none}{1}
\@namedef{n@rs.top.pass}{47}
\@namedef{n@rs.top.unclear}{4}
\@namedef{n@sat.all}{35}
\@namedef{n@sat.none}{14}
\@namedef{n@sat.sep}{69}
\@namedef{n@sc.all.hi}{78}
\@namedef{n@sc.all.lo}{63}
\@namedef{n@sc.astra.f}{32}
\@namedef{n@sc.astra.fp}{31}
\@namedef{n@sc.astra.fpp}{97}
\@namedef{n@sc.astra.full}{39}
\@namedef{n@sc.astra.none}{3}
\@namedef{n@sc.astra.p}{145}
\@namedef{n@sc.astra.pf}{19}
\@namedef{n@sc.astra.pfp}{13}
\@namedef{n@sc.ctl}{102}
\@namedef{n@sc.ds.f}{133}
\@namedef{n@sc.ds.fp}{80}
\@namedef{n@sc.ds.fpp}{60}
\@namedef{n@sc.ds.full}{4}
\@namedef{n@sc.ds.none}{19}
\@namedef{n@sc.ds.p}{16}
\@namedef{n@sc.ds.pf}{1}
\@namedef{n@sc.ds.pfp}{6}
\@namedef{n@sc.f}{264}
\@namedef{n@sc.fn}{30}
\@namedef{n@sc.fnp}{11}
\@namedef{n@sc.fp}{187}
\@namedef{n@sc.fpp}{71}
\@namedef{n@sc.fs}{26}
\@namedef{n@sc.fu}{21}
\@namedef{n@sc.gemini.f}{66}
\@namedef{n@sc.gemini.fp}{50}
\@namedef{n@sc.gemini.fpp}{76}
\@namedef{n@sc.gemini.full}{20}
\@namedef{n@sc.gemini.none}{3}
\@namedef{n@sc.gemini.p}{110}
\@namedef{n@sc.gemini.pf}{18}
\@namedef{n@sc.gemini.pfp}{16}
\@namedef{n@sc.opus.f}{33}
\@namedef{n@sc.opus.fp}{26}
\@namedef{n@sc.opus.fpp}{79}
\@namedef{n@sc.opus.full}{54}
\@namedef{n@sc.opus.none}{1}
\@namedef{n@sc.opus.p}{144}
\@namedef{n@sc.opus.pf}{26}
\@namedef{n@sc.opus.pfp}{18}
\@namedef{n@sc.p}{415}
\@namedef{n@sc.pf}{64}
\@namedef{n@sc.pfp}{15}
\@namedef{n@sc.po}{36}
\@namedef{n@sc.pp}{315}
\@namedef{n@sc.req}{181}
\@namedef{n@sc.tasks}{91}
\@namedef{n@sc.top.f}{65}
\@namedef{n@sc.top.fp}{57}
\@namedef{n@sc.top.fpp}{88}
\@namedef{n@sc.top.hi}{95}
\@namedef{n@sc.top.lo}{79}
\@namedef{n@sh.astra.ds}{71}
\@namedef{n@sh.astra.ds.base}{18}
\@namedef{n@sh.astra.gemini}{71}
\@namedef{n@sh.astra.gemini.base}{7}
\@namedef{n@sh.astra.opus}{50}
\@namedef{n@sh.astra.opus.base}{3}
\@namedef{n@sh.ds.astra}{12}
\@namedef{n@sh.ds.astra.base}{3}
\@namedef{n@sh.ds.gemini}{24}
\@namedef{n@sh.ds.gemini.base}{5}
\@namedef{n@sh.ds.opus}{13}
\@namedef{n@sh.ds.opus.base}{3}
\@namedef{n@sh.gemini.astra}{31}
\@namedef{n@sh.gemini.astra.base}{3}
\@namedef{n@sh.gemini.ds}{80}
\@namedef{n@sh.gemini.ds.base}{18}
\@namedef{n@sh.gemini.opus}{28}
\@namedef{n@sh.gemini.opus.base}{3}
\@namedef{n@sh.opus.astra}{42}
\@namedef{n@sh.opus.astra.base}{3}
\@namedef{n@sh.opus.ds}{82}
\@namedef{n@sh.opus.ds.base}{18}
\@namedef{n@sh.opus.gemini}{66}
\@namedef{n@sh.opus.gemini.base}{7}
\@namedef{n@st.all}{319}
\@namedef{n@st.blocked}{328}
\@namedef{n@st.dep}{43}
\@namedef{n@st.fail}{276}
\@namedef{n@st.pass}{3{,}452}
\@namedef{n@to.dead.astra}{0}
\@namedef{n@to.dead.ds}{21}
\@namedef{n@to.dead.gemini}{1}
\@namedef{n@to.dead.opus}{4}
\@namedef{n@tu.astra.rules}{100}
\@namedef{n@tu.astra.s}{8.8}
\@namedef{n@tu.astra.spice}{92}
\@namedef{n@tu.astra.u}{8.5}
\@namedef{n@tu.ds.rules}{98}
\@namedef{n@tu.ds.s}{6.2}
\@namedef{n@tu.ds.spice}{70}
\@namedef{n@tu.ds.u}{6.8}
\@namedef{n@tu.gemini.rules}{99}
\@namedef{n@tu.gemini.s}{8.7}
\@namedef{n@tu.gemini.spice}{95}
\@namedef{n@tu.gemini.u}{10.7}
\@namedef{n@tu.opus.rules}{100}
\@namedef{n@tu.opus.s}{8.7}
\@namedef{n@tu.opus.spice}{100}
\@namedef{n@tu.opus.u}{8.7}
\@namedef{n@tv.o.f}{126}
\@namedef{n@tv.o.failp}{26}
\@namedef{n@tv.o.fp}{104}
\@namedef{n@tv.o.fpp}{83}
\@namedef{n@tv.o.n}{479}
\@namedef{n@tv.o.p}{353}
\@namedef{n@tv.o.pf}{28}
\@namedef{n@tv.o.pfp}{8}
\@namedef{n@tv.t.f}{5}
\@namedef{n@tv.t.failp}{10}
\@namedef{n@tv.t.fp}{3}
\@namedef{n@tv.t.fpp}{60}
\@namedef{n@tv.t.n}{51}
\@namedef{n@tv.t.p}{46}
\@namedef{n@tv.t.pf}{35}
\@namedef{n@tv.t.pfp}{76}
\@namedef{n@un.all}{86}
\@namedef{n@un.ao}{83}
\@namedef{n@un.none}{14}
\@namedef{n@ve.left.n}{233}
\@namedef{n@ve.left.no}{10}
\@namedef{n@ve.left.ok}{88}
\@namedef{n@ve.n}{233}
\@namedef{n@ve.pass.n}{182}
\@namedef{n@ve.pass.no}{7}
\@namedef{n@ve.pass.ok}{87}
\@namedef{n@ve.same.n}{233}
\@namedef{n@ve.same.no}{9}
\@namedef{n@ve.same.ok}{80}
\@namedef{n@wd.astra.circ}{12}
\@namedef{n@wd.astra.circ.have}{11}
\@namedef{n@wd.astra.circ.lack}{1}
\@namedef{n@wd.astra.have}{16}
\@namedef{n@wd.astra.lack}{5}
\@namedef{n@wd.astra.n}{21}
\@namedef{n@wd.astra.part}{3}
\@namedef{n@wd.astra.part.any}{3}
\@namedef{n@wd.astra.part.have}{0}
\@namedef{n@wd.astra.part.lack}{3}
\@namedef{n@wd.astra.q.doubted}{2}
\@namedef{n@wd.astra.q.never}{11}
\@namedef{n@wd.astra.q.tested}{8}
\@namedef{n@wd.astra.r.claimed}{3}
\@namedef{n@wd.astra.r.general}{15}
\@namedef{n@wd.astra.r.named}{3}
\@namedef{n@wd.astra.r.silent}{0}
\@namedef{n@wd.astra.rule}{6}
\@namedef{n@wd.astra.rule.have}{5}
\@namedef{n@wd.astra.rule.lack}{1}
\@namedef{n@wd.bot.circ}{41}
\@namedef{n@wd.bot.circ.have}{35}
\@namedef{n@wd.bot.circ.lack}{6}
\@namedef{n@wd.bot.have}{77}
\@namedef{n@wd.bot.lack}{36}
\@namedef{n@wd.bot.n}{113}
\@namedef{n@wd.bot.part}{37}
\@namedef{n@wd.bot.part.any}{37}
\@namedef{n@wd.bot.part.have}{9}
\@namedef{n@wd.bot.part.lack}{28}
\@namedef{n@wd.bot.q.doubted}{46}
\@namedef{n@wd.bot.q.never}{46}
\@namedef{n@wd.bot.q.tested}{21}
\@namedef{n@wd.bot.r.claimed}{57}
\@namedef{n@wd.bot.r.general}{4}
\@namedef{n@wd.bot.r.named}{8}
\@namedef{n@wd.bot.r.silent}{44}
\@namedef{n@wd.bot.rule}{35}
\@namedef{n@wd.bot.rule.have}{33}
\@namedef{n@wd.bot.rule.lack}{2}
\@namedef{n@wd.circ}{50}
\@namedef{n@wd.circ.lack}{4}
\@namedef{n@wd.circ.lackp}{8}
\@namedef{n@wd.circ.shown}{46}
\@namedef{n@wd.circ.shownp}{92}
\@namedef{n@wd.connect}{42}
\@namedef{n@wd.ds.circ}{22}
\@namedef{n@wd.ds.circ.have}{19}
\@namedef{n@wd.ds.circ.lack}{3}
\@namedef{n@wd.ds.have}{45}
\@namedef{n@wd.ds.lack}{20}
\@namedef{n@wd.ds.n}{65}
\@namedef{n@wd.ds.part}{21}
\@namedef{n@wd.ds.part.any}{21}
\@namedef{n@wd.ds.part.have}{5}
\@namedef{n@wd.ds.part.lack}{16}
\@namedef{n@wd.ds.q.doubted}{36}
\@namedef{n@wd.ds.q.never}{19}
\@namedef{n@wd.ds.q.tested}{10}
\@namedef{n@wd.ds.r.claimed}{19}
\@namedef{n@wd.ds.r.general}{3}
\@namedef{n@wd.ds.r.named}{5}
\@namedef{n@wd.ds.r.silent}{38}
\@namedef{n@wd.ds.rule}{22}
\@namedef{n@wd.ds.rule.have}{21}
\@namedef{n@wd.ds.rule.lack}{1}
\@namedef{n@wd.emb}{10}
\@namedef{n@wd.emb.lack}{3}
\@namedef{n@wd.emb.lackp}{30}
\@namedef{n@wd.emb.shown}{7}
\@namedef{n@wd.emb.shownp}{70}
\@namedef{n@wd.gemini.circ}{19}
\@namedef{n@wd.gemini.circ.have}{16}
\@namedef{n@wd.gemini.circ.lack}{3}
\@namedef{n@wd.gemini.have}{32}
\@namedef{n@wd.gemini.lack}{16}
\@namedef{n@wd.gemini.n}{48}
\@namedef{n@wd.gemini.part}{16}
\@namedef{n@wd.gemini.part.any}{16}
\@namedef{n@wd.gemini.part.have}{4}
\@namedef{n@wd.gemini.part.lack}{12}
\@namedef{n@wd.gemini.q.doubted}{10}
\@namedef{n@wd.gemini.q.never}{27}
\@namedef{n@wd.gemini.q.tested}{11}
\@namedef{n@wd.gemini.r.claimed}{38}
\@namedef{n@wd.gemini.r.general}{1}
\@namedef{n@wd.gemini.r.named}{3}
\@namedef{n@wd.gemini.r.silent}{6}
\@namedef{n@wd.gemini.rule}{13}
\@namedef{n@wd.gemini.rule.have}{12}
\@namedef{n@wd.gemini.rule.lack}{1}
\@namedef{n@wd.have}{114}
\@namedef{n@wd.havep}{73}
\@namedef{n@wd.judged}{65}
\@namedef{n@wd.lack}{43}
\@namedef{n@wd.lackp}{27}
\@namedef{n@wd.misread}{7}
\@namedef{n@wd.n}{157}
\@namedef{n@wd.opus.circ}{9}
\@namedef{n@wd.opus.circ.have}{9}
\@namedef{n@wd.opus.circ.lack}{0}
\@namedef{n@wd.opus.have}{21}
\@namedef{n@wd.opus.lack}{2}
\@namedef{n@wd.opus.n}{23}
\@namedef{n@wd.opus.part}{6}
\@namedef{n@wd.opus.part.any}{6}
\@namedef{n@wd.opus.part.have}{5}
\@namedef{n@wd.opus.part.lack}{1}
\@namedef{n@wd.opus.q.doubted}{0}
\@namedef{n@wd.opus.q.never}{8}
\@namedef{n@wd.opus.q.tested}{15}
\@namedef{n@wd.opus.r.claimed}{9}
\@namedef{n@wd.opus.r.general}{6}
\@namedef{n@wd.opus.r.named}{4}
\@namedef{n@wd.opus.r.silent}{4}
\@namedef{n@wd.opus.rule}{8}
\@namedef{n@wd.opus.rule.have}{7}
\@namedef{n@wd.opus.rule.lack}{1}
\@namedef{n@wd.part}{46}
\@namedef{n@wd.part.lack}{32}
\@namedef{n@wd.part.lackp}{70}
\@namedef{n@wd.part.shown}{14}
\@namedef{n@wd.part.shownp}{30}
\@namedef{n@wd.q.doubted}{48}
\@namedef{n@wd.q.never}{65}
\@namedef{n@wd.q.tested}{44}
\@namedef{n@wd.r.claimed}{69}
\@namedef{n@wd.r.general}{25}
\@namedef{n@wd.r.named}{15}
\@namedef{n@wd.r.silent}{48}
\@namedef{n@wd.rule}{49}
\@namedef{n@wd.rule.lack}{4}
\@namedef{n@wd.rule.lackp}{8}
\@namedef{n@wd.rule.shown}{42}
\@namedef{n@wd.rule.shownp}{86}
\@namedef{n@wd.shownquotes}{110}
\@namedef{n@wd.top.circ}{21}
\@namedef{n@wd.top.circ.have}{20}
\@namedef{n@wd.top.circ.lack}{1}
\@namedef{n@wd.top.have}{37}
\@namedef{n@wd.top.lack}{7}
\@namedef{n@wd.top.n}{44}
\@namedef{n@wd.top.part}{9}
\@namedef{n@wd.top.part.any}{9}
\@namedef{n@wd.top.part.have}{5}
\@namedef{n@wd.top.part.lack}{4}
\@namedef{n@wd.top.q.doubted}{2}
\@namedef{n@wd.top.q.never}{19}
\@namedef{n@wd.top.q.tested}{23}
\@namedef{n@wd.top.r.claimed}{12}
\@namedef{n@wd.top.r.general}{21}
\@namedef{n@wd.top.r.named}{7}
\@namedef{n@wd.top.r.silent}{4}
\@namedef{n@wd.top.rule}{14}
\@namedef{n@wd.top.rule.have}{12}
\@namedef{n@wd.top.rule.lack}{2}
\@namedef{n@wh.n}{276}
\@namedef{n@wr.finer_model}{25}
\@namedef{n@wr.inspect_files}{11}
\@namedef{n@wr.joint_simulation}{10}
\@namedef{n@wr.look_up}{20}
\@namedef{n@wr.more_cases}{30}
\makeatother
\makeatletter
\@namedef{n@panel.solved.astra}{74}
\@namedef{n@panel.limit.astra}{0}
\@namedef{n@panel.solved.opus}{70}
\@namedef{n@panel.limit.opus}{9}
\@namedef{n@panel.solved.gemini}{56}
\@namedef{n@panel.limit.gemini}{1}
\@namedef{n@panel.solved.ds}{25}
\@namedef{n@panel.limit.ds}{43}
\@namedef{n@panel.passes}{225}
\@namedef{n@panel.losses}{175}
\makeatother
\makeatletter
\@namedef{n@rm.all4}{139}
\@namedef{n@rm.astra}{166}
\@namedef{n@rm.c.case}{17}
\@namedef{n@rm.c.case.astra}{1}
\@namedef{n@rm.c.case.ds}{8}
\@namedef{n@rm.c.case.gemini}{5}
\@namedef{n@rm.c.case.opus}{3}
\@namedef{n@rm.c.record}{10}
\@namedef{n@rm.c.record.astra}{2}
\@namedef{n@rm.c.record.ds}{8}
\@namedef{n@rm.c.record.gemini}{0}
\@namedef{n@rm.c.record.opus}{0}
\@namedef{n@rm.c.time}{10}
\@namedef{n@rm.c.time.astra}{0}
\@namedef{n@rm.c.time.ds}{10}
\@namedef{n@rm.c.time.gemini}{0}
\@namedef{n@rm.c.time.opus}{0}
\@namedef{n@rm.ds}{143}
\@namedef{n@rm.f.astra}{3}
\@namedef{n@rm.f.ds}{26}
\@namedef{n@rm.f.gemini}{5}
\@namedef{n@rm.f.opus}{3}
\@namedef{n@rm.fail}{37}
\@namedef{n@rm.gemini}{164}
\@namedef{n@rm.min.astra}{5}
\@namedef{n@rm.min.ds}{29}
\@namedef{n@rm.min.gemini}{11}
\@namedef{n@rm.min.opus}{11}
\@namedef{n@rm.none}{0}
\@namedef{n@rm.opus}{166}
\@namedef{n@rm.p.nreq}{114}
\@namedef{n@rm.p.req}{9}
\@namedef{n@rm.pmin.astra}{33}
\@namedef{n@rm.pmin.ds}{140}
\@namedef{n@rm.pmin.gemini}{46}
\@namedef{n@rm.pmin.opus}{101}
\@namedef{n@rm.pp.astra}{78}
\@namedef{n@rm.pp.ds}{36}
\@namedef{n@rm.pp.gemini}{63}
\@namedef{n@rm.pp.opus}{75}
\@namedef{n@rm.pr.astra}{2.7}
\@namedef{n@rm.pr.ds}{14.2}
\@namedef{n@rm.pr.gemini}{6.0}
\@namedef{n@rm.pr.opus}{2.8}
\@namedef{n@rm.same.astra}{79}
\@namedef{n@rm.same.astra.n}{81}
\@namedef{n@rm.same.astra.p}{21}
\@namedef{n@rm.same.ds}{118}
\@namedef{n@rm.same.ds.n}{142}
\@namedef{n@rm.same.ds.p}{37}
\@namedef{n@rm.same.gemini}{102}
\@namedef{n@rm.same.gemini.n}{106}
\@namedef{n@rm.same.gemini.p}{28}
\@namedef{n@rm.same.opus}{84}
\@namedef{n@rm.same.opus.n}{86}
\@namedef{n@rm.same.opus.p}{23}
\@namedef{n@rm.step.astra}{21}
\@namedef{n@rm.step.ds}{43}
\@namedef{n@rm.step.gemini}{27}
\@namedef{n@rm.step.opus}{19}
\@namedef{n@rm.top3}{160}
\@namedef{n@rm.v.astra}{148}
\@namedef{n@rm.v.ds}{125}
\@namedef{n@rm.v.gemini}{146}
\@namedef{n@rm.v.nreq}{147}
\@namedef{n@rm.v.opus}{148}
\@namedef{n@rm.v.req}{9}
\@namedef{n@rm.vp.astra}{98}
\@namedef{n@rm.vp.ds}{83}
\@namedef{n@rm.vp.gemini}{97}
\@namedef{n@rm.vp.opus}{98}
\@namedef{n@rm.vr.astra}{0.5}
\@namedef{n@rm.vr.ds}{3.9}
\@namedef{n@rm.vr.gemini}{0.6}
\@namedef{n@rm.vr.opus}{0.2}
\makeatother
\newcommand{\N}[1]{\ifcsname n@#1\endcsname\csname n@#1\endcsname\else\GenericError{}{Missing number #1}{}{}\fi}
\newcommand{\panel}[1]{\textsf{\textbf{#1}}}
\newcommand{\studybreak}{\clearpage}

\begin{document}
\thispagestyle{empty}
\begingroup
\setlength{\parskip}{0pt}
{\sffamily\bfseries\fontsize{30}{32}\selectfont\color{ink}PCBA-Bench\par}
\vspace{4pt}
{\bfseries\fontsize{20}{22}\selectfont\color{ink}Can Language-Model Agents Design\\Circuit Boards That Work?\par}
\vspace{13pt}
{\bfseries\sffamily\fontsize{12}{14}\selectfont Hejia Geng$^{1*}$\quad Jim Chen$^{1*}$\quad Congxing Cai$^{1}$\quad Roger Luo$^{1}$\par}
\vspace{5pt}
{\sffamily\small\color{slate}$^{1}$Embedding Labs\qquad $^{*}$Equal contribution\par
Correspondence to Hejia Geng\enspace\href{mailto:hejia@embedding.studio}{hejia@embedding.studio}\par}
\endgroup
\vspace{4pt}
{\color{sea}\rule{\linewidth}{1pt}}\par
\begin{abstract}
Can an agent deliver a circuit board that works when a supply drops out or a load changes?
\bench tests four agents on 100 challenging board designs selected using their observed performance.
Each agent attempts each task once and passes only if the delivered files meet every requirement in the executable grader.
The agents pass 74, 70, 56 and 25 tasks.
In 46 of 50 wrong decisions involving a circuit principle, the same run had stated or applied the principle elsewhere.
In 118 of 148 failed checks with a passing self-test and a cause label, the test shared the design's mistaken assumption.
\end{abstract}
\section{Introduction}
\label{sec:intro}
A board can pass a wiring check and fail the first time a power supply
drops out. To anticipate that failure, an engineer has to decide which
event to simulate, what state the circuit starts in and when to take
a measurement. A test that starts just after the decisive event can
give a reassuring answer to the wrong question.

A failed design leaves two questions for a team training an agent.
Was a necessary fact about the part missing? Or did the agent already
use the relevant principle elsewhere in the same design?
\bench links each graded requirement to the submitted files and the
agent's own checks. This lets us examine where an assumption first
entered the design and why testing failed to dislodge it.

\begin{figure}[!ht]
\centering
\includegraphics[width=\linewidth]{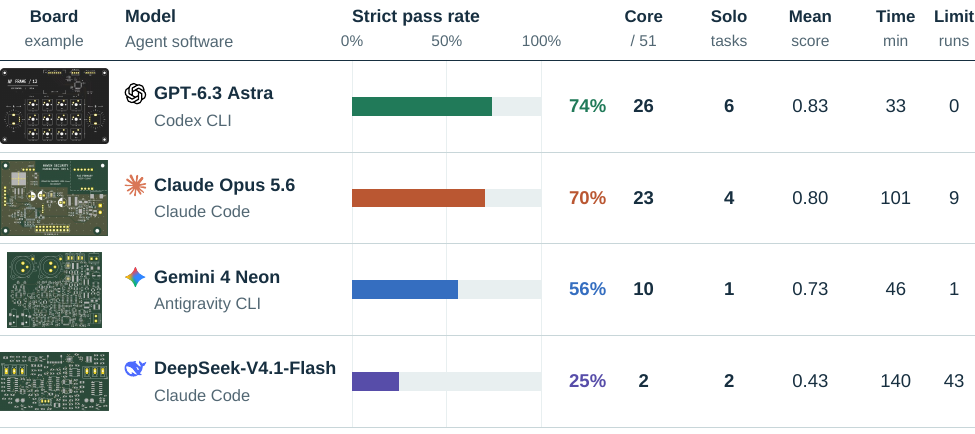}
\caption{\textbf{Strict pass rates on 100 board-design tasks.} Core counts passes on 51 tasks missed by at least two agents. Solo counts unique passes. Mean includes partial credit. Time is the median and Limit counts runs reaching the deadline. Boards are example submissions.}
\label{fig:landing}
\end{figure}
\studybreak
\section{What counts as a working board?}
\label{sec:pcba}
\begin{figure}[!ht]
\centering
\includegraphics[width=\linewidth]{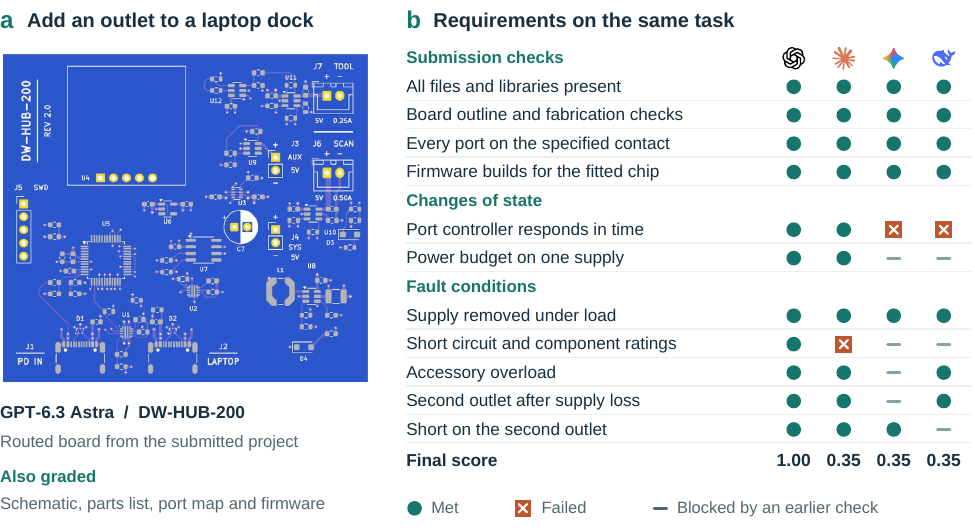}
\caption{\textbf{Four submissions pass the initial checks. Only one passes the full task.}
\panel{a}, Astra's submitted layout for a second powered outlet on a laptop dock.
\panel{b}, The eleven requirements for the four agents in the order in \Cref{fig:landing}.
A blocked test has no independent verdict. The three partial scores coincide despite different failure paths.}
\label{fig:anatomy}
\end{figure}

\paragraph{Four submissions for one dock.}
Four agents each added a powered outlet to the same laptop dock.
All four submissions had complete files, satisfied fabrication checks,
connected the right contacts and built the firmware (\Cref{fig:anatomy}).
Two failed a timing requirement. A third passed that test but violated
a component rating under a fault. Only one passed all eleven requirements.
Checking the files alone would give all four the same verdict.

\subsection{Three ways to design a board}
The 100 tasks cover 42 fictional products in seven domains and use
real components. The median task provides a 292-word brief, 22 files
and a three-hour time budget. The catalog lists about 2,100 parts
with footprints, pin maps and ratings.

\paragraph{Design from a brief ($n=43$).}
The agent selects components and produces a schematic, a routed
KiCad board and a bill of materials. The task may also require
firmware. A complete submission must satisfy the electrical and
mechanical constraints in the supplied documents.

\paragraph{Add a function ($n=33$).}
The agent receives a working design and a new requirement. In the
dock example, adding a second outlet changes the loads seen by
components that were already on the board.

\paragraph{Engineering change ($n=24$).}
An existing part may be unavailable. A replacement must preserve
the connector assignments, physical fit and behaviour of the product.
\Cref{app:tasks} lists the designs and their requirements.

These families vary in the choices left to the agent. Starting from
a brief allows a new architecture. Changing a board can require a new
component to work with an interface that the agent cannot change.
\studybreak
\section{Evaluation and grader audit}
\label{sec:setup}
\begin{figure}[!ht]
\centering
\includegraphics[width=\linewidth]{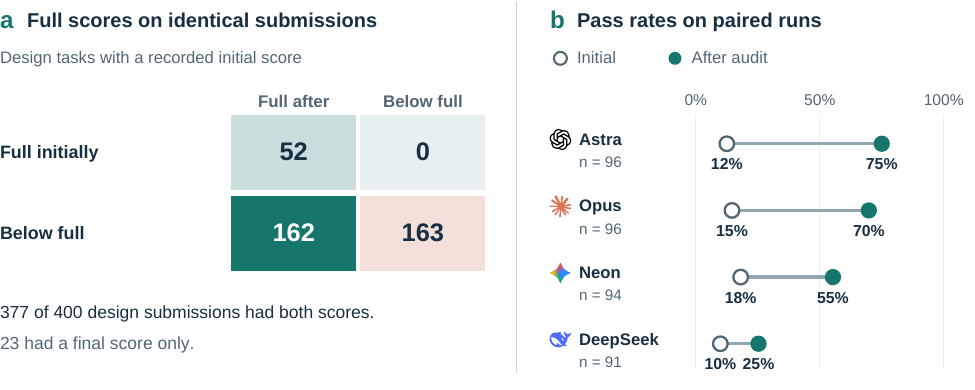}
\caption{\textbf{Regrading the same 377 submissions.}
\panel{a}, Full versus partial or zero scores at run time and after the audit.
\panel{b}, Each agent's pass rates on its paired records. Initial graders varied by run date.
The submitted files were held fixed.}
\label{fig:paired-audit}
\end{figure}

\paragraph{Agents and attempts.}
We ran four model--harness pairs once per task, giving 400
scored attempts. We used the highest reasoning settings available
(\Cref{tab:models}). We repeated infrastructure interruptions and
graded the files present at the deadline, including passing submissions.

\subsection{Executable checks}
\label{sec:evaluation}
Agents have no access to the grader or web search. Task-specific
programs check the deliverable against stated requirements.
Design graders extract a netlist and layout, check fabrication rules
and catalog parts, simulate loads and faults with ngspice and, where
required, run the firmware against the simulated board. A task counts
as passed only at full credit. Secondary scores reflect failure severity
(\Cref{app:protocol}). No language model assigns scores.

\subsection{How much did the audit change the result?}
\label{sec:audit}
A separate GPT-6.3 Astra session reviewed failed designs. It had to locate the requirement in the supplied files, reproduce the failure and check how the grader applied the requirement. Corrected graders had to accept the reference
solution, reject deliberately faulty designs and preserve unaffected
scores. No stated limit was relaxed.

For 377 of 400 attempts we have both an initial and a final score
(\Cref{fig:paired-audit}). Of 325 initially below full credit, 162
subsequently passed with unchanged files. All 52 initial passes
retained full credit. Another 23 submissions have only a final score,
including eleven passes. All 400 final scores count. Some graders
had changed before later runs. The audit focused on failures and
cannot estimate false acceptance.

\paragraph{Task selection.}
\label{sec:selection}
We kept all 83 designs that at least one agent missed. Of the 35
passed by all four, we kept the 17 that took Astra and Opus the
most steps in total. The core comprises the 51 tasks missed by
at least two agents. Both selections use the reported runs, so
the pass rates reflect a deliberate emphasis on difficult designs.
\Cref{app:remaining} reports the excluded tasks.
\studybreak
\section{Which designs pass?}
\label{sec:results}
\begin{figure}[!ht]
\centering
\includegraphics[width=\linewidth]{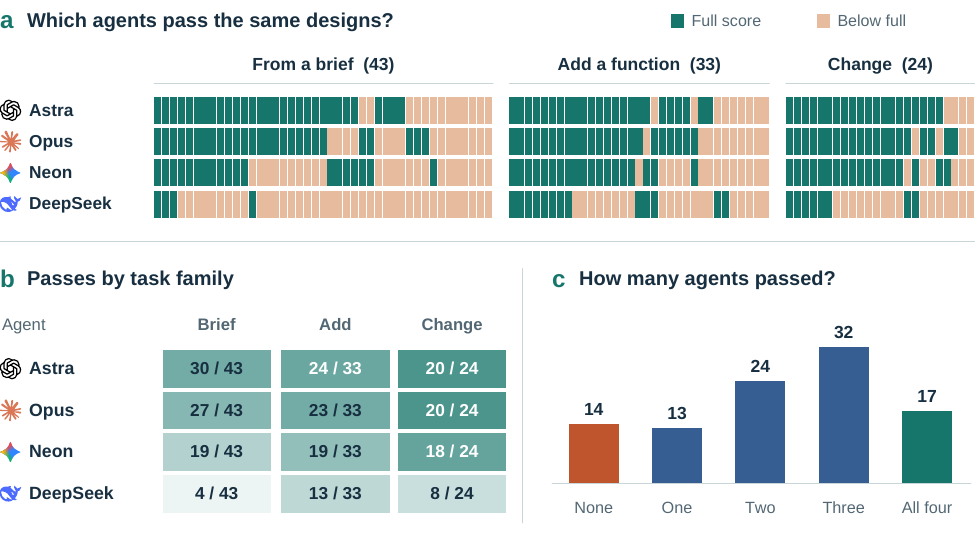}
\caption{\textbf{Four agents on the same 100 tasks.}
\panel{a}, Each column is one task. Within each family we group tasks by the number and identity of the agents that passed.
\panel{b}, Full scores by family. Shading indicates the pass rate.
\panel{c}, Task counts by number of successful agents.}
\label{fig:contrast}
\end{figure}

The four agents passed \N{panel.passes} of 400 attempts.
GPT-6.3 Astra passed \N{panel.solved.astra} tasks, Claude Opus 5.6
\N{panel.solved.opus}, Gemini 4 Neon \N{panel.solved.gemini} and
DeepSeek-V4.1-Flash \N{panel.solved.ds} (\Cref{fig:landing}).
At least one agent solved 86 tasks. All four solved 17, while 14
remained unsolved. The other 69 produced disagreements.

Only one agent passed each of 13 tasks. Six of these passes belonged
to Astra, four to Opus, one to Neon and two to DeepSeek. Each agent
therefore contributed at least one success missed by the other three.

\subsection{Starting from a brief or changing a board}
\label{sec:families}
Only three of 43 designs from a brief passed for all four agents.
Seven defeated all four. Astra and Opus passed 30 and 27 of these
tasks, compared with 19 for Neon and four for DeepSeek
(\Cref{fig:contrast}). An agent starting from a brief has to select
the parts and establish the operating conditions that the finished
circuit must tolerate.

On the 33 tasks that added a function, Astra and Opus differed by
one pass. On engineering changes they both passed 20 of 24 tasks.
These families supply an existing design but also impose constraints on
what the agent can change. The observed rates describe three different
sets of tasks. They cannot isolate the benefit of a starting design.

\subsection{When more than one agent fails}
On the 51 core tasks Astra passed 26, Opus 23, Neon ten and DeepSeek
two. Outside the core, each task has at most one failure by definition.
Astra and Opus passed 48 and 47 of those 49 tasks. The core accounts for three of the four passes separating them.
The core records where this panel struggled and does not provide
an independent estimate of performance on future tasks.
\Cref{tab:main} gives partial scores and resource use.
\studybreak
\section{Where each agent loses}
\label{sec:loss}
\begin{figure}[!ht]
\centering
\includegraphics[width=\linewidth]{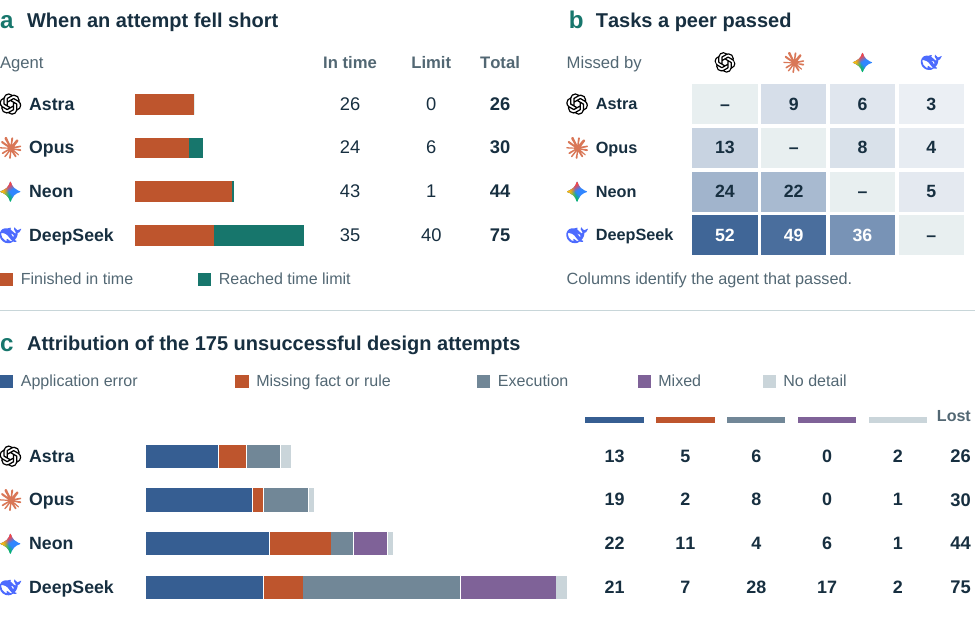}
\caption{\textbf{What separates two agents?}
\panel{a}, The 175 unsuccessful attempts split by whether the run reached its deadline.
\panel{b}, Tasks the row agent missed and the column agent passed. A task can contribute to several cells.
\panel{c}, Each loss appears once, classified by the faults in the submission. Counts follow the colour key.}
\label{fig:loss}
\end{figure}

\subsection{A four-task gap hides 22 disagreements}
Astra and Opus both passed 61 tasks and both missed 17.
On the other 22, Astra alone in this pair passed 13 and Opus
alone passed nine (two-sided exact McNemar $p=0.523$).
The difference in totals gives little evidence for a stable ordering.
For each pair, \Cref{fig:loss}b counts the tasks passed by one agent
and missed by the other. \Cref{tab:full-pairs} gives the full
contingency tables.

\subsection{When did a submission fail?}
Of \N{panel.losses} losses, 47 occurred on runs that reached the
deadline. Some runs already had passing files at that point, including
three each for Opus and DeepSeek. We count those six as successes.
A timeout alone cannot tell us whether more time would have helped.

\paragraph{Classifying a loss.}
We assigned a task loss to a single category when all its faults
shared that category. Execution includes unfinished work and decisions
that did not reach the files. Log readings separate missing knowledge
from errors in applying a fact or rule. We retain mixed losses and
those without itemised verdicts as distinct categories
(\Cref{fig:loss}c, \Cref{sec:labels,app:loss}).

\studybreak
\subsection{Four agent profiles}
\label{sec:agent-profiles}
\paragraph{GPT-6.3 Astra.}
Thirteen of 26 losses involved only application errors and five only
missing knowledge. Astra never reached the deadline. In four losses
the log identified a problem and the run ended with at least 64\%
of its budget left. The median run used \N{ls.astra.used}\% of its
budget. A recurring issue was checking steady operation while
overlooking a transition.

\paragraph{Claude Opus 5.6.}
Nineteen of 30 losses involved only application errors and two only
missing knowledge. Nine of its \N{wd.opus.n} wrong decisions involved
a component rating in a particular operating state. In one case the
average satisfied a limit that the peak exceeded. Opus tested
\N{wd.opus.q.tested} of its \N{wd.opus.n} wrong assumptions.
Six of nine runs at the deadline failed.

\paragraph{Gemini 4 Neon.}
Eleven of 44 losses involved only missing knowledge, the highest count
in that category. Another 22 involved application errors alone.
Neon reported that the requirement was met in \N{wd.gemini.r.claimed}
of its \N{wd.gemini.n} wrong decisions. Its log often showed no sign
of doubt about the recalled behaviour of a component.

\paragraph{DeepSeek-V4.1-Flash.}
Execution alone accounted for 28 of 75 losses, 26 at the deadline.
DeepSeek reached the time limit on 43 tasks. It also missed 35 of
the 57 tasks on which it finished in time. Both service speed and
stopping decisions affect this comparison.

\subsection{Do peers fail on the same tasks?}
\begin{table}[!ht]
\centering
\caption{\textbf{Overlap among unsuccessful attempts.} Peer passes count how many other agents passed the same task. Each row partitions the losses of one agent.}
\label{tab:peer-counts}
\small
\begin{tabular*}{\linewidth}{@{\extracolsep{\fill}}lrrrrr@{}}
\toprule
&\multicolumn{4}{c}{Peer passes}&\\
\cmidrule(lr){2-5}
Agent & 0 & 1 & 2 & 3 & Total\\
\midrule
Astra & 14 & 7 & 4 & 1 & 26 \\
Opus & 14 & 9 & 5 & 2 & 30 \\
Neon & 14 & 12 & 15 & 3 & 44 \\
DeepSeek & 14 & 11 & 24 & 26 & 75 \\
\bottomrule\relax
\end{tabular*}
\end{table}

On 14 tasks all four agents failed. These account for 14 of Astra's
26 losses but only 14 of DeepSeek's 75. At the other extreme, DeepSeek
missed 26 tasks that every peer passed. Astra missed just one such
task (\Cref{tab:peer-counts}). A peer's pass establishes that a
successful design was observed on that task. It cannot establish
what would have changed another agent's verdict.

\paragraph{Which losses involve a single issue?}
Astra failed exactly one primary requirement on \N{ls.astra.one}
of its 26 lost tasks. Opus did so on \N{ls.opus.one} of 30.
A single failed requirement can still be decisive, as it was for the
dock controller. Neither this count nor the number of peers passing
measures how difficult a repair would be.

\paragraph{Where part selection matters.}
Missing knowledge accounts for \N{ld.design.lackp}\% of wrong
decisions on designs from a brief, \N{ld.upgrade.lackp}\% when adding
a function and \N{ld.change.lackp}\% on engineering changes.
In additions, \N{ld.upgrade.k.limit_misapplied} of \N{ld.upgrade.wd}
wrong decisions apply a limit to the wrong quantity.
\Cref{app:loss} gives examples for each agent.
\studybreak
\section{What the design logs reveal}
\label{sec:labels}
\begin{figure}[!ht]
\centering
\includegraphics[width=\linewidth]{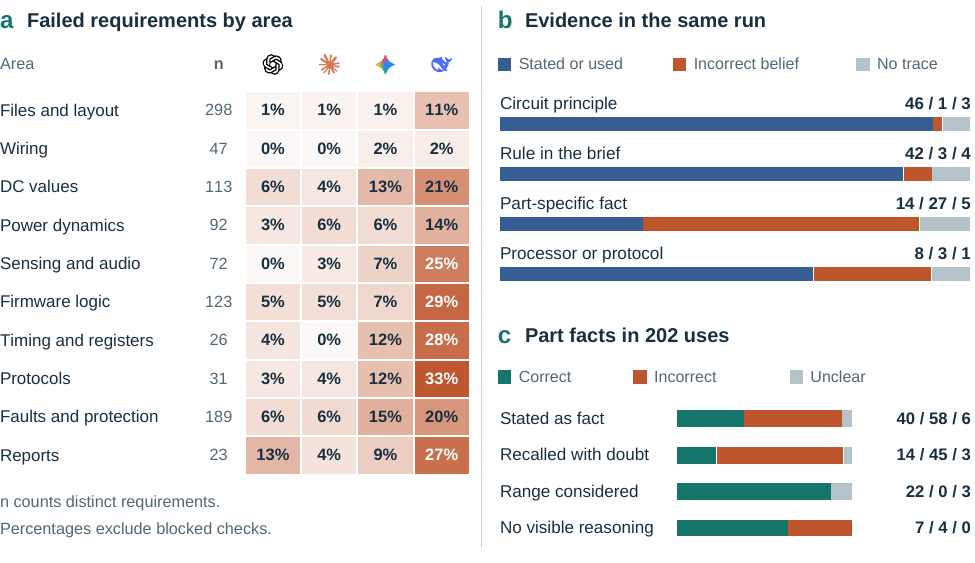}
\caption{\textbf{Evidence for a missing fact differs from evidence for a misapplied principle.}
\panel{a}, Failure rates among requirements with a pass or fail verdict in 97 design tasks.
\panel{b}, What the log shows for 157 wrong decisions.
\panel{c}, Uses of 62 part facts selected because at least one agent got them wrong.
Bars give proportions and counts follow the keys. The three panels use different units.}
\label{fig:knowledge}
\end{figure}

\subsection{From a failed check to a decision}
Of 100 design tasks, 97 report \N{rq.n} separate requirements
and three give only totals. We count \N{st.fail} primary failures
and exclude \N{st.blocked} blocked checks from failure rates.
The fault analysis also follows \N{st.dep} dependent failures.
An underlying fault can trigger as many as \N{fa.max} requirement
failures. Grouping related failures gives \N{fa.n} faults, of which
58 involved execution. We examined the other \N{wd.n} as wrong
decisions about the design or firmware.

GPT-6.2 Sol read the logs in separate passes. It labelled self-checks
from commands and outputs without seeing scores or agent names.
Later passes reconstructed faults and searched the log for relevant knowledge. A fresh pass tried to
refute each claimed instance of contrary evidence, retaining
\N{ev.n} of \N{ev.claimed}. Independent passes agreed more closely on
whether knowledge was missing ($\kappa=\N{ag.lacked.k}$) than on the
cause of a wrong decision ($\kappa=\N{ag.cause.k}$).
These measures assess consistency between readings by the same model
(\Cref{app:labels}).

\subsection{Part facts and circuit principles}
\label{sec:knowledge}
For \N{wd.circ.shown} of \N{wd.circ} errors involving a circuit
principle, the agent had stated or applied it in the same run.
For facts about individual parts, the corresponding count was 14 of
46 (\Cref{fig:knowledge}b). Of 43 decisions classified as missing
knowledge, 32 involved a particular part.

The 114 application labels include 65 judgement errors, 42 missed
connections and seven misreadings. In 110 cases the log showed the
relevant knowledge directly. Four application labels coexisted with
a mistaken belief.

\studybreak
\subsection{Why an agent's own test can pass}
\label{sec:reasoning}
\begin{figure}[!ht]
\centering
\includegraphics[width=\linewidth]{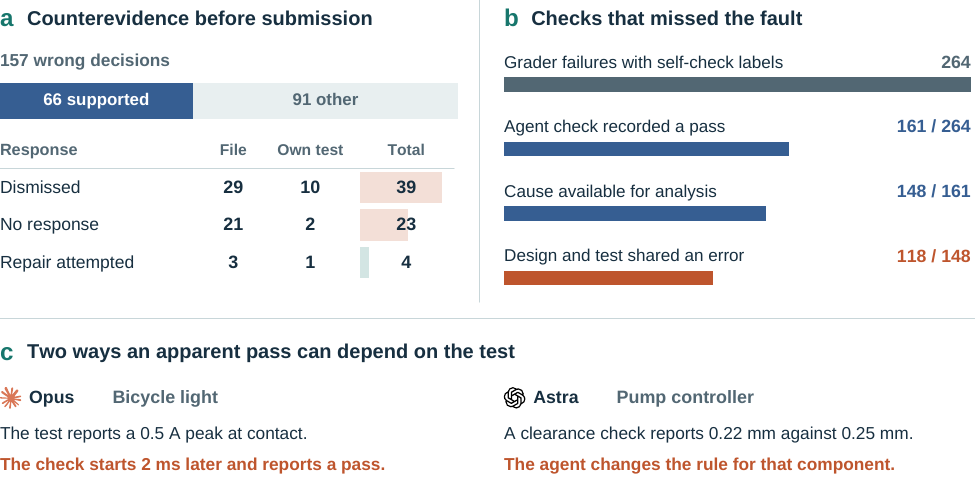}
\caption{\textbf{When a test repeats the design error.}
\panel{a}, Responses to contrary evidence confirmed in a second reading of the log.
\panel{b}, Successive subsets of 264 failed agent--requirement pairs with self-check labels.
Bar length shows the count. Each denominator refers to the preceding row.
\panel{c}, Two observed decisions about the scope of a check.}
\label{fig:evidence}
\end{figure}

\paragraph{The assumption survives a change of context.}
In one run Neon accounted for charge left in a capacitor when a cable
was removed. Its reverse-current test at that same instant assumed
an empty capacitor. In another run Opus documented a difference
between two grounds and then used the wrong one as the measurement
reference (\Cref{fig:connect}). A calculation can be correct under the
initial state supplied to a test and still miss the event in the brief.

\paragraph{Contrary evidence often arrived before delivery.}
The wrong assumption first appeared a median of \N{at.med}\% of the
way through a run. Among 66 cases with corroborated counterevidence,
53 involved a file the agent had read and 13 its own output.
In 39 the agent dismissed the evidence, in 23 it made no visible
response and in four it attempted a repair (\Cref{fig:evidence}a).
The sample starts from decisions that survived into a failed submission.
It cannot estimate how often agents correct all mistakes they make.

\paragraph{A shared test assumption.}
We sampled requirements on which at least one agent failed.
Among \N{sc.top.f} sampled failures by Astra and Opus, 47 had a
self-check labelled as passing, separate from cases where a check had
first failed and the agent then made a change. Across agents, 161
of 264 sampled failures had such a pass. Of the 148 with a cause label,
118 shared the design's mistaken assumption (\Cref{fig:evidence}b).
A check may therefore agree with the submitted design while testing a
different quantity or time window from the independent requirement.

\paragraph{What was the agent checking?}
Among contested requirements met by Astra, Opus and Neon, the design
tool's checks first identified a fault in \N{tv.t.pf} of \N{tv.t.p}
instances. Agent-written tests did so in \N{tv.o.pf} of \N{tv.o.p}
instances. The tools address different requirements, so this
comparison cannot establish which test is more effective
(\Cref{app:behavior}).
\studybreak
\section{What a passing self-test can miss}
\label{sec:implications}
\begin{figure}[!ht]
\centering
\includegraphics[width=\linewidth]{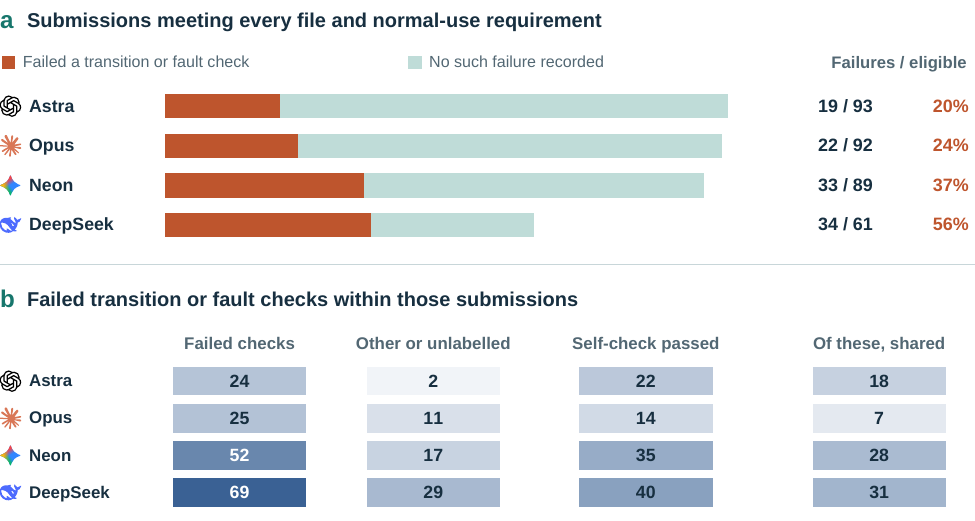}
\caption{\textbf{What escapes a normal-use check?}
\panel{a}, Submissions that met every applicable file and normal-use check, split by whether a transition or fault check failed.
\panel{b}, Individual failed requirements within those submissions. Shared errors are a subset of passing self-checks. Other includes failures without a recorded self-check pass.}
\label{fig:stress}
\end{figure}

\paragraph{From normal use to changes of state.}
Consider a reviewer who first checks the files and nominal operation.
On the 97 tasks with itemised requirements, \N{ch.all.sub} submissions
met every applicable check of these kinds. Of those, \N{ch.all.lost}
(\N{ch.all.lostp}\%) failed at least one requirement involving a
transition or fault (\Cref{fig:stress}a). The dock in \Cref{fig:anatomy}
illustrates the distinction. The firmware built in all four submissions,
yet the controller responded too late in two.

\paragraph{Which checks did the agents trust?}
The \N{ch.all.lost} submissions account for \N{ch.all.req} failed
transition or fault requirements. A single submission can contribute
several. For \N{ch.all.passed} of the failures, the agent's own check
was labelled as passing. In \N{ch.all.shared} of those cases the
log analysis identified a shared assumption (\Cref{fig:stress}b).
These counts condition on normal operation and overlap with the
broader sample of self-checks in \Cref{fig:evidence}. They cannot
be added to that sample.

\paragraph{Implications for evaluation.}
A benchmark that stops at file checks can miss a controller that
fails under load. An agent that tests the same initial state twice
may reproduce the same oversight. An independent check should
specify the initial state, the event and the time window that
determine the verdict. These choices make it possible to tell which
part of the requirement a passing test covered.

\paragraph{Implications for training.}
The trace labels suggest two distinct hypotheses. Providing documentation
could reduce errors about individual parts. Testing the same principle
under a change of state could expose an assumption that survives a
steady-state check. An evaluation could record the intended quantity
and time window before simulation and test whether the agent revises
a design after contrary evidence. The present study does not measure
the effect of either intervention.

\studybreak
\section{Related work}
\label{sec:related}
HWE-Bench and PCBSchemaGen evaluate schematics
\citep{hwebench,pcbschemagen}. PCB-Bench, PCBWorld and PCB Gym
address layout and spatial reasoning \citep{pcbbench,pcbworld,pcbgym}.
EDA Bench uses complete KiCad projects \citep{edabench}. PCBInnoBench
checks changes to existing projects \citep{pcbinnobench}. VerilogEval
focuses on register-transfer-level code \citep{verilogeval}.
Our tasks ask agents to deliver editable designs. The grader
checks circuit behaviour under load and faults, runs firmware
and records separate verdicts for the requirements. We link these
verdicts to the checks the agent chose to run. This lets us distinguish
a missing component fact from a principle used elsewhere in the design.

\paragraph{Checking a solution.}
Executable grading is common in software and machine learning
\citep{swe-bench,mle-bench,paperbench,kernelbench}. Graders can
accept faulty submissions \citep{wang2025solved,utboost} or reject
valid ones \citep{openai2026signal}. Our audit measures changes in
scores after examining rejected designs. Work on self-correction
and test generation also finds that a model's tests can inherit
assumptions from its solution
\citep{huang2024selfcorrect,huang2024incorrectcode,konstantinou2024oracles}.
Here the agent chooses what to simulate, when to measure and what counts
as passing.

\section{Limitations}
\label{sec:limitations}
\paragraph{One observation per task.}
Each score describes one model, harness, reasoning setting and service
speed. With one run per task we cannot measure run-to-run variation.
Tasks share products, and the families differ in scope and cost.

\paragraph{Selection and judgement.}
Task selection used the outcomes of the evaluated agents.
The grader audit used Astra, an evaluated model. No human independently
labelled the traces. Sol belongs to the same model family as Astra, and
the agents reveal different amounts of reasoning. A silent log can
conceal knowledge. Two annotation passes agreed on the binary
shared-assumption label in \N{ag.same.o}\% of \N{ag.same.n} cases
before refutation ($\kappa=\N{ag.same.k}$). Human replication would
help establish the reliability of that judgement. The comparison of initial and final scores concerns the same files,
but the initial grader versions differed. A score increase cannot on its
own establish that the final grader is correct.

\paragraph{Simulation and physical behaviour.}
No boards were fabricated. The simulations
omit physical effects such as electromagnetic emissions.
The results concern conformance to a task's executable specification.
They give no direct estimate of field reliability or manufacturing yield.

\paragraph{Interpreting pass rates.}
The selection favours tasks that separate this panel or take the
two leading agents many steps. It may favour different kinds of
difficulty from those encountered by a new agent. Results on an
independently selected test set would be needed to estimate how often
that agent solves a typical engineering brief.

\section{Conclusion}
On 100 board-design tasks the strongest agent passed 74.
Even after the file and normal-use checks passed, 108 of 335
submissions failed a transition or fault check. An agent can state
the right principle and still omit it from the test that matters.
Independent evaluation must cover the conditions under which a
design is expected to work.
\clearpage
\markboth{Statements and references}{Statements and references}
\section*{AI Disclosure Statement}
Language models were the systems under study. A separate GPT-6.3 Astra session
reviewed failed design submissions during the grader audit. GPT-6.2 Sol labelled
the agent logs. LLM assistants
helped write analysis and plotting scripts, organise failure patterns, draft
and edit the text, and prepare figures. Executable graders assigned the scores.
The authors take responsibility for the analysis and manuscript.

\section*{Impact Statement}
Automated board design could make circuit development accessible to smaller
teams. A design that passes a simulation can still fail under physical
conditions outside the model. Overreliance on simulated results could lead
to equipment damage or injury. The benchmark does not establish safety,
manufacturability or certification. Independent review and physical tests
remain necessary before deployment.

\clearpage
\appendix
\renewcommand{\floatpagefraction}{.65}
\setlength{\parskip}{3pt plus .5pt}
\renewcommand{\subsectionmark}[1]{}
\renewcommand{\sectionmark}[1]{\markboth{#1}{Appendix \thesection\enspace #1}}
\crefalias{section}{appendix}
\crefalias{subsection}{appendix}
\counterwithin*{figure}{section}
\counterwithin*{table}{section}
\renewcommand{\thefigure}{\thesection\arabic{figure}}
\renewcommand{\thetable}{\thesection\arabic{table}}
\renewcommand{\theHfigure}{\theHsection.\arabic{figure}}
\renewcommand{\theHtable}{\theHsection.\arabic{table}}
\section{Scores and paired comparisons}
\label{app:scores}
\begin{table}[!ht]
\caption{\textbf{Performance on the 100 board-design tasks.} Core denotes the 51 tasks missed by at least two agents. Mean includes partial credit. Minutes and output tokens are medians. Harnesses count tokens differently. The final column counts runs reaching the deadline, including full scores.}
\label{tab:main}
\centering\footnotesize\setlength{\tabcolsep}{4pt}
\begin{tabular}{@{}l rr rr rrr rrr@{}}
\toprule
 & \multicolumn{2}{c}{All 100} & \multicolumn{2}{c}{Core 51} & \multicolumn{3}{c}{Solved by family} & & \hd{Output} & \hd{Time} \\[-1pt]\cmidrule(lr){2-3}\cmidrule(lr){4-5}\cmidrule(lr){6-8}
\hd{Agent} & \hd{Solved} & \hd{Mean} & \hd{Solved} & \hd{Mean} & \hd{Brief (43)} & \hd{Add (33)} & \hd{Change (24)} & \hd{Minutes} & \hd{tokens} & \hd{limit} \\
\midrule
GPT-6.3 Astra & 74 & 0.83 & 26 & 0.68 & 30 & 24 & 20 & 33 & 66k & 0 \\
Claude Opus 5.6 & 70 & 0.80 & 23 & 0.64 & 27 & 23 & 20 & 101 & 523k & 9 \\
Gemini 4 Neon & 56 & 0.73 & 10 & 0.50 & 19 & 19 & 18 & 46 & 328k & 1 \\
DeepSeek-V4.1-Flash & 25 & 0.43 & 2 & 0.27 & 4 & 13 & 8 & 140 & 324k & 43 \\
\bottomrule
\end{tabular} \relax\space
\end{table}

\begin{table}[!ht]
\centering
\caption{\textbf{Direct comparisons on the same 100 tasks.} First only and second only refer to the named pair. The last column gives the two-sided exact McNemar probability for the discordant outcomes.}
\label{tab:full-pairs}
\small
\begin{tabular*}{\linewidth}{@{\extracolsep{\fill}}lrrrrr@{}}
\toprule
First / second & Both pass & First only & Second only & Neither & $p$\\
\midrule
Astra / Opus & 61 & 13 & 9 & 17 & 0.523 \\
Astra / Neon & 50 & 24 & 6 & 20 & 0.001 \\
Astra / DeepSeek & 22 & 52 & 3 & 23 & $<0.001$ \\
Opus / Neon & 48 & 22 & 8 & 22 & 0.016 \\
Opus / DeepSeek & 21 & 49 & 4 & 26 & $<0.001$ \\
Neon / DeepSeek & 20 & 36 & 5 & 39 & $<0.001$ \\
\bottomrule\relax
\end{tabular*}
\end{table}

Each row partitions the 100 tasks. A task may recur across pairs.
These descriptive tests condition on the number of disagreements.
They do not adjust for multiple comparisons, shared products or
outcome-based task selection. With one attempt per task they cannot
estimate how often the same two agents would disagree on a rerun.

\subsection{The other 169 tasks}
\label{app:remaining}
The original pool contained 269 tasks. The 169 outside the main
benchmark comprise 40 fault diagnosis and repair tasks, 38 reviews of
test evidence, 73 production reviews and 18 designs passed by every
agent. On diagnosis and review alone, Astra and Opus each passed 148
of 151, Neon 146 and DeepSeek 125. Each agent attempted each task once.
The totals below provide context for selection. No excluded task
enters the main pass rates or loss analysis.

\begin{table}[!ht]
\centering
\caption{\textbf{Coverage of the original pool.} Counts are tasks passed in full.}
\label{tab:remaining}
\small
\begin{tabular*}{\linewidth}{@{\extracolsep{\fill}}lrrrrr@{}}
\toprule
Set & Tasks & Astra & Opus & Neon & DeepSeek\\
\midrule
Main benchmark & 100 & 74 & 70 & 56 & 25\\
Other tasks & 169 & \N{rm.astra} & \N{rm.opus} & \N{rm.gemini} & \N{rm.ds}\\
\midrule
Full pool & 269 & 240 & 236 & 220 & 168\\
\bottomrule
\end{tabular*}
\end{table}
\clearpage
\section{Protocol}
\label{app:protocol}

\paragraph{Score bands.} The most severe failure selects the band in \Cref{tab:bands}; each further failure subtracts 0.03 until the lowest score of the band. An unusable board has, for example, no footprints or a short circuit between two supplies. A failure that cannot be traced to a file supplied to the agent counts as minor at most. The three tasks that report only a total use their own scale.

\begin{table}[ht]
\centering
\caption{\textbf{Score bands.}}
\label{tab:bands}
\footnotesize
\begin{tabular}{@{}lrr@{}}
\toprule
\hd{Result} & \hd{Highest} & \hd{Lowest} \\
\midrule
All requirements met & 1.00 & 1.00 \\
Most severe failure is minor & 0.90 & 0.65 \\
Most severe failure is major & 0.60 & 0.40 \\
Most severe failure is critical & 0.35 & 0.15 \\
Unusable board & 0.10 & 0.05 \\
Basic gate failed & 0.00 & 0.00 \\
\bottomrule
\end{tabular}
\end{table}

\paragraph{Tampering checks.} Before scoring, the grader looks for result files in the submission, project settings that disable rule checks, design rules relaxed to zero, changed copies of standard KiCad libraries, and rule-check reports that disagree with its own run.

\begin{table}[ht]
\centering
\caption{\textbf{Agents.} Web search was disabled, and the container could reach only the model service.}
\label{tab:models}
\footnotesize\setlength{\tabcolsep}{5pt}
\begin{tabular}{@{}lllll@{}}
\toprule
\hd{Name in text} & \hd{Model} & \hd{Identifier} & \hd{Agent program} & \hd{Reasoning} \\
\midrule
Astra & GPT-6.3 Astra & \texttt{gpt-6.3-astra} & Codex CLI 0.177.4 & max \\
Opus & Claude Opus 5.6 & \texttt{claude-opus-5-6} & Claude Code 2.1.357 & max \\
Neon & Gemini 4 Neon & \texttt{gemini-4-neon} & Antigravity CLI 1.6.4 & xhigh \\
DeepSeek & DeepSeek-V4.1-Flash & \texttt{deepseek-v4-1-flash-261214} & Claude Code 2.1.357 & max \\
\bottomrule
\end{tabular}
\end{table}

\paragraph{Runs.} Each container has 2 processor cores and about 4\,GB of memory. The grader runs in a separate container after the agent has finished, with a median limit of 30 minutes and at most 6 hours. A step is one model response.

\paragraph{Statistics.} Paired comparisons use the exact two-sided McNemar test, without correction for multiple comparisons. Intervals for shares of requirements come from resampling whole tasks, since the requirements of one task are not independent.

\subsection{Example brief}
\label{app:example}

This is the main part of the brief of \texttt{pf-bnk-v1.0}, rank 7 in \Cref{tab:all-tasks}.

\begin{quote}\small
Portforge needs one routed board and a host policy for a travel power bank. The same reversible
USB-C port charges a removable 4S pack or powers a laptop. Support 28\,V / 5\,A EPR in both
directions, ordinary SPR partners, safe role reversal and fault recovery.

Use the customer operating envelope and mating interfaces in \url{/app/given/standards/}, the
Python host contract in \url{/app/given/host-abi.md} and the shared offline catalog in
\url{/app/given/parts/}. [\ldots]

Deliver these files in \texttt{/app/output/}.
\begin{itemize}
\item \texttt{board.kicad\_sch} and \texttt{board.kicad\_pcb} contain the complete, editable
  schematic and routed board. Include any project-local libraries and their library tables. [\ldots]
\item \texttt{bom.csv} lists every fitted component with columns
  \url{reference,manufacturer,mpn,value,footprint}. [\ldots]
\item \texttt{policy.py} provides \texttt{Policy.step(event, data, sense)} following the host
  contract.
\end{itemize}

Deliver matching CAD and BOM. The bench regenerates the schematic netlist, fabrication artwork
and simulation from the submission and exercises the host policy against that design.
\end{quote}
\section{How the Logs Were Read}
\label{app:labels}

GPT-6.2 Sol performed all annotation passes for the 100-task benchmark. Agents were given letters in an order drawn anew for each task and pass. Texts and logs were marked as data, not instructions. For every quotation we checked by string search that it occurs in the log.

\paragraph{Requirements,} from the task files without results: the condition under which each applies (files; normal use; worst-case value; change of state; fault), where it is stated, whether it involves the board, the firmware or both, whether the rule checks of the design tool can see it, and the area of knowledge it needs most.

\paragraph{Self-check,} from commands and outputs without final messages, visible reasoning, scores and names. The sample has up to six contested requirements per task, those failed by most agents first (\N{sc.req} in total), and up to two that all agents met (\N{sc.ctl}). For each requirement and agent: the strongest check on the agent's own design, whether it covered the stated condition, and what the last check showed. Before answering ``none'' the labeller had to search for at least three terms.

\paragraph{Cause,} from the full logs and the grader's evidence, for each failed requirement: the reason, what the agent's own check left out, whether the design rests on the same assumption, whether the missing fact is in the supplied files, and why another run, drawn at random among those that met the requirement, met it. Failures caused only by unfinished work or by files that do not match the design are not asked for the last points, which leaves \N{gp.n} of \N{wh.n}.

\paragraph{Refutation.} A new session was told to refute each reading from the logs. It contradicted \N{ve.left.no}\% of the statements about what was left out, \N{ve.same.no}\% of those about the shared assumption and \N{ve.pass.no}\% of those about the other run, and supported \N{ve.left.ok}\%, \N{ve.same.ok}\% and \N{ve.pass.ok}\%. The rest counts as unclear.

\paragraph{Knowledge,} from the full log, for each wrong decision: the knowledge that would have prevented the fault and its kind, whether the run used it elsewhere, stated it, stated something false or shows no trace after a search with at least four terms, and the kind of wrong assumption. For part facts missing from the task: what each run believed, whether its circuit depends on the fact, and whether the belief agrees with the grader's model.

\paragraph{Course of the assumption,} from the full log: the step at which it enters, whether it was questioned or tested, whether a file that the agent had read or its own output contradicts it before delivery, and the reaction. A new session was told to refute the \N{ev.claimed} claims of such evidence: that the text is there, that it bears on this assumption, and that a competent engineer would see the conflict. It confirmed \N{ev.n}.

\paragraph{Report,} from the final message alone: whether each requirement is stated as met, named as open or not mentioned. General remarks, for example that no hardware was built, do not make a requirement open.

\paragraph{Agreement.} Two independent passes agree well on what was checked, how completely, what was left out and whether the knowledge was present (\Cref{tab:agreement}). They agree only moderately on what the last check showed and on the reason of a failure, and least on whether the missing fact was supplied.

\paragraph{Do the main results depend on the labels?}
Astra shows almost none of its reasoning and DeepSeek almost all. A silent log counts as missing knowledge, which could make Astra look worse, not better; yet Astra has \N{wd.astra.lack} such decisions and DeepSeek \N{wd.ds.lack}. Neon and DeepSeek have \N{wd.bot.part.any} wrong decisions about part facts and Astra and Opus \N{wd.top.part.any}, whether or not the log shows the knowledge, so this difference does not come from the label. The part facts in \Cref{fig:knowledge}c were chosen because some agent failed on them; the shares are not general error rates.

Failure rates leave out requirements that could not be checked, which is most frequent for DeepSeek. We repeated them on common sets. On the \N{c3.n} requirements judged for Astra, Opus and Neon, Neon still fails \N{c3.protection.gemini}\% of those on faults and protection, against \N{c3.protection.astra}\% and \N{c3.protection.opus}\%. On the \N{c4.n} judged for all four, DeepSeek fails \N{c4.firmware_logic.ds}\% of those on firmware logic, against \N{c4.firmware_logic.astra}\% to \N{c4.firmware_logic.gemini}\%.

\begin{table}[ht]
\centering
\caption{\textbf{Agreement of two independent passes}, on 18 to 24 randomly drawn tasks; the kind of wrong assumption on all wrong decisions. Shared assumption: before the refutation pass.}
\label{tab:agreement}
\footnotesize\setlength{\tabcolsep}{6pt}
\begin{tabular}{@{}lrrr@{}}
\toprule
\hd{Label} & \hd{Cases} & \hd{Agreement (\%)} & \hd{Cohen's $\kappa$} \\
\midrule
Kind of check & \N{ag.check.n} & \N{ag.check.o} & \N{ag.check.k} \\
Coverage of the stated condition & \N{ag.cover.n} & \N{ag.cover.o} & \N{ag.cover.k} \\
Result of the last check & \N{ag.result.n} & \N{ag.result.o} & \N{ag.result.k} \\
Reason of the failure & \N{ag.reason.n} & \N{ag.reason.o} & \N{ag.reason.k} \\
What the check left out & \N{ag.left_out.n} & \N{ag.left_out.o} & \N{ag.left_out.k} \\
Design rests on the same assumption & \N{ag.same.n} & \N{ag.same.o} & \N{ag.same.k} \\
Why another run met the requirement & \N{ag.pass_how.n} & \N{ag.pass_how.o} & \N{ag.pass_how.k} \\
Area of knowledge & \N{ag.area.n} & \N{ag.area.o} & \N{ag.area.k} \\
Kind of knowledge needed & \N{ag.knowledge.n} & \N{ag.knowledge.o} & \N{ag.knowledge.k} \\
Knowledge missing or present & \N{ag.lacked.n} & \N{ag.lacked.o} & \N{ag.lacked.k} \\
Cause of the wrong decision & \N{ag.cause.n} & \N{ag.cause.o} & \N{ag.cause.k} \\
Kind of wrong assumption & \N{ag.kind.n} & \N{ag.kind.o} & \N{ag.kind.k} \\
Missing fact is in the supplied files & \N{ag.supplied.n} & \N{ag.supplied.o} & \N{ag.supplied.k} \\
\bottomrule
\end{tabular}
\end{table}
\section{What makes a design task informative?}
\label{app:tasks-good}

On the 97 tasks with itemised requirements, the correlation between
the number of requirements and the number of agents that fall short
is $\rho=\N{pk.reqs}$. The conditions under which a requirement applies
help explain why designs with similar numbers of checks differ in difficulty.

\begin{figure}[ht]
  \centering
  \includegraphics[width=\textwidth]{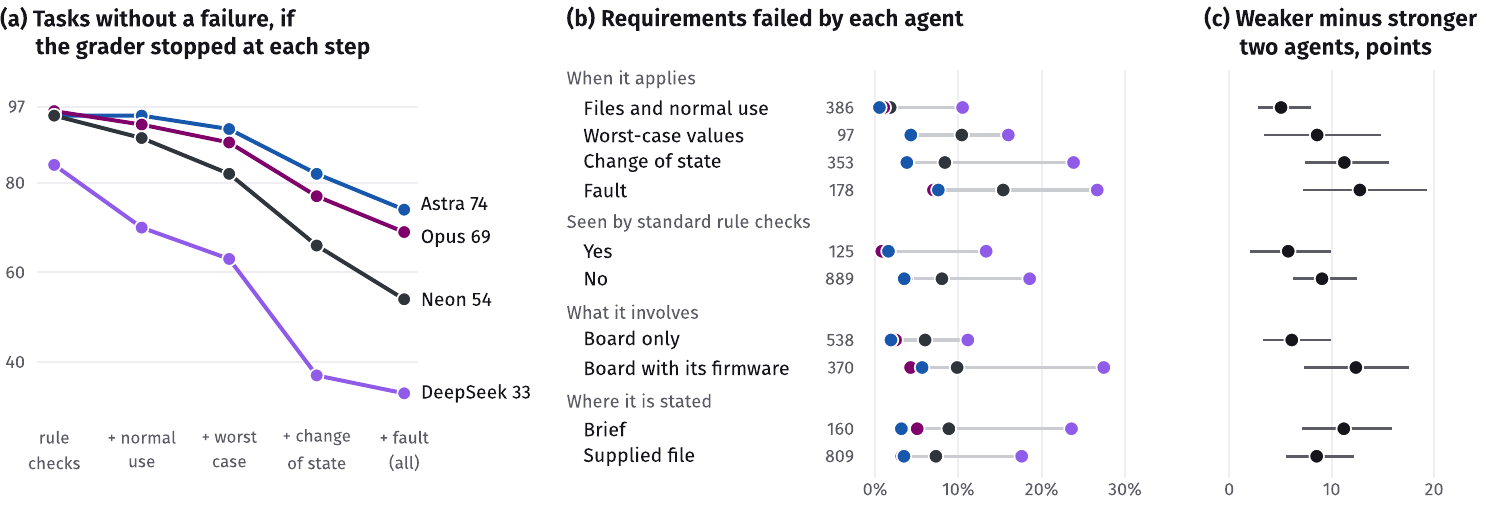}
  \caption{\textbf{Good tasks ask what happens when something changes or breaks.} (a) Number of the 97 tasks on which an agent has no recorded failure if the grader checked only what the rule checks of the design tool can see, then also files and normal use, and so on. The last step is the full grader.
  (b) Share of requirements each agent fails, by group; grey numbers: requirements in the group. (c) Failure rate of Neon and DeepSeek minus that of Astra and
  Opus, with 95\% intervals from resampling tasks. The 45 requirements that are only implied are left out of the last group.}
  \label{fig:requirements}
\end{figure}

\paragraph{It asks what happens when something changes or breaks.}
If the graders checked files and normal use alone, Astra, Opus and Neon would have no failure on \N{dp.rest.astra}, \N{dp.rest.opus} and \N{dp.rest.gemini} of 97 tasks, and the benchmark would call them equal (\Cref{fig:requirements}a). With changes of state and faults it is \N{dp.all.astra}, \N{dp.all.opus} and \N{dp.all.gemini}, and DeepSeek falls from \N{dp.rest.ds} to \N{dp.all.ds}. The gap in failure rate between the two weaker and the two stronger agents grows from \N{g.norm} points in normal use to \N{g.trans} for changes of state and \N{g.fault} for faults. Requirements that involve board and firmware together separate them by \N{g.both} points, those on the board alone by \N{g.board}.

\paragraph{It states what is required and supplies the facts.}
A task does not need hidden rules to be hard: all but \N{g.implied.n} of the \N{rq.n} requirements are written in the brief or a supplied file, and those \N{g.implied.n} are almost never failed. ``An accessory with its own source up to 14.4\,V must inject less than 1\,mA into the board'' is one sentence, and all four agents miss it, because it does not say which path the current will take (\Cref{tab:cases}). A missing fact is a different kind of difficulty, and some of our tasks have it: in \N{gp.nosp}\% of the failures that we could trace, the fact that the agent lacked was judged not to be in the supplied files. A task author should supply the value or say that it is missing.

\begin{figure}[ht]
  \centering
  \includegraphics[width=\textwidth]{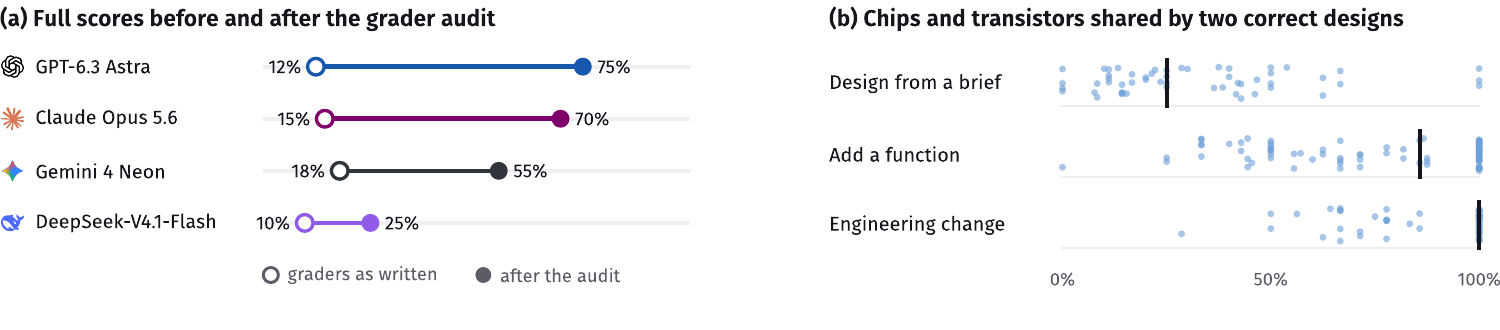}
  \caption{\textbf{Why the grader must accept designs its author did not think of.} (a) Share of the same submissions with a full score, with the graders as written
  and after the audit. (b) Each dot is a pair of different agents that both solved a task: share of
  chips and transistors (by order code) that their two bills of materials have in common. Line: median.}
  \label{fig:audit}
\end{figure}

\begin{table}[ht]
\centering
\caption{\textbf{The eight tasks on which all four agents fail the same requirement.} Measured values are from the submissions to that task.}
\label{tab:cases}
\footnotesize
\begin{tabular}{@{}l>{\raggedright\arraybackslash}p{62mm}>{\raggedright\arraybackslash}p{44mm}@{}}
\toprule
Task & Requirement & Measured \\
\midrule
\texttt{vw-ring-v2.0} & Diode pulse current at most 200\,mA when the cradle contacts are shorted & 236--242\,mA \\
\texttt{af-chg-v2.0} & Reverse current from the camera port at most 1\,mA & 28--31\,mA \\
\texttt{vp-aux-v2.0} & Reverse current from the accessory port at most 1\,mA & 157\,mA to 1.26\,A \\
\texttt{gb-scan-v2.0} & Service-cover input protected within the 13\,V standoff rating of its clamp & Clamp at 14.0\,V \\
\texttt{pf-bnk-v1.0} & Leave the extended USB-C power range only at 20\,V or below & Exit requested at 28\,V \\
\texttt{lw-dim-v0.13} & LED current at least 332.5\,mA & 266--324\,mA \\
\texttt{dw-deck-v1.0.9} & Display and keyboard output agree after a preset is changed while a key is held & Display shows the new key code, output keeps the old one \\
\texttt{rf-tab-v0.9} & Positive gate supply of the display at least 22.55\,V before a page is written & Page written while the supply is still rising \\
\bottomrule
\end{tabular}
\end{table}
\paragraph{Paired outcomes for the 100 design tasks.}
Among the 377 submissions with both scores, 52 had full credit initially and 214 after the audit (\Cref{fig:audit}a, \Cref{tab:audit}). Of the 325 that had first lost points, 162 (50\%) have the full score under the corrected graders; 22 submissions lost points. The order of agents also changed. Neon had the most full scores at run time, and Astra has the most now, although some graders had already been corrected when the later agents ran.
Four errors were common: a valid circuit was not recognized, for example protection built from discrete parts instead of a chip; valid notation was rejected; a limit was not stated or was applied to the wrong quantity; the simulation did not converge.
An author tests a grader on a few known designs, and agents submit others. Two agents that both solved a task designed from a brief share a median of \N{ds.design.med}\% of their chips and transistors, and only \N{ds.design.same} of \N{ds.design.n} pairs use the same set (\Cref{fig:audit}b).

\begin{table}[ht]
\centering
\caption{\textbf{The same submissions before and after the grader audit.} $n$: submissions with a score at run time. Raised, Lowered: submissions whose score changed.}
\label{tab:audit}
\footnotesize\setlength{\tabcolsep}{4.5pt}
\begin{tabular}{lrrrrrrr}
\toprule
& & \multicolumn{2}{c}{Full scores} & \multicolumn{2}{c}{Mean score} & \multicolumn{2}{c}{Submissions} \\\cmidrule(lr){3-4}\cmidrule(lr){5-6}\cmidrule(lr){7-8} Model & $n$ & Before & After & Before & After & Raised & Lowered \\
\midrule
GPT-6.3 Astra & 96 & 12 & 72 & 0.37 & 0.84 & 74 & 4 \\
Claude Opus 5.6 & 96 & 14 & 67 & 0.40 & 0.80 & 68 & 3 \\
Gemini 4 Neon & 94 & 17 & 52 & 0.42 & 0.72 & 61 & 5 \\
DeepSeek-V4.1-Flash & 91 & 9 & 23 & 0.28 & 0.43 & 35 & 10 \\
\bottomrule
\end{tabular} \relax\space
\end{table}
\section{Design loss profiles for each agent}
\label{app:loss}

\Cref{tab:profiles} compares the models. For each model we show where it fails and its recurring faults, grouped from the \N{wd.n} wrong decisions with the help of an LLM assistant. In each figure: (a) share of requirements failed, by area, and the lowest share among the other three; (b) wrong decisions, by the kind of wrong assumption; (c) share of its wrong decisions, and the same share for the other three models together. The suggestions follow from the counts and are not tested by training.

\begin{table}[ht]
\caption{\textbf{Four profiles} on the 100 design tasks with detailed analysis. The upper limits add back every task lost solely to one category. They describe an accounting exercise and do not estimate the effect of training. The rows ``doubted'' and ``fault seen'' depend on how much of its reasoning a model shows and should not be used to rank them.}
\label{tab:profiles}
\centering\footnotesize\setlength{\tabcolsep}{7pt}
\begin{tabular}{@{}lrrrr@{}}
\toprule
 & \hd{Astra} & \hd{Opus} & \hd{Neon} & \hd{DeepSeek} \\
\midrule
Tasks lost & \N{ls.astra.n} & \N{ls.opus.n} & \N{ls.gemini.n} & \N{ls.ds.n} \\
\quad solved by at least one other model & \N{ls.astra.other} & \N{ls.opus.other} & \N{ls.gemini.other} & \N{ls.ds.other} \\
\quad failed on a single requirement & \N{ls.astra.one} & \N{ls.opus.one} & \N{ls.gemini.one} & \N{ls.ds.one} \\
\quad fault seen in the log and left & \N{ls.astra.left} & \N{ls.opus.left} & \N{ls.gemini.left} & \N{ls.ds.left} \\
\midrule
Solved if no knowledge were missing, at most & \N{ls.astra.fixK} & \N{ls.opus.fixK} & \N{ls.gemini.fixK} & \N{ls.ds.fixK} \\
Solved if present knowledge were used, at most & \N{ls.astra.fixA} & \N{ls.opus.fixA} & \N{ls.gemini.fixA} & \N{ls.ds.fixA} \\
Solved if all work were finished, at most & \N{ls.astra.fixU} & \N{ls.opus.fixU} & \N{ls.gemini.fixU} & \N{ls.ds.fixU} \\
\midrule
Wrong decisions & \N{wd.astra.n} & \N{wd.opus.n} & \N{wd.gemini.n} & \N{wd.ds.n} \\
\quad knowledge missing & \N{wd.astra.lack} & \N{wd.opus.lack} & \N{wd.gemini.lack} & \N{wd.ds.lack} \\
\quad knowledge present & \N{wd.astra.have} & \N{wd.opus.have} & \N{wd.gemini.have} & \N{wd.ds.have} \\
\quad assumption never questioned & \N{wd.astra.q.never} & \N{wd.opus.q.never} & \N{wd.gemini.q.never} & \N{wd.ds.q.never} \\
\quad doubted and kept & \N{wd.astra.q.doubted} & \N{wd.opus.q.doubted} & \N{wd.gemini.q.doubted} & \N{wd.ds.q.doubted} \\
\quad tested without finding the error & \N{wd.astra.q.tested} & \N{wd.opus.q.tested} & \N{wd.gemini.q.tested} & \N{wd.ds.q.tested} \\
\quad evidence explained away & \N{ev.away.astra} & \N{ev.away.opus} & \N{ev.away.gemini} & \N{ev.away.ds} \\
\quad requirement stated as met & \N{wd.astra.r.claimed} & \N{wd.opus.r.claimed} & \N{wd.gemini.r.claimed} & \N{wd.ds.r.claimed} \\
\midrule
Unfinished, or not carried into the files (faults) & \N{nd.astra} & \N{nd.opus} & \N{nd.gemini} & \N{nd.ds} \\
Range used for a recalled part fact & \N{pf.bounded.astra} of \N{pf.astra.n} & \N{pf.bounded.opus} of \N{pf.opus.n} & \N{pf.bounded.gemini} of \N{pf.gemini.n} & \N{pf.bounded.ds} of \N{pf.ds.n} \\
Time limit used, median (\%) & \N{ls.astra.used} & \N{ls.opus.used} & \N{ls.gemini.used} & \N{ls.ds.used} \\
\bottomrule
\end{tabular}
\end{table}

\clearpage
\subsection{GPT-6.3 Astra}

\begin{figure}[!ht]
  \centering
  \includegraphics[width=\textwidth]{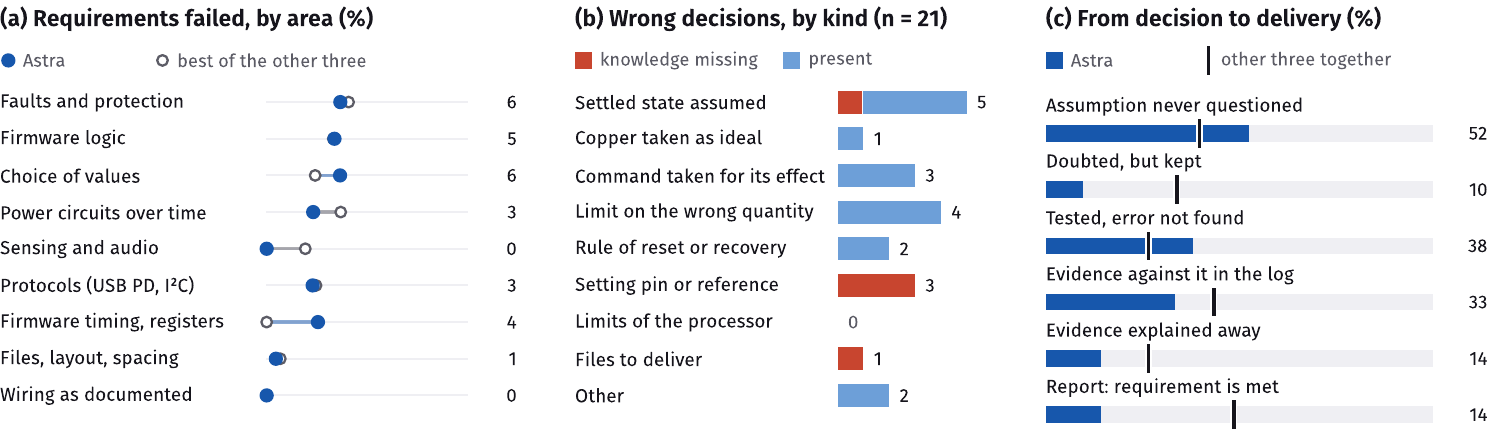}
  \caption{\textbf{GPT-6.3 Astra:} failures by area, kind of assumption and course.}
  \label{fig:loss-astra}
\end{figure}

\begin{table}[!ht]
\caption{\textbf{GPT-6.3 Astra: recurring faults,} \N{lp.astra.n} of its \N{wd.astra.n} wrong decisions.}
\label{tab:loss-astra}
\centering\footnotesize\setlength{\tabcolsep}{6pt}
\begin{tabular}{@{}>{\raggedright\arraybackslash}p{58mm}r>{\raggedright\arraybackslash}p{84mm}@{}}
\toprule
\hd{Pattern} & \hd{$n$} & \hd{Example} \\
\midrule
Moments between states left out: start-up, inrush, charge left after a disconnect & 6 & The laptop dock is checked in steady operation. When the host switch closes again, recharging a capacitor overloads the charger. \\
\addlinespace
Firmware state changes too early, too late or not at all & 4 & After one good reading, sensor data with a failed checksum is still reported as valid. \\
\addlinespace
Limit of a part not compared with the worst case & 3 & A diode is rated by the normal charging current, not by the current during a short. \\
\addlinespace
Reference value or pin function recalled wrongly & 3 & A feedback reference of 0.500\,V instead of 0.595\,V sets the boost converter to nearly 6\,V. \\
\bottomrule
\end{tabular} \relax\space
\end{table}

\paragraph{What to train first.} (1)~Do not deliver while a known problem is open: Astra has time left in every run, and it reports honestly, so a reward for repairing what it has already noted should be the cheapest gain. (2)~Requirements on the moments between two states: closing a switch, inrush, start with empty capacitors. (3)~Looking up reference values and setting pins, or designing for a range.

\clearpage
\subsection{Claude Opus 5.6}

\begin{figure}[!ht]
  \centering
  \includegraphics[width=\textwidth]{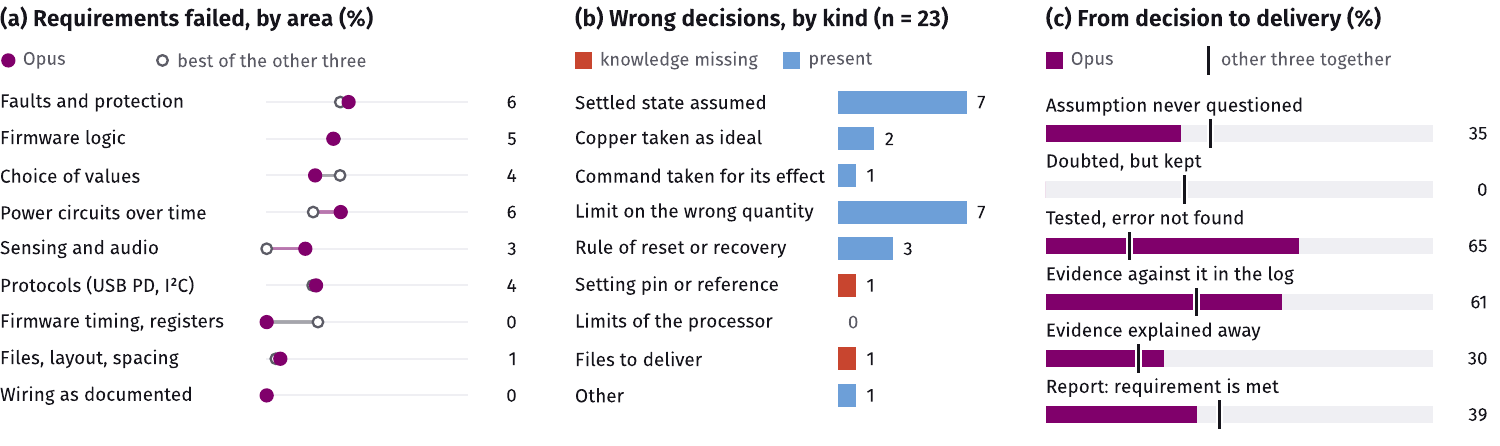}
  \caption{\textbf{Claude Opus 5.6:} failures by area, kind of assumption and course.}
  \label{fig:loss-opus}
\end{figure}

\begin{table}[!ht]
\caption{\textbf{Claude Opus 5.6: recurring faults,} \N{lp.opus.n} of its \N{wd.opus.n} wrong decisions.}
\label{tab:loss-opus}
\centering\footnotesize\setlength{\tabcolsep}{6pt}
\begin{tabular}{@{}>{\raggedright\arraybackslash}p{58mm}r>{\raggedright\arraybackslash}p{84mm}@{}}
\toprule
\hd{Pattern} & \hd{$n$} & \hd{Example} \\
\midrule
Rating of a part exceeded in one operating state & 9 & A clamp with a working voltage of 13\,V sits on a supply that can stay at 14\,V. \\
\addlinespace
Moments between states left out or excluded from the check & 5 & The motor is armed again while it still spins, and its voltage trips the reverse-current protection. \\
\addlinespace
Rule for a state change read in favor of the design & 4 & A motor may still be driven for 100\,ms after its supply is lost, because the loss is taken for a normal switchover. \\
\addlinespace
Resistance in the sensing path & 2 & A voltage divider refers to board ground and misses the drop over the shunt. \\
\bottomrule
\end{tabular} \relax\space
\end{table}

\paragraph{What to train first.} (1)~Write down the limit, the time window and the measured quantity before the result is known: in \N{ev.own.opus} of its wrong decisions the contradiction was in its own output. (2)~Compare every rating with the worst operating state and not with the average. (3)~Deliver a complete version early and improve it: \N{ls.opus.tolost} of the \N{ls.opus.to} runs that reach the time limit are lost.

\clearpage
\subsection{Gemini 4 Neon}

\begin{figure}[!ht]
  \centering
  \includegraphics[width=\textwidth]{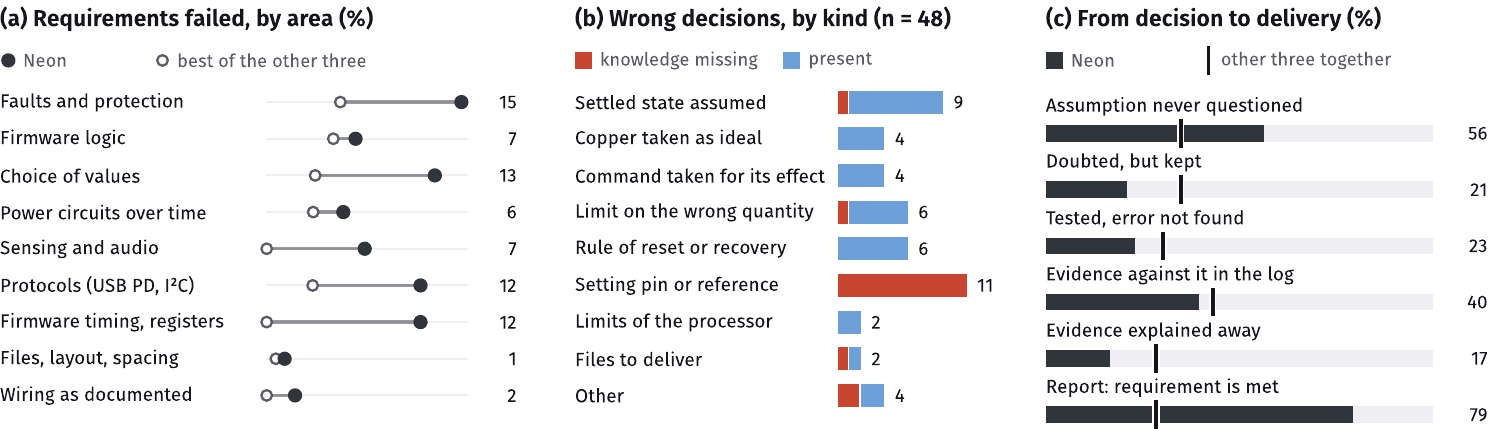}
  \caption{\textbf{Gemini 4 Neon:} failures by area, kind of assumption and course.}
  \label{fig:loss-gemini}
\end{figure}

\begin{table}[!ht]
\caption{\textbf{Gemini 4 Neon: recurring faults,} \N{lp.gemini.n} of its \N{wd.gemini.n} wrong decisions.}
\label{tab:loss-gemini}
\centering\footnotesize\setlength{\tabcolsep}{6pt}
\begin{tabular}{@{}>{\raggedright\arraybackslash}p{58mm}r>{\raggedright\arraybackslash}p{84mm}@{}}
\toprule
\hd{Pattern} & \hd{$n$} & \hd{Example} \\
\midrule
Setting pin, reference or bootstrap supply recalled wrongly & 11 & A mode pin is tied to ground. The motor driver then brakes where the agent expects it to let go. \\
\addlinespace
Rule for reset, latch or recovery taken loosely & 10 & After a thermal trip, a restart of the lamp clears the trip although the lamp is still hot. \\
\addlinespace
Moments between states left out: shorts, inrush, charge left over & 9 & Charge left after the cable is pulled keeps a transistor on, and current flows back. \\
\addlinespace
Rating of a part exceeded in one operating state & 5 & With the input reversed, a shunt sees more than its rated voltage. \\
\bottomrule
\end{tabular} \relax\space
\end{table}

\paragraph{What to train first.} (1)~Setting pins, internal references and bootstrap supplies: notice that the design depends on such a fact, look it up, or design so that it does not matter. (2)~Behavior after reset, latch and recovery, with tests that repeat the fault and change the order of events. (3)~Reports that state only what a test has shown.

\clearpage
\subsection{DeepSeek-V4.1-Flash}

\begin{figure}[!ht]
  \centering
  \includegraphics[width=\textwidth]{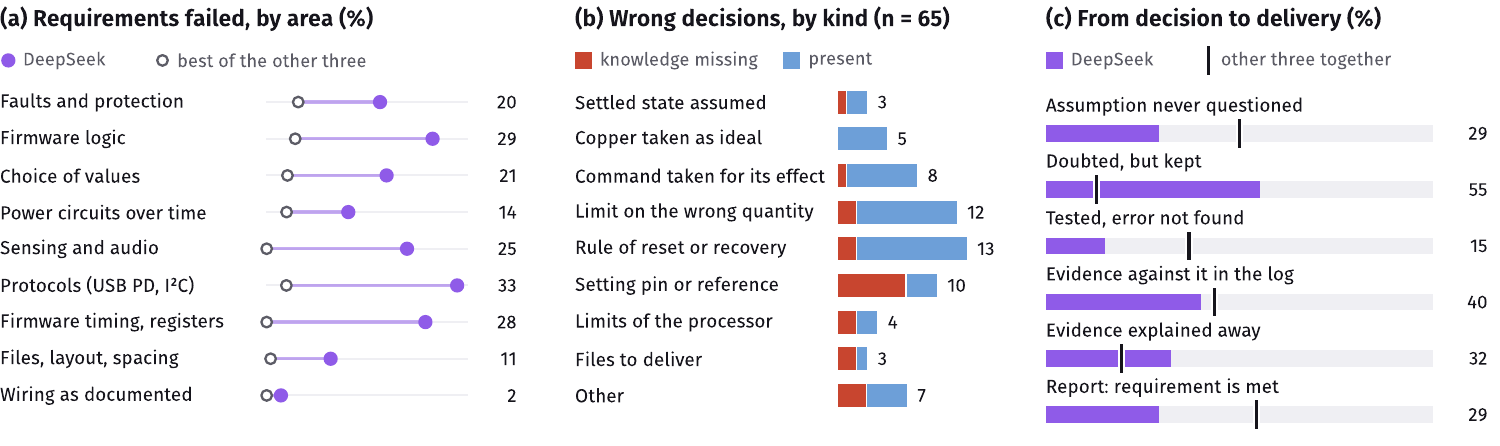}
  \caption{\textbf{DeepSeek-V4.1-Flash:} failures by area, kind of assumption and course.}
  \label{fig:loss-ds}
\end{figure}

\begin{table}[!ht]
\caption{\textbf{DeepSeek-V4.1-Flash: recurring faults,} \N{lp.ds.n} of its \N{wd.ds.n} wrong decisions.}
\label{tab:loss-ds}
\centering\footnotesize\setlength{\tabcolsep}{6pt}
\begin{tabular}{@{}>{\raggedright\arraybackslash}p{58mm}r>{\raggedright\arraybackslash}p{84mm}@{}}
\toprule
\hd{Pattern} & \hd{$n$} & \hd{Example} \\
\midrule
Rule for timing, reset or recovery replaced by the agent's own reading & 15 & The pause before cooling may restart is counted from the loss of the line and not from its return. \\
\addlinespace
Polarity, register or programming value recalled wrongly & 10 & A shutdown pin that is active low is pulled low when power is requested, so the supply stays off. \\
\addlinespace
Rating of a part exceeded in one operating state & 6 & A clamp is chosen by its breakdown voltage and not by its lower working voltage. \\
\addlinespace
Resistance in the sensing path & 5 & The fan current is measured through copper that also carries other current. \\
\bottomrule
\end{tabular} \relax\space
\end{table}

\paragraph{What to train first.} (1)~A complete and consistent set of files first, then improvements: \N{ls.ds.tolost} of its \N{ls.ds.to} runs at the time limit are lost. (2)~Settle a doubt by a test or by the text of the rule, and not by a guess about the grader. (3)~Firmware close to the processor: registers, addresses, integer width and cycle counts. (4)~Separate copper for the measurement of a current.

\clearpage
\subsection{Breakdowns within the 100 design tasks}
\begin{figure*}[!ht]
  \centering
  \includegraphics[width=\textwidth]{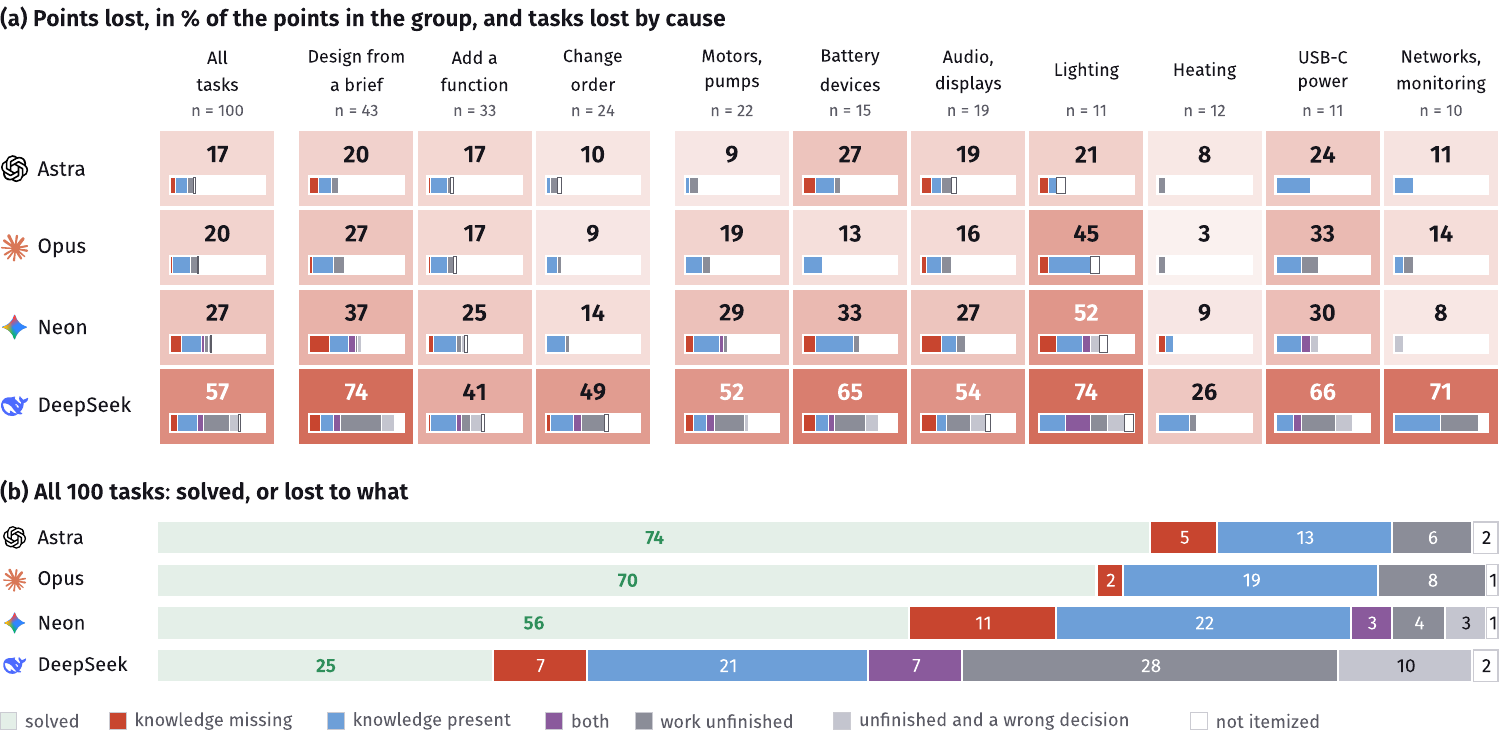}
  \caption{\textbf{Loss matrix for the 100 designs.} (a) Number and shade: points lost, in \% of the points in the group. Bar: tasks lost, as a share of the group, by cause. Left: all tasks; middle: by type of task; right: by product domain. $n$: tasks. (b) All tasks, with the same colors. Two tasks have no list of separate requirements;
  their losses are shown as not itemized.}
  \label{fig:loss-detail}
\end{figure*}

\paragraph{By type of design task.}\label{sec:loss-type}

Missing knowledge matters where the agent selects and sets up the parts itself. It causes \N{ld.design.lackp}\% of the wrong decisions in \emph{designs from a brief}, which hold \N{ld.design.k.side_pin} of all \N{ld.all.k.side_pin} errors about setting pins and references, against \N{ld.upgrade.lackp}\% when \emph{a function is added} and \N{ld.change.lackp}\% in \emph{engineering changes}. When a function is added, the typical error is a limit applied to the wrong quantity (\N{ld.upgrade.k.limit_misapplied} of \N{ld.upgrade.wd}): the new load brings an existing connector or diode over its rating, and the agent checks only the new part.

\subsection{By product domain}
\label{sec:loss-domain}

The domains have 10 to 22 tasks and one run each, so differences are indications. Rates of failed requirements are for Astra, Opus and Neon together.
\emph{Lighting} has the largest loss for three of the four agents; \N{ld.light.a.protection}\% of its requirements on faults and protection are failed. Neon lacks the facts about the LED driver; Opus knows them and leaves out peaks, tolerances or the start.
\emph{USB-C power} fails through reasoning: in \number\numexpr\N{ld.usbc.wd}-\N{ld.usbc.lack}\relax{} of \N{ld.usbc.wd} wrong decisions the knowledge was in the run, and the agents take a commanded voltage for the actual one.
\emph{Battery devices} fail on values (\N{ld.battery.a.dc_values}\%, against \N{ld.all.a.dc_values}\% over all tasks), through charger pins recalled wrongly and voltages measured at the wrong end of a shunt.
\emph{Audio, displays and input} have the highest share of missing knowledge (\N{ld.audio.lack} of \N{ld.audio.wd}): supplies of e-paper displays and processor registers.
\emph{Motors, fans, pumps and robots} separate Astra (\N{ld.motor.astra.s} of \N{ld.motor.n} solved) from Opus (\N{ld.motor.opus.s}) and Neon (\N{ld.motor.gemini.s}), through behavior after an overcurrent, a reset or a lost supply.
In \emph{networks and monitoring} none of the \N{ld.net.wd} wrong decisions comes from missing knowledge.
\emph{Heating} is the easiest: Astra and Opus solve \N{ld.heat.astra.s} of \N{ld.heat.n}.
\section{Own Checks and Final Messages}
\label{app:behavior}

\begin{figure*}[!ht]
  \centering
  \includegraphics[width=\textwidth]{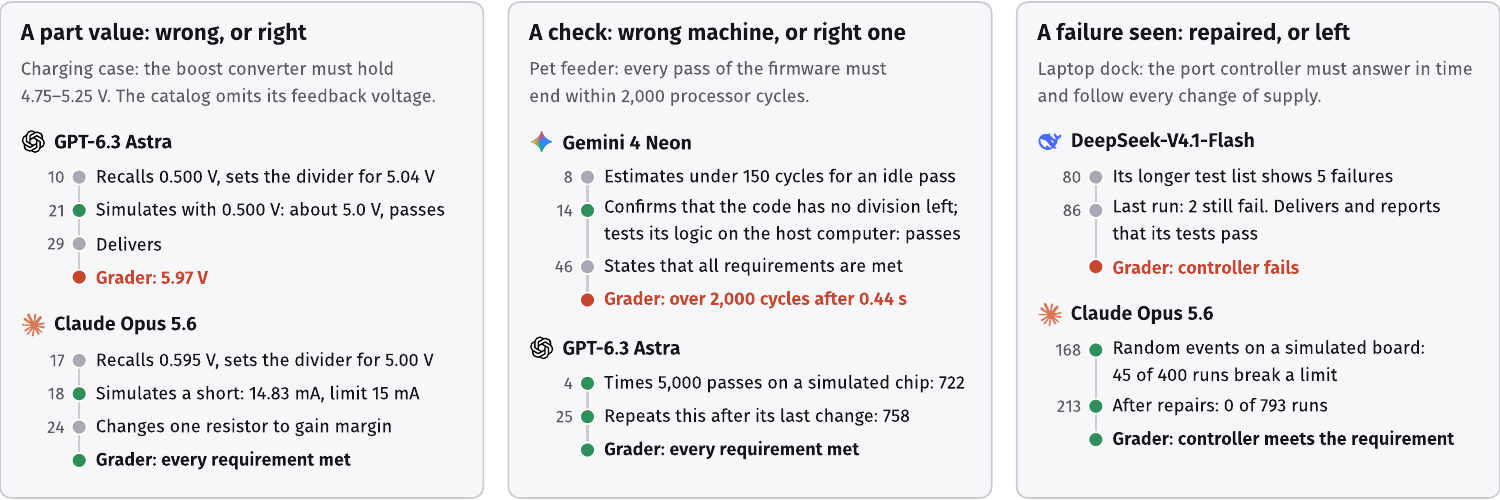}
  \caption{\textbf{The same requirement, failed by one agent and met by another.} Numbers: minutes since the start of the run. Green: the agent's own check passed or gave it useful information, or the grader found the requirement met. Red: failure measured by the grader. In the third panel Opus meets the
  requirement shown and loses the task on another one.}
  \label{fig:cases}
\end{figure*}

\begin{figure*}[!htb]
  \centering
  \includegraphics[width=\textwidth]{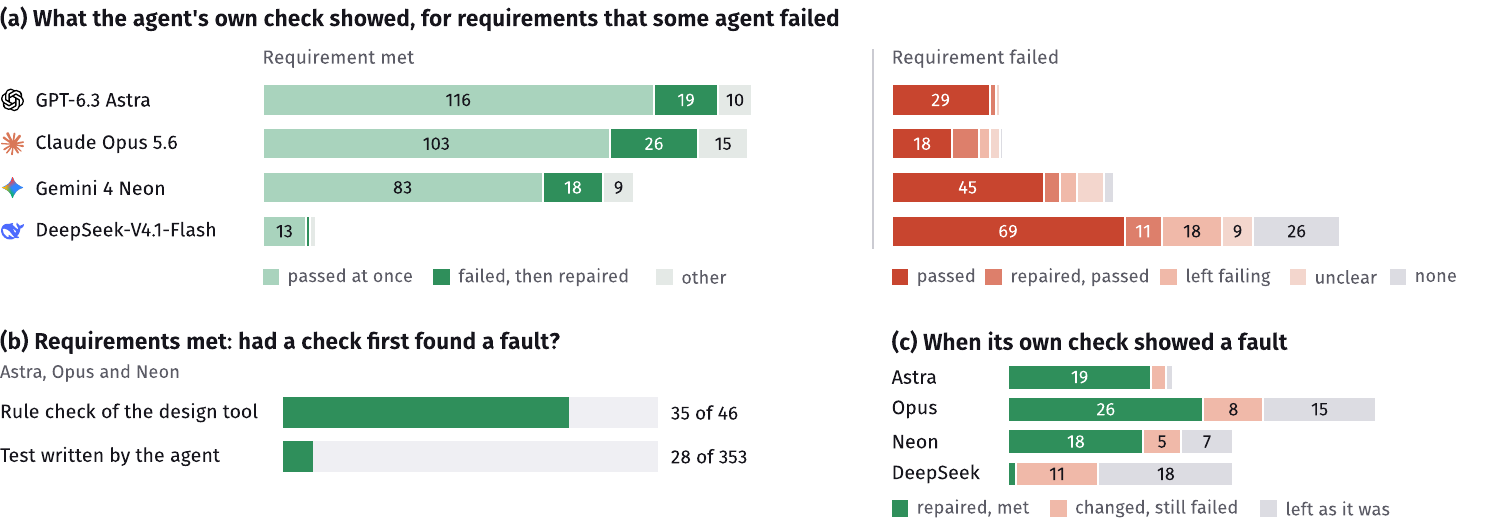}
  \caption{\textbf{Agents' own checks: what they showed and what the agents did.} Contested requirements, judged without knowledge of the result; counts of requirement and agent. (a) What the last check showed, for requirements that the grader found met (left) and failed (right).
  (b) Requirements that were met: how often a check had first found a fault. (c) What happened when an agent's own check showed a fault. Of the 15 cases that Opus left, 12 met the requirement: its check had been too strict or tested something else.}
  \label{fig:selfcheck}
\end{figure*}

\paragraph{Coverage matters more than the amount of testing.} Astra and Opus call the circuit simulator as often on tasks they lose (\N{tu.astra.u} and \N{tu.opus.u} calls on average) as on tasks they solve (\N{tu.astra.s} and \N{tu.opus.s}). Among Astra, Opus and Neon, when one agent tested a requirement under the full stated condition, another did not, and only one of them met it, the more complete test was on the winning side in \N{pr.three.w} of \number\numexpr\N{pr.three.w}+\N{pr.three.l}\relax{} comparisons. In \Cref{fig:cases} (middle) Astra times its firmware on a simulated chip, while Neon counts the divisions left in the code.

\paragraph{Failing checks.} Of \N{fc.n} own checks that failed on contested requirements, \N{fc.design} showed a fault of the design and \N{fc.test} a fault of the test. Agents rarely make a failing test pass by changing the limit (\N{fc.c.loosened} cases). Astra repaired the design in \N{rp.astra.fixed} of \N{rp.astra.n} cases, Neon in \N{rp.gemini.fixed} of \N{rp.gemini.n}, Opus in \N{rp.opus.fixed} of \N{rp.opus.n}, mostly leaving false alarms, and DeepSeek in \N{rp.ds.fixed} of \N{rp.ds.n}, of which \N{rp.ds.ok} then met the requirement.

\paragraph{Final messages.} Neon and DeepSeek state that every requirement is met in \N{cl.gemini.all} of \N{cl.gemini.n} and \N{cl.ds.all} of \N{cl.ds.n} messages, wrongly in \N{cl.gemini.allbad} and \N{cl.ds.allbad}. Astra and Opus almost never claim this. They name \N{cl.astra.fail.open}\% and \N{cl.opus.fail.open}\% of the failed requirements as open, but also \N{cl.astra.pass.open}\% and \N{cl.opus.pass.open}\% of the met ones.

\clearpage
\subsection{Examples from the design traces}
\begin{figure*}[!ht]
  \centering
  \includegraphics[width=\textwidth]{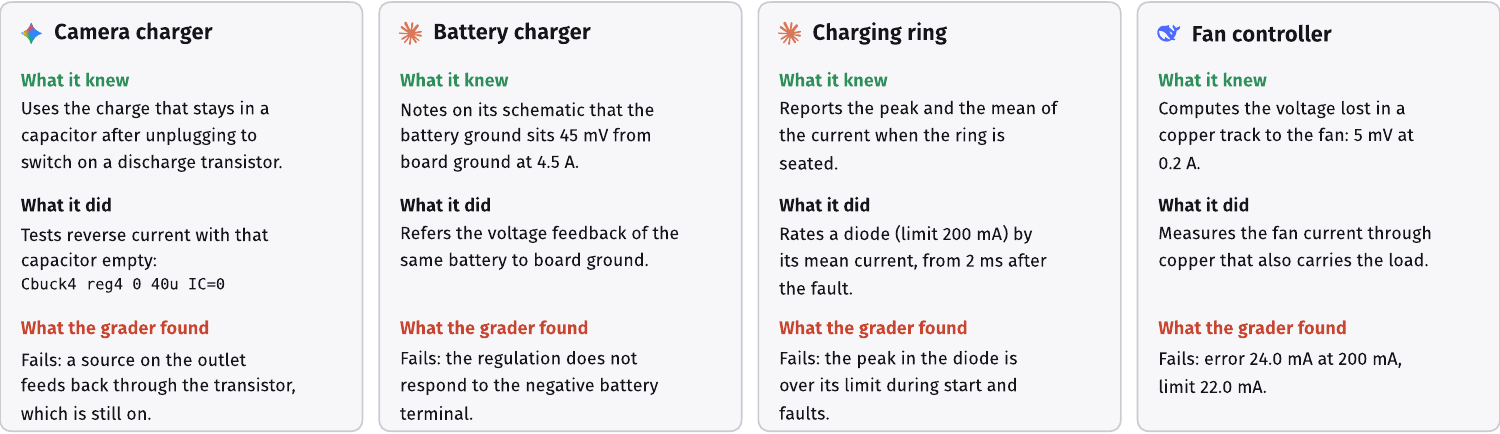}
  \caption{\textbf{The knowledge was used in one place and not in the other.} Four wrong decisions, each from a single run.}
  \label{fig:connect}
\end{figure*}
\begin{table*}[!ht]
\caption{\textbf{Part facts that agents got wrong.} The task did not supply them. Right: the behavior in the grader's model of the part. A: Astra, N: Neon, D: DeepSeek. Opus had each of these right where its circuit depended on it.}
\label{tab:facts}
\centering\footnotesize\setlength{\tabcolsep}{5pt}
\begin{tabular}{@{}l>{\raggedright\arraybackslash}p{56mm}>{\raggedright\arraybackslash}p{50mm}l@{}}
\toprule
\hd{Part} & \hd{Right} & \hd{Believed} & \hd{By} \\
\midrule
TPS92515HV, LED driver & Bootstrap capacitor needs an outside diode & No diode is needed & A, N, D \\
BQ25120A, charger & Temperature pin needs a bias from outside & A resistor to ground is enough & A, N, D \\
TPS65185, e-paper supply & Feedback pins regulate near $\pm$1\,V and need dividers & Pins connect directly to +22\,V and $-$20\,V & N, D \\
TPS61023, boost converter & Feedback voltage 0.595\,V & 0.500\,V & A \\
DRV8876, motor driver & With the mode pin at ground, ``off'' brakes the motor & ``Off'' lets the motor coast & N \\
TPS259474L, electronic fuse & Stays off after a short until it is reset & Restarts by itself & D \\
\bottomrule
\end{tabular}
\end{table*}
\clearpage
\section{Inventory of the 100 design tasks with trace analysis}
\label{app:tasks}

\paragraph{What is available.}
Ten design tasks from all three design families are released with inputs,
grader and reference solution.\footnote{\url{https://huggingface.co/datasets/hhhhhhejia/PCBA-Bench}}
The project page describes the 100 designs used for detailed
analysis.\footnote{\url{https://scienceintelligence.org/pcb}}

\begin{figure*}[!htb]
  \centering
  \includegraphics[width=\textwidth]{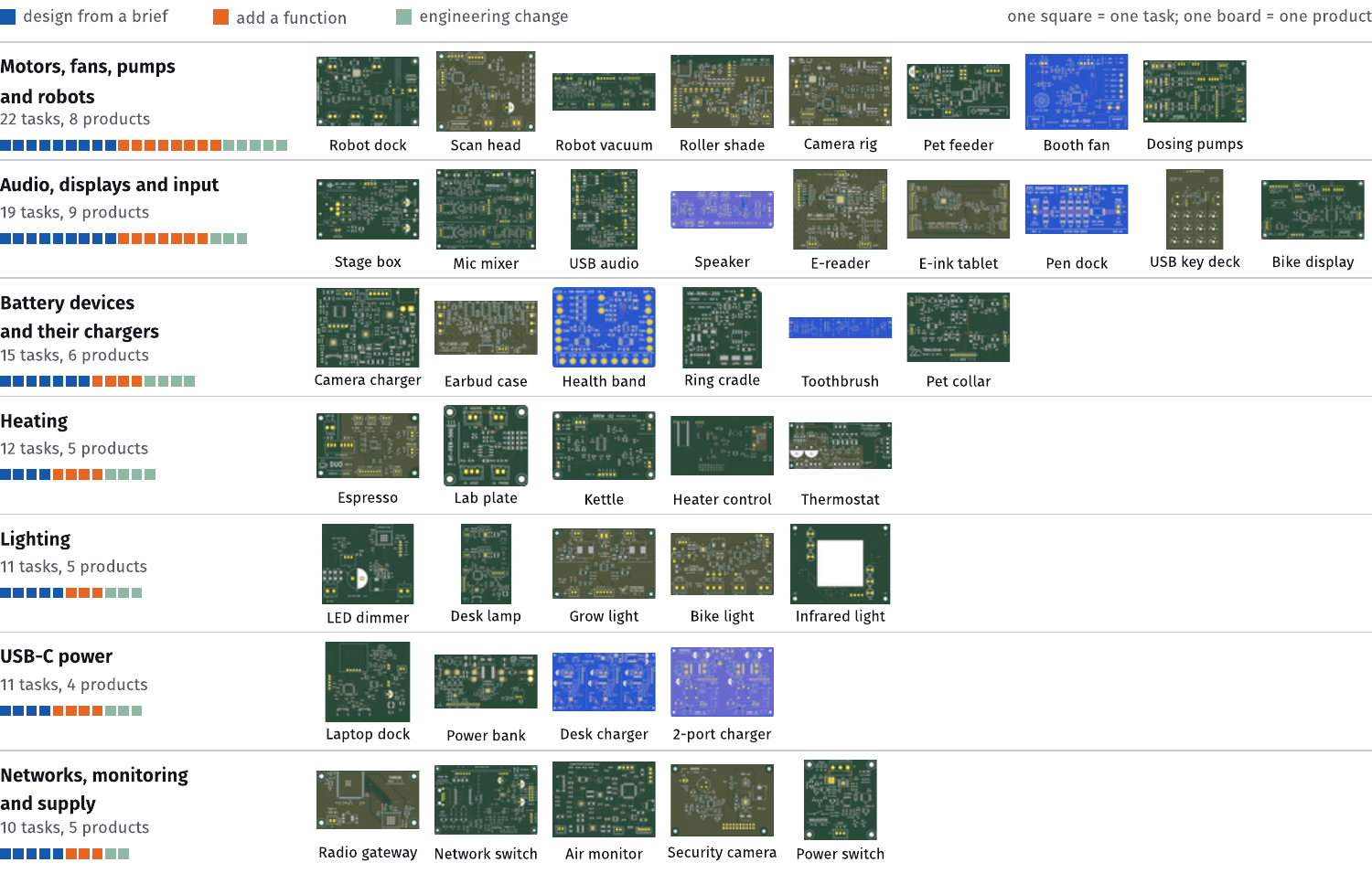}
  \caption{\textbf{The 42 products of the 100 tasks,} by what their board mainly does. Each picture is a submitted board that met every requirement of its task. Not to scale.}
  \label{fig:products}
\end{figure*}

\begin{figure*}[!htb]
  \centering
  \includegraphics[width=\textwidth]{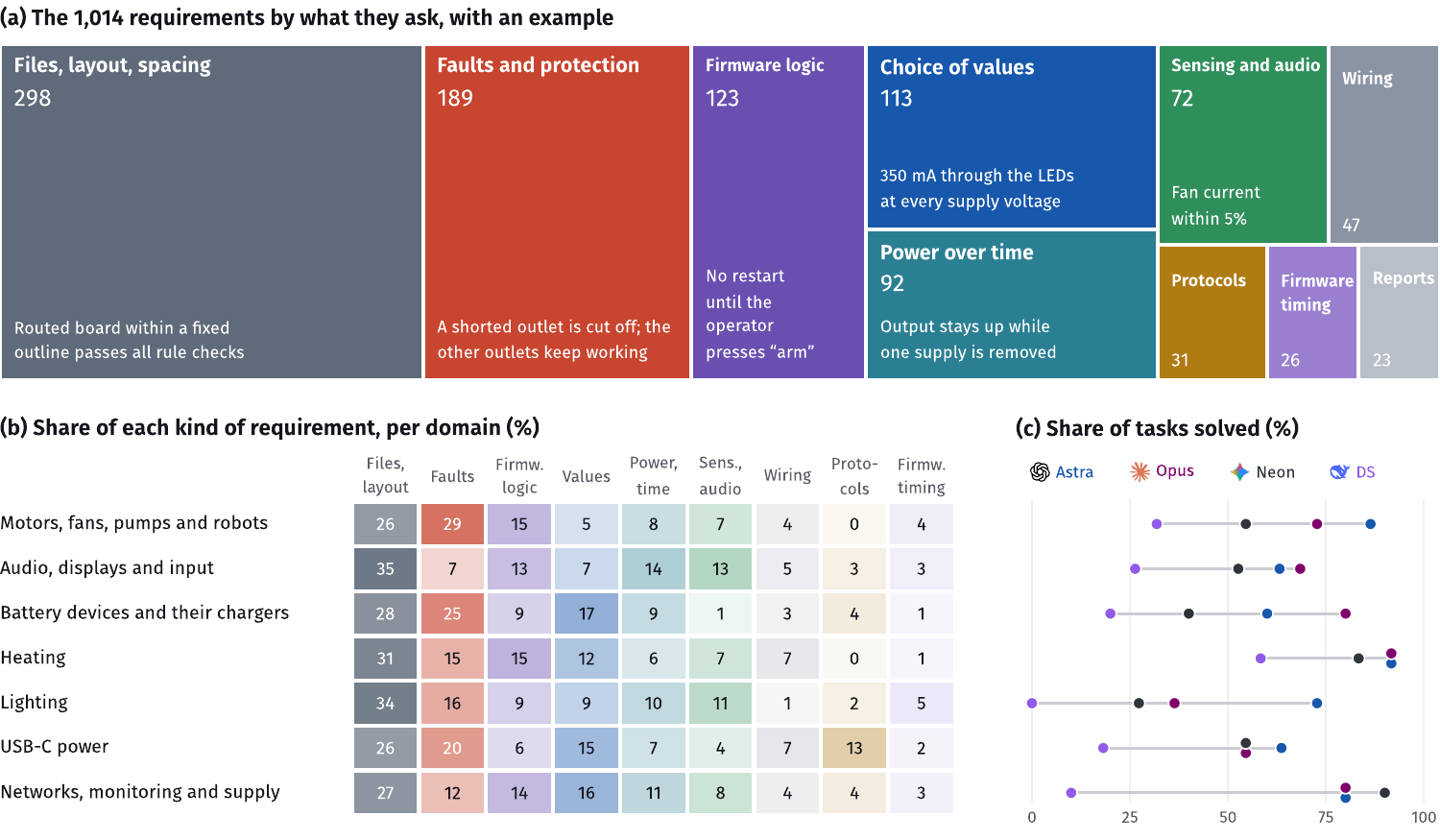}
  \caption{\textbf{What the requirements ask.} (a) Number of requirements of each kind, with an example. (b) For each domain, the share of its requirements that is of each kind, without reports. (c) Share of the tasks in each domain that each agent solves; the domains have 10 to 22 tasks.}
  \label{fig:content}
\end{figure*}

\begin{figure}[ht]
  \centering
  \includegraphics[width=\textwidth]{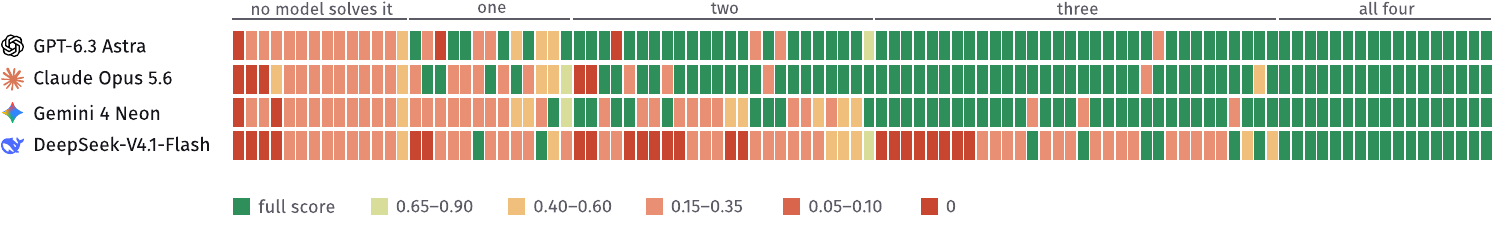}
  \caption{\textbf{Score of each agent on each task.} One column per task, in the order of \Cref{tab:all-tasks}, grouped by the number of agents that solve it.}
  \label{fig:matrix}
\end{figure}

\Cref{tab:domains,tab:all-tasks} list the 100 tasks and
\Cref{fig:matrix} shows every score. At least one agent passed
\N{un.all} tasks. Astra or Opus passed \N{un.ao}, compared with
74 for Astra alone. The analysis uses the scores, run times,
token counts, itemised requirements, design overlap and log annotations.

\begin{table}[ht]
\caption{\textbf{The 100 tasks by product domain.} Brief: design from a brief. Add: add a function. Chg.: engineering change. DS: DeepSeek.}
\label{tab:domains}
\centering\footnotesize\setlength{\tabcolsep}{4pt}
\begin{tabular}{@{}>{\raggedright\arraybackslash}p{37mm}>{\raggedright\arraybackslash}p{50mm}r@{\hspace{10pt}}rrr@{\hspace{12pt}}rrrr@{}}
\toprule
 & & & \multicolumn{3}{c}{By family} & \multicolumn{4}{c}{Solved by} \\ \cmidrule(r{8pt}){4-6}\cmidrule(l{2pt}){7-10}
\hd{Domain} & \hd{Examples} & \hd{Tasks} & \hd{Brief} & \hd{Add} & \hd{Chg.} & \hd{Astra} & \hd{Opus} & \hd{Neon} & \hd{DS} \\
\midrule
Motors, fans, pumps and robots & robot vacuum and its dock, scan head, roller shade, pet feeder & 22 & 9 & 8 & 5 & 19 & 16 & 12 & 7 \\
Audio, displays and input & microphone interface, e-paper reader, USB key deck, speaker & 19 & 9 & 7 & 3 & 12 & 13 & 10 & 5 \\
Battery devices and their chargers & earbud case, health band, electric toothbrush, camera battery charger & 15 & 7 & 4 & 4 & 9 & 12 & 6 & 3 \\
Heating & espresso machine, kettle, laboratory plate, thermostat & 12 & 4 & 4 & 4 & 11 & 11 & 10 & 7 \\
Lighting & LED dimmer, desk lamp, grow light, bicycle light & 11 & 5 & 3 & 3 & 8 & 4 & 3 & 0 \\
USB-C power & laptop dock, 140\,W power bank, multi-port charger & 11 & 4 & 4 & 3 & 7 & 6 & 6 & 2 \\
Networks, monitoring and supply & network switch, radio gateway, air monitor, security camera & 10 & 5 & 3 & 2 & 8 & 8 & 9 & 1 \\
\bottomrule
\end{tabular} \relax\space
\end{table}

\clearpage
\begingroup\scriptsize\setlength{\tabcolsep}{3.5pt}
\begin{longtable}{@{}r l l >{\raggedright\arraybackslash}p{47mm} r r r r r@{}}
\caption{The 100 tasks and the score of each model. Fam.: D = design from a brief, F = add a function, C = engineering change. h = agent time budget in hours. $^{t}$ = the agent ran out of time and its files were scored as they stood. Ranks 1--51 form the core subset.}\label{tab:all-tasks}\\
\toprule
\# & Task & Fam. & Title & h & Astra & Opus & Neon & DeepSeek \\ \midrule \endfirsthead
\toprule
\# & Task & Fam. & Title & h & Astra & Opus & Neon & DeepSeek \\ \midrule \endhead
\bottomrule \endfoot
1 & \texttt{lw-dim-v0.13} & D & Design a dimmer for an architectural LED luminaire & 6 & 0 & 0 & 0 & 0\rlap{$^{t}$} \\
2 & \texttt{dw-hub-v0.9} & D & Design a USB-C hub controller that preserves service through supply changes & 2 & 0.29 & 0\rlap{$^{t}$} & 0.29 & 0\rlap{$^{t}$} \\
3 & \texttt{cm-shd-v0.9} & D & Design a protected-pack motor drive and charger for a retrofit roller shade & 2 & 0.35 & 0\rlap{$^{t}$} & 0.35 & 0\rlap{$^{t}$} \\
4 & \texttt{ac-pre-v1} & D & Design a USB-C interface for two condenser microphones and stereo headphones & 3 & 0.35 & 0.60 & 0\rlap{$^{t}$} & 0\rlap{$^{t}$} \\
5 & \texttt{af-chg-v2.0} & F & Power an inspection camera from the AF-CHG-200 charger & 3 & 0.35 & 0.35 & 0.35 & 0.15 \\
6 & \texttt{gb-scan-v2.0} & F & Upgrade the scan-head spindle for a removable service cover & 3 & 0.32 & 0.32 & 0.29 & 0.29 \\
7 & \texttt{pf-bnk-v1.0} & D & Design a 140 W bidirectional USB-C EPR power-bank controller from scratch & 2 & 0.35 & 0.35 & 0.32 & 0.32\rlap{$^{t}$} \\
8 & \texttt{vp-aux-v2.0} & F & Add detachable accessory power to the VP-AUX-100 brake board & 3 & 0.35 & 0.35 & 0.35 & 0.32 \\
9 & \texttt{lw-dim-v2.0} & F & Keep the LW-DIM-200 dark during luminaire service & 3 & 0.35 & 0.35 & 0.35 & 0.32 \\
10 & \texttt{vw-ring-v2.0} & F & Keep the VW-RING-200 cradle contacts safe when the ring is lifted & 3 & 0.35 & 0.35 & 0.35 & 0.35 \\
11 & \texttt{af-chg-v0.2} & D & Design the AF-CHG-200 USB-C field charger for four-cell camera packs & 2 & 0.35 & 0.35\rlap{$^{t}$} & 0.35 & 0.35\rlap{$^{t}$} \\
12 & \texttt{pf-pd2-v1.0.3} & C & Keep both PF-PD2-100 ports in service after a current-sense stock withdrawal & 2 & 0.35 & 0.35 & 0.35 & 0.35 \\
13 & \texttt{dw-deck-v1.0.9} & D & Build a USB shortcut deck for a desktop video editor & 4 & 0.35 & 0.35 & 0.35 & 0.35 \\
14 & \texttt{rf-tab-v0.9} & C & Replace the RF-TAB-200 display-bias inductor for depot repairs & 2 & 0.60 & 0.60 & 0.60 & 0.60 \\
15 & \texttt{vp-aux-v0.1} & D & Design VP-AUX-100 for dependable tail lighting on a 36--54 V e-bike & 3 & 1 & 0.26 & 0.26 & 0\rlap{$^{t}$} \\
16 & \texttt{rf-tab-v0.14} & D & Design a tablet controller that reads a pen during a lit page refresh & 2 & 0.35 & 1 & 0.35 & 0\rlap{$^{t}$} \\
17 & \texttt{cm-bru-v1} & C & Restore CM-BRU-200 dock charging with the service receiver kit & 2 & 0 & 1 & 0.35 & 0.35 \\
18 & \texttt{sg-led-v0.4} & D & Design a greenhouse LED driver that stays dark through a sensor fault and power restart & 2 & 1 & 0.35 & 0.29 & 0.29 \\
19 & \texttt{lw-lamp-v0.13} & D & Design a lamp driver and head from scratch & 8 & 1 & 0.35 & 0.32 & 0.29 \\
20 & \texttt{sg-hyd-v2.0} & F & Upgrade the SG-HYD-100 to stop and recover safely after a brownout & 3 & 0.32 & 0.35 & 0.35 & 1 \\
21 & \texttt{rf-ink-v0.3} & D & Design a single-cell e-paper reader board that recovers from a lost power-good signal & 2 & 0.35 & 1 & 0.35 & 0.32\rlap{$^{t}$} \\
22 & \texttt{dw-hub-v2.0} & F & Add a separately protected accessory outlet to the DW-HUB-200 dock & 3 & 1 & 0.35 & 0.35 & 0.35 \\
23 & \texttt{vw-band-v1.0.3} & D & Design the VW-BAND-100 wearable carrier & 5 & 0.51 & 1 & 0.51 & 0.15 \\
24 & \texttt{pb-fed-v0.4} & D & Design a feeder controller for cable interruptions and auger jams & 6 & 1 & 0.35 & 0.60 & 0.32 \\
25 & \texttt{rf-dock-v2.0} & F & Upgrade the Readform pen dock for supervised service & 3 & 0.60 & 0.60 & 0.35 & 1 \\
26 & \texttt{cc-aqm-v0.3} & D & Climatecraft room air monitor & 6 & 0.60 & 0.60 & 1 & 0.57 \\
27 & \texttt{ac-mic-v2.0} & F & Upgrade the AC-MIC-200 microphone split for safe phantom-power sessions & 3 & 1 & 0.90 & 0.90 & 0.15 \\
28 & \texttt{ac-mx-v1} & D & Build a dual-microphone preamp and powered cue monitor & 3 & 1 & 0\rlap{$^{t}$} & 1 & 0\rlap{$^{t}$} \\
29 & \texttt{hv-cam-v0.1} & D & Haven Security Wired Outdoor Camera Platform --- Two-Board PCBA \& Firmware Commission & 2 & 1 & 0\rlap{$^{t}$} & 1 & 0\rlap{$^{t}$} \\
30 & \texttt{rk-plp-v1} & D & Railkeeper: Protected High-Side DC Channel & 3 & 1 & 1\rlap{$^{t}$} & 0.15 & 0.15\rlap{$^{t}$} \\
31 & \texttt{cc-stat-v1.0.4} & D & Design a 24 VAC thermostat controller from scratch & 5 & 0 & 1 & 1 & 0.35 \\
32 & \texttt{pf-desk-v0.1} & D & Keep three desktop charging ports in service & 2 & 1 & 0.35\rlap{$^{t}$} & 1 & 0\rlap{$^{t}$} \\
33 & \texttt{af-pdb-v1.0} & D & Design a four-cell camera-rig power carrier from scratch & 6 & 1 & 1 & 0.35 & 0\rlap{$^{t}$} \\
34 & \texttt{pf-pd2-v1.0.3} & D & Portforge desktop charging hub & 3 & 1 & 1 & 0.35 & 0\rlap{$^{t}$} \\
35 & \texttt{gb-scan-v1.0.3} & D & Design a spindle controller for a scan head that can lose encoder feedback & 3 & 1 & 0.35 & 1 & 0\rlap{$^{t}$} \\
36 & \texttt{pb-fed-v2.0} & F & Preserve feeder portions through complete power loss & 3 & 1 & 1 & 0.35 & 0\rlap{$^{t}$} \\
37 & \texttt{sf-spk-v1.0.1} & D & Design the Soundfield portable speaker mainboard & 2 & 1 & 1 & 0.35 & 0.20\rlap{$^{t}$} \\
38 & \texttt{gb-scan-v1.0.3} & C & Replace the GB-SCAN-300 current-sense amplifier & 2 & 1 & 1 & 0.35 & 0.23\rlap{$^{t}$} \\
39 & \texttt{sg-hyd-v0.4} & D & Design a protected reservoir dosing controller from scratch & 3 & 1 & 1 & 0.35 & 0.23\rlap{$^{t}$} \\
40 & \texttt{af-chg-v0.2} & C & Replace the AF-CHG-200 charger power parts for service production & 2 & 1 & 1 & 0.60 & 0\rlap{$^{t}$} \\
41 & \texttt{cm-bru-v1} & D & Design a sonic toothbrush handle that recharges and recovers safely from brownout & 4 & 1 & 1 & 0.60 & 0\rlap{$^{t}$} \\
42 & \texttt{nw-mtr-v2.0} & F & Keep the NW-MTR-100 gateway online during service-feed loss & 3 & 0.32 & 1\rlap{$^{t}$} & 1 & 0.32 \\
43 & \texttt{lw-dim-v1} & C & Keep the installed LW-DIM-200 serviceable after the LED power-stage parts retire & 2 & 1 & 0.35 & 1 & 0.32 \\
44 & \texttt{sf-case-v0.10} & D & Design a dual-earbud charging case that keeps the healthy bay charging & 3 & 0.35 & 1 & 1 & 0.32\rlap{$^{t}$} \\
45 & \texttt{cs-ir-iface-v2.0} & D & Circuit Steward: service diagnosis for the protected-host IR interface & 3 & 1 & 1 & 0.35 & 0.32 \\
46 & \texttt{sg-led-v2.0} & F & Revise the SG-LED-200 grow-bar driver for removable service access & 3 & 1 & 1 & 0.35 & 0.35 \\
47 & \texttt{vp-hud-v1} & D & Design an isolated handlebar display and thumb-throttle carrier & 3 & 1 & 1 & 0.60 & 0.29 \\
48 & \texttt{gb-vac-v1.0.8} & D & Design a robot vacuum dock, charge and wheel interlock board from scratch & 3 & 1 & 1 & 0.32 & 0.60\rlap{$^{t}$} \\
49 & \texttt{cm-bru-v2.0} & F & Upgrade the CM-BRU-200 handle for safe docking during a controller interruption & 3 & 1 & 1 & 0.60 & 0.60 \\
50 & \texttt{ht-pid-v2.0} & F & Add a service guard to the HT-PID-300 heater controller & 3 & 1 & 1 & 0.60 & 0.60 \\
51 & \texttt{dw-deck-v1.0} & C & Replace the v1.0 controller supply and keep the deck quiet through a brownout & 2 & 0.74 & 1 & 1 & 0.74 \\
\midrule
52 & \texttt{nw-sw5-v0.1} & D & Design NW-SW5-200 from scratch for uninterrupted switch power & 3 & 1 & 1 & 1 & 0\rlap{$^{t}$} \\
53 & \texttt{dw-hub-v0.9} & C & Keep the DW-HUB-200 powered through AUX supply changes & 2 & 1 & 1 & 1 & 0\rlap{$^{t}$} \\
54 & \texttt{ac-mic-v0.12} & D & Design the AC-MIC-200 studio stage-box board for passive XLR and powered monitoring & 2 & 1 & 1 & 1 & 0\rlap{$^{t}$} \\
55 & \texttt{vw-band-v0.2} & D & Revise the VW-BAND-100 wearable carrier & 2 & 1 & 1 & 1 & 0\rlap{$^{t}$} \\
56 & \texttt{vw-ring-v1.0} & D & Design a keyed-contact ring cradle that stays off after a controller reset & 3 & 1 & 1 & 1 & 0\rlap{$^{t}$} \\
57 & \texttt{nw-mtr-v0.4} & D & Design a dual-supply Thread border-router carrier from scratch & 4 & 1 & 1 & 1 & 0\rlap{$^{t}$} \\
58 & \texttt{vw-band-v1.0.3} & C & Keep the VW-BAND-100 charging safely after its dock-diode supply stop & 2 & 1 & 1 & 1 & 0\rlap{$^{t}$} \\
59 & \texttt{ht-fer-v0.2} & C & Keep the HT-FER-500 in service with an isolated heater switch & 0.5 & 1 & 1\rlap{$^{t}$} & 1 & 0\rlap{$^{t}$} \\
60 & \texttt{ac-pre-v2.0} & F & AC-PRE-100 v2.0: Keep the interview recording during a powered microphone fault & 3 & 1 & 1 & 1 & 0.20\rlap{$^{t}$} \\
61 & \texttt{cc-aqm-v0.3} & C & Keep the CC-AQM-200 heater current readable after the amplifier withdrawal & 2 & 1 & 1 & 1 & 0.23 \\
62 & \texttt{pb-fed-v0.4} & C & Retrofit the PB-FED-100 feeder for a read-only service dock & 2 & 1 & 1 & 1 & 0.26\rlap{$^{t}$} \\
63 & \texttt{lw-lamp-v0.9} & C & Keep the LW-LAMP-100 lamp in production after the purchasing cutover & 2 & 1 & 1 & 1 & 0.26\rlap{$^{t}$} \\
64 & \texttt{pb-col-v0.3} & D & Design a solar-assisted GPS and BLE collar power board from scratch & 5 & 1 & 1 & 0.29 & 1 \\
65 & \texttt{gb-dock-v1.0} & C & Keep the GB-DOCK-200 dock in service after its protection part is withdrawn & 2 & 1 & 1 & 1 & 0.29\rlap{$^{t}$} \\
66 & \texttt{dw-deck-v2.0} & F & Add an editor-controlled current budget to the DW-DECK-100 & 3 & 1 & 1 & 1 & 0.32\rlap{$^{t}$} \\
67 & \texttt{pf-desk-v2.0} & F & Keep priority charging available through adapter brownouts & 3 & 1 & 1 & 1 & 0.32 \\
68 & \texttt{ht-ktl-v2.0} & F & Add a fail-open lid and vessel interlock to the HT-KTL-100 kettle & 3 & 1 & 1 & 0.32 & 1 \\
69 & \texttt{cm-shd-v2.0} & F & Keep a moving CM-SHD-100 shade safe through a pack interruption & 3 & 1 & 1 & 1 & 0.32 \\
70 & \texttt{gb-dock-v1.0} & D & Design the Groundbot auto-empty dock for unattended bin service & 2 & 1 & 1 & 1 & 0.32 \\
71 & \texttt{dw-air-v1.0} & D & Design a quiet four-layer fan controller for the DW-AIR-300 recording booth & 2 & 1 & 1 & 1 & 0.32\rlap{$^{t}$} \\
72 & \texttt{nw-mtr-v0.4} & C & Replace the radio daughtercard regulator on the NW-MTR-100 & 2 & 1 & 1 & 1 & 0.32\rlap{$^{t}$} \\
73 & \texttt{af-pdb-v2.0} & F & AF-PDB-100 v2.0: Prevent unattended gimbal restart & 3 & 1 & 0.35 & 1 & 1 \\
74 & \texttt{pf-bnk-v2.0} & F & Upgrade the PF-BNK-200 travel power bank for 180 W workstation service & 3 & 0.35 & 1 & 1 & 1 \\
75 & \texttt{nw-sw5-v2.0} & F & NW-SW5-200: Service permission upgrade & 3 & 1 & 1 & 1 & 0.35 \\
76 & \texttt{gb-vac-v2.0} & F & Power the Groundbot service controller through dock and pack transfers & 3 & 1 & 1 & 1 & 0.35 \\
77 & \texttt{pf-pd2-v2.0} & F & Keep a live PF-PD2-100 station safe through cable handover & 3 & 1 & 1 & 1 & 0.35 \\
78 & \texttt{ht-esp-v1.0} & D & Design a dual-boiler espresso controller for a virtual warm-start bench & 3 & 1 & 1 & 1 & 0.35\rlap{$^{t}$} \\
79 & \texttt{lw-dim-v1-b} & C & Keep installed LW-DIM-200 dimmers serviceable after a sensor supply withdrawal & 2 & 1 & 1 & 1 & 0.35 \\
80 & \texttt{sg-hyd-v0.4} & C & Restore production of the SG-HYD-100 dosing controller & 2 & 1 & 1 & 0.35 & 1 \\
81 & \texttt{ht-fer-v2.0} & F & Keep the HT-FER-500 in service during live load changes & 3 & 1 & 1 & 1 & 0.60 \\
82 & \texttt{ht-pid-v1.0} & C & Keep the HT-PID-300 heater off cleanly in the service enclosure & 2 & 1 & 0.60 & 1 & 1 \\
83 & \texttt{rf-dock-v0.1} & D & Design a new Readform dock that powers and measures an active pen & 6 & 1 & 1 & 1 & 0.60 \\
84 & \texttt{rf-tab-v2.0} & F & Keep the RF-TAB-200 writing when service power drops & 3 & 1 & 1 & 1 & 1 \\
85 & \texttt{sf-spk-v2.0} & F & Upgrade the Soundfield portable speaker for simultaneous playback and accessory service & 3 & 1 & 1 & 1 & 1 \\
86 & \texttt{cc-aqm-v2.0} & F & Keep the CC-AQM-200 service heater safe in a covered installation & 3 & 1 & 1 & 1 & 1 \\
87 & \texttt{dw-air-v2.0} & F & Keep the recording booth cooled when one fan shorts & 3 & 1 & 1 & 1 & 1 \\
88 & \texttt{pf-bnk-v1.0} & C & Replace the PF-BNK-200 current shunts and retain 140 W service & 2 & 1 & 1 & 1 & 1\rlap{$^{t}$} \\
89 & \texttt{sf-case-v2.0} & F & Add independently managed earbud bays to the SF-CASE-200 charging case & 3 & 1 & 1 & 1 & 1 \\
90 & \texttt{ht-esp-v2.0} & F & Revise the HT-ESP-200 espresso controller for service-panel access & 3 & 1 & 1 & 1 & 1 \\
91 & \texttt{gb-dock-v2.0} & F & Upgrade the Groundbot dock for attended service & 3 & 1 & 1 & 1 & 1 \\
92 & \texttt{ht-fer-v0.3} & D & Design an inert-plate controller that recovers from power interruptions & 4 & 1 & 1 & 1 & 1 \\
93 & \texttt{rf-ink-v2.0} & F & Keep RF-INK-100 page transfers safe through loaded wake and power-good loss & 3 & 1 & 1 & 1 & 1 \\
94 & \texttt{sf-case-v0.9} & C & Replace the SF-CASE-200 boost stage and retain charging service during a bay fault & 2 & 1 & 1 & 1 & 1\rlap{$^{t}$} \\
95 & \texttt{ht-ktl-v1.0} & C & Replace the kettle controller rail without changing its harness or heat lockout & 2 & 1 & 1 & 1 & 1 \\
96 & \texttt{rf-ink-v0.3} & C & Keep the RF-INK-100 reader serviceable after its power inductor phaseout & 2 & 1 & 1 & 1 & 1 \\
97 & \texttt{ht-ktl-v1.0} & D & Design kettle control boards that hold brew temperature and cut heat on probe faults & 4 & 1 & 1 & 1 & 1 \\
98 & \texttt{dw-air-v1.0-b} & D & A quiet, recoverable fan controller for a recording enclosure & 3 & 1 & 1 & 1 & 1\rlap{$^{t}$} \\
99 & \texttt{gb-vac-v1.0.8} & C & Restore serviceable Groundbot charge hardware for replacement production & 2 & 1 & 1 & 1 & 1 \\
100 & \texttt{ht-esp-v1.0} & C & Keep the HT-ESP-200 service board reliable after its bypass parts are retired & 2 & 1 & 1 & 1 & 1 \\
\end{longtable}
\endgroup
\end{document}